\documentclass{article}
\usepackage{times}
\usepackage[T1]{fontenc}
\usepackage[utf8]{inputenc}
\usepackage{arxiv}
\usepackage{inconsolata,latexsym}
\usepackage[expansion=false]{microtype}
\usepackage{graphicx}
\usepackage{amsmath,amssymb}
\usepackage{booktabs,tabularx,colortbl,multirow}
\usepackage{natbib,placeins,fix-cm}
\usepackage{xcolor}
\usepackage{algorithm,algpseudocode}
\usepackage{tikz,needspace,caption}
\DeclareCaptionFont{10pt}{\fontsize{10pt}{12pt}\selectfont}
\definecolor{navy}{HTML}{174370}
\usepackage[colorlinks=true,allcolors=navy]{hyperref}
\hypersetup{pdftitle={VERGE-Mem: Learning When Memory Should Guide Language Agents},
            pdfauthor={Wenzhe Huang, Jiabao Dou, Liangqi Yuan, Canran Xiao, Wenbin Zheng}}
\let\originalundertitle\undertitle
\renewcommand{\undertitle}{\vphantom{\originalundertitle}}
\renewcommand{\headeright}{}
\renewcommand{\shorttitle}{VERGE-Mem: Learning When Memory Should Guide Language Agents}
\ifdefined\pdfminorversion\pdfminorversion=7\relax\fi
\date{}
\title{VERGE-Mem: Learning When Memory\\Should Guide Language Agents}
\author{%
  \makebox[.30\textwidth]{\textbf{Wenzhe Huang}}%
  \makebox[.30\textwidth]{\textbf{Jiabao Dou}}%
  \makebox[.30\textwidth]{\textbf{Liangqi Yuan}}\\[2pt]
  \makebox[.30\textwidth]{\normalfont Xi'an Jiaotong University}%
  \makebox[.30\textwidth]{\normalfont Vanderbilt University}%
  \makebox[.30\textwidth]{\normalfont Purdue University}\\[10pt]
  \makebox[.30\textwidth]{\textbf{Canran Xiao}}%
  \makebox[.30\textwidth]{\textbf{Wenbin Zheng}}\\[2pt]
  \makebox[.30\textwidth]{\normalfont Sun Yat-sen University}%
  \makebox[.30\textwidth]{\normalfont Xi'an Jiaotong University}}
\begin{document}
\raggedbottom
\maketitle

\begin{abstract}

A reminder about a past failure can help a language agent avoid the same mistake. Yet the agent may already have chosen the right action.
Even with close memory matches, reminders turn success into failure in 14.3\% of paired trials. In another 26.8\%, they add cost without improving outcomes.
We introduce VERGE-Mem, a framework that learns when memory should guide an agent's next action.
The agent proposes an action before consulting memory. A shared gate can accept the proposal or ask the agent to reconsider with or without a reminder.
Verified memories suggest what to check when evidence is incomplete. The gate can query the environment and use the reply to decide whether to revise the proposal.
We train the gate with paired replays and randomized feedback under risk and token limits. The agent remains frozen.
Across four benchmarks, VERGE-Mem outperforms the strongest baseline by 4.6 percentage points on average. At matched performance, estimated token budget savings average 23.9\% against this baseline and 40.5\% across twelve comparisons with three baselines.

\end{abstract}

\section{Introduction}\label{sec:1}

Large language model (LLM) agents draw on past experience to guide their actions
\citep{shinn2023reflexion,zhao2024expel,ouyang2025reasoningbank}.
A single mistake can derail a long task.
A reminder about a similar failure may prevent that mistake.
Yet the agent may already have chosen an action that avoids it.
Even accurate advice can then disrupt a good decision.

Existing methods adapt guidance to the task context.
They also verify memories and learn when to issue reminders
\citep{fu2024autoguide,li2026beyondretrieval,yin2026effectmem,wu2026proactive,pu2026countermem}.
A memory can be valid yet offer little help with the next decision.
Two agents in the same state may need different guidance if they plan different actions.
\emph{Given what an agent is about to do, would guidance from memory improve the outcome enough to justify its cost?}

\looseness=1 Answering this question requires a counterfactual comparison.
An agent that succeeds after a reminder might have succeeded on its own.
A reminder can also derail a trajectory that would otherwise have succeeded.
We therefore compare trajectories from the same checkpoint with and without a reminder.
Across four benchmarks, we focus on trials where the retrieved memory closely matches the current situation.
Reminders turn failure into success in 58.9\% of these paired trials on average.
Yet they turn success into failure in 14.3\% of trials.
In another 26.8\%, they add cost without improving outcomes.
The value of a reminder thus depends on how it changes the outcome the agent would have achieved \mbox{on its own.}

\begin{figure}[!htbp]
\centering
\includegraphics[
    width=.56\linewidth,
    trim=0bp 2bp 0bp 2bp,
    clip
]{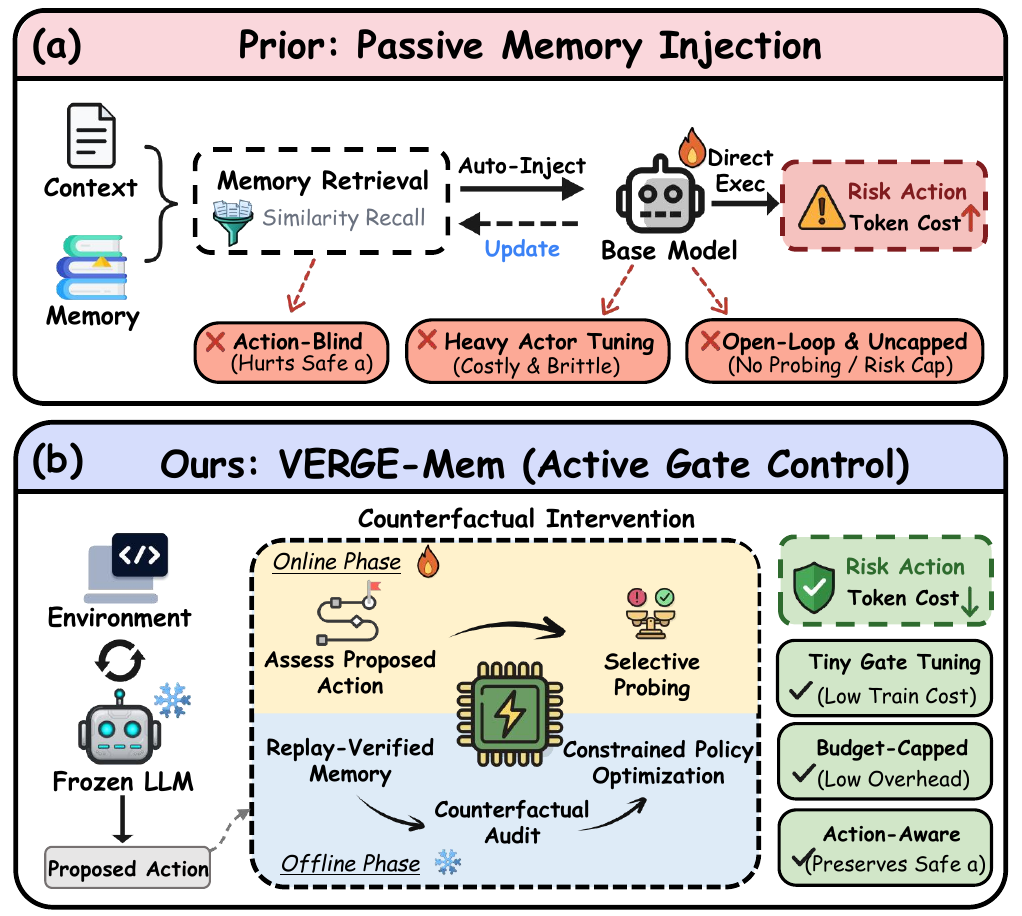}
\caption{
\textbf{The role of the proposed action in memory reuse.}
(a) Automatic memory injection supplies guidance before
the agent proposes an action.
(b) Our framework uses past failures to decide what to check and whether to revise the proposed action.
}
\label{fig:motivation}
\end{figure}

Even when a proposed action risks repeating a past mistake, the agent may lack evidence that the same failure conditions hold.
Premature intervention can disrupt a correct decision.
Silence can allow a preventable failure.
Memory can help resolve this uncertainty.
\emph{A past failure can inform what an agent should
verify before it becomes clear whether its decision
should change.}
A record of the failure identifies which condition to check in the current environment.
The check is worthwhile when the expected benefit of acting on the answer justifies its cost.

We introduce \textbf{VERGE-Mem}, a framework that treats memory use as an \emph{action-conditioned intervention problem}
(Figure~\ref{fig:motivation}).
The frozen agent proposes an action before consulting memory.
This proposal serves as the reference for judging whether intervention would help.
A verified failure record identifies what could go wrong.
A shared gate can preserve the proposal or ask the agent to reconsider it with or without a reminder.
If the failure condition is uncertain, the gate can issue a diagnostic query that leaves the task state unchanged.
The same gate then uses the reply to decide whether to keep or revise the proposal.

\begin{figure}[!htbp]
\centering
\includegraphics[width=\linewidth]{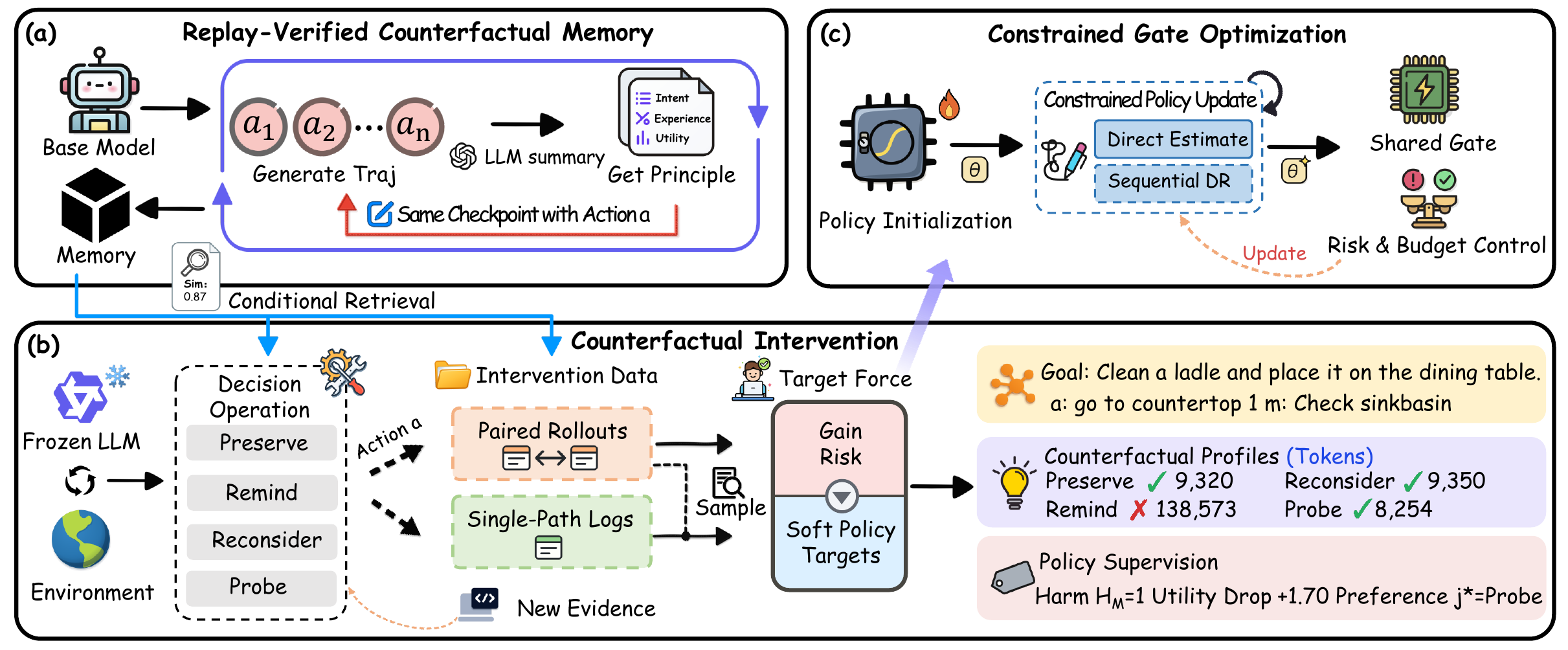}
\caption{
\textbf{Overview of VERGE-Mem.}
VERGE-Verify admits failure records through matched repair replay and qualifies read-only probes independently.
VERGE-Decide compares intervention choices against the frozen actor's original proposal and uses a probe reply to choose whether to keep or revise it.
VERGE-Learn uses paired outcomes and randomized paths to update the same gate under risk and budget constraints.
}
\label{fig:framework}
\end{figure}

We distinguish the reliability of a memory from the value of using it.
We verify repairs through matched replay and independently test whether each query can detect the failure condition.
We then use paired counterfactual outcomes and randomized trajectories to estimate the gain over executing the proposed action
(Figure~\ref{fig:framework}).
Average gains can conceal failures on tasks the agent would otherwise complete.
We therefore train the gate to maximize the expected gain subject to limits on regression risk and extra computation.

We evaluate VERGE-Mem on ALFWorld, WebShop, Search-Augmented QA and ScienceWorld.
With the agent frozen, VERGE-Mem outperforms the strongest baseline by 4.6 percentage points on average.
We also estimate the token budget needed to match the three strongest memory-augmented RL baselines.
Savings average 40.5\% across twelve comparisons (Appendix~\ref{app:vd-budget}).
At equal reminder counts, accounting for the proposed action reduces regressions from 2.27\% to 1.60\%.
At equal query counts, using past failures to choose what to check raises success by 5.27 percentage points over using context alone.

\section{Related Work}\label{sec:2}

\textbf{Experience and skills.} Generative Agents synthesize reflections from past interactions \citep{park2023generativeagents}. Reflexion and ExpeL turn feedback into reusable lessons \citep{shinn2023reflexion,zhao2024expel}. A-MEM and Agent Workflow Memory organize those lessons as linked records or task routines \citep{xu2025amem,wang2025awm}. ReasoningBank and MemP distill reasoning strategies and procedures \citep{ouyang2025reasoningbank,fang2026memp}. SkillRL and EvolveR let skills or principles evolve with policy training \citep{xia2026skillrl,wu2026evolver}.

\textbf{Conditional memory use.} AutoGuide and QCR adapt guidance to task context or queries. The Proactive Memory Agent learns when to remind the actor \citep{fu2024autoguide,li2026beyondretrieval,wu2026proactive}. MemRL estimates memory utility from feedback. AgeMem and Memory-R1 formulate memory operations as decisions. AtomMem also learns such operations \citep{zhang2026memrl,yu2026agemem,yan2026memoryr1,huo2026atommemory}. Lightweight retrieval and offline consolidation reduce processing cost \citep{fang2026lightmem,zhang2026lightweight}. VERGE-Mem asks whether a selected memory helps with the action the actor has already proposed.

\textbf{Reliability and intervention.} Retrieved experience can propagate errors \citep{xiong2026experiencefollowing}. EffectMem tests applicability with executable guards, while CausalFlow and SkillCAT assess repairs through causal or contrastive analysis \citep{yin2026effectmem,bonagiri2026causalflow,chen2026skillcat}. SkillForge tracks skill fitness as policies evolve \citep{ge2026skillforge}. ToolVerifier improves tool use through self-verification, and TwinCheck checks alternatives to proposed actions \citep{mekala2024toolverifier,dai2026twincheck}. Counterfactual reasoning has been used to evaluate alternative outcomes in executable settings and guide targeted reflection through the correction of critical failures \citep{vashishtha2026executable,wang2026doctor}. VERGE-Mem verifies lessons from failures and the queries they suggest. It then evaluates whether those lessons should change the actor's proposal. This counterfactual comparison measures the gain from intervention relative to preserving the original proposal at the same checkpoint. Paired and randomized outcomes train one gate under risk and compute limits.

\section{Method}\label{sec:3}

VERGE-Mem measures the value of guidance against what the agent would do on its own. At checkpoint \(h_t\), the frozen actor \(\pi_0\) proposes \(a_t^0\sim\pi_0(\cdot\mid c_t)\) from the observable context \(c_t\) before memory retrieval. We write \(b_t\) for the remaining interaction budget and any remaining token budget. Let \(P\) denote \textsc{Preserve}, which executes the proposal without intervention. In Figure~\ref{fig:framework}, VERGE-Verify validates failure records and queries. VERGE-Decide uses a shared gate to choose a branch. VERGE-Learn trains that gate.

\textbf{Intervention utility.} We compare each intervention with \textsc{Preserve} from the same checkpoint under matched execution conditions. A rescue occurs when only the intervention succeeds. A regression occurs when only \textsc{Preserve} succeeds. The corresponding indicators \(L_G\) and \(L_H\) are both zero when the outcomes agree. Each rollout scores one for success and zero for failure. We subtract token and interaction costs from this score to obtain the net return \(R\). The net gain over \textsc{Preserve} is
\begin{equation}
\Delta R=L_G-L_H-\lambda_C\Delta C_{\mathrm{tok}}-\lambda_T\Delta T_{\mathrm{int}}.
\label{eq:1}
\end{equation}
Here \(\Delta\) measures the change from \textsc{Preserve} to the intervention. We charge \(\lambda_C\) per input or output token and \(\lambda_T\) per environment interaction. Both weights are nonnegative. We report WebShop partial credit separately.

\subsection{VERGE-Verify}\label{sec:3.1}

\looseness=1 A past failure supplies a useful test only when replay supports the proposed correction. From failed and comparable successful trajectories, a frozen extractor proposes a failure mechanism \(f\), a candidate repair, an applicability condition, and read-only diagnostic query templates. A memory record \(m\) contains the resulting failure predicate \(F_f\), action trigger \(g_f\), repair, and qualified query templates. We compare the repair with the original failed action in \(K\) paired continuations from the same checkpoint and admit \(m\) to the verified bank \(\mathcal M_v\) when its mean net-return improvement reaches \(\tau_{\mathrm{src}}\) and the replays support the mechanism. The paired design holds the budget and continuation conditions fixed; Appendix~\ref{app:va-admission} gives the \mbox{admission protocol}.

\looseness=1 Repair efficacy does not establish that a query can detect the failure condition in a new task. We therefore qualify each template \(\bar d\) independently on held-out task groups with failure-condition labels obtained without its reply. Its decoder \(D_{\bar d}\) classifies a reply as positive, negative, or inconclusive. A query must preserve task-relevant state and pass the balanced-accuracy and class-support checks in Appendix~\ref{app:va-probes} before entering the qualified set \(\mathcal D_m\). A verified memory remains available for a reminder when \(\mathcal D_m\) is empty. Verification thus determines which records and queries the gate may use; it does not require the gate \mbox{to intervene.}

\subsection{VERGE-Decide}\label{sec:3.2}

At a new checkpoint, a frozen ranker retrieves at most one \(m_t\in\mathcal M_v\), whose stored failure mechanism is \(f_t\). Its predicate \(F_{f_t}\) tests whether the failure condition holds in \(c_t\), and its trigger \(g_{f_t}\) tests whether \(a_t^0\) is exposed to that failure. Their judgments are applicability \(\rho_t\) and exposure \(e_t\), each in \(\{0,1,\bot\}\), where \(\bot\) means unresolved. The first-stage gate representation \(x_t^{(1)}\) encodes the context, proposal, retrieved record, these judgments, evidence-reliability features, and remaining budget. The gate \(\pi_\theta\) softmax-normalizes a shared score \(\ell_\theta(x,u)\) over feasible choices \(u\).

The initial choices are \textsc{Preserve}, \textsc{Reconsider}, \textsc{Remind}, and an admissible probe. \textsc{Preserve} executes \(a_t^0\). \textsc{Reconsider} asks the frozen actor to revisit its proposal without memory content; \textsc{Remind} first supplies failure-derived guidance and then asks it to reconsider. The set \(\mathcal D_t\) contains qualified templates from \(\mathcal D_{m_t}\) bound to legal, read-only queries for the current task. A single probe \(d\in\mathcal D_t\) is available only when \(e_t=1\), \(\rho_t=\bot\), and the interaction budget also covers the final action. The environment returns \(o\sim\mathcal T(\cdot\mid d,x_t^{(1)})\), where \(\mathcal T\) is its reply distribution. The same scorer then receives an updated representation \(x_t^{(2)}(o)\) containing the reply and remaining budget. It selects \textsc{Keep}, which executes \(a_t^0\) after paying for the probe, or \textsc{Revise}, which executes an alternative. Thus \textsc{Preserve} and \textsc{Keep} share the original action but differ in whether evidence was acquired.

Write \(x=x_t^{(1)}\) and \(x_o=x_t^{(2)}(o)\). Let \((d,o,k)\) denote the complete probe branch with continuation \(k\in\{\textsc{Keep},\textsc{Revise}\}\), and let \(\bar R(d,o,k)=\mathbb E[R(d,o,k)\mid x,d,o]\) be its expected terminal net return, including query cost. Its policy-conditioned probe value is
\begin{equation}
Q_\theta^D(x,d)=\mathbb E_o\left[\sum_k\pi_\theta(k\mid x_o)\bar R(d,o,k)\right].
\label{eq:3}
\end{equation}
Let \(\mathcal A_0(x)\) be the feasible choices that require no probe and \(Q^0(x,u)=\mathbb E[R(u)\mid x]\) their expected net returns. The value of information is
\begin{equation}
\operatorname{VOI}_\theta(x,d)=Q_\theta^D(x,d)-\max_{u\in\mathcal A_0(x)}Q^0(x,u).
\label{eq:4}
\end{equation}
A probe may improve on \textsc{Preserve} yet have negative value of information if a direct reminder is better. With the continuation policy fixed, VOI gives the marginal gain in the return term of Eq.~\eqref{eq:9} as the gate shifts probability from the best direct action to a probe. 

Fix \(x,d\) with both continuations feasible for every reply. Let \(p(o)\) be the revision probability and \(\Delta Q(o)\) the expected gain from revising over keeping. Let \(Q_{\mathrm{ind}}^D\) denote the value of revising independently of \(o\) at the same mean rate. The gain from conditioning on the reply is
\begin{equation}
Q_\theta^D-Q_{\mathrm{ind}}^D=\operatorname{Cov}_o(p,\Delta Q).
\label{eq:vb-rate}
\end{equation}
Appendix~\ref{app:vb-revision} relates this gain to VOI.

\subsection{VERGE-Learn}\label{sec:3.3}

During data collection, the frozen actor completes each rollout unaided after the designated decision. At deployment the gate acts at every eligible checkpoint. We estimate the return or token count \(L\) from two sources.

\textbf{Paired replay.} At \(N_p\) matched checkpoints in \(\mathcal D_{\mathrm{pair}}\), we replay each feasible branch \(z\in\mathcal Z_i\) against \textsc{Preserve}. \textsc{Keep} and \textsc{Revise} share the reply and post-probe state. Weighting each branch by the product \(p_{\theta i}(z)\) of its gate probabilities gives
\begin{equation}
\widehat V_{\mathrm{pair}}^\theta[L]
=\frac{1}{N_p}\sum_{i=1}^{N_p}\sum_{z\in\mathcal Z_i}p_{\theta i}(z)L_i(z).
\label{eq:6}
\end{equation}

\textbf{Randomized feedback.} Without full replay, we sample feasible actions \(A_j\) at each stage \(j\) given history \(I_j\) and log their probabilities \(\mu_j(A_j\mid I_j)\). Under policy overlap, the sequential doubly robust (SDR) estimate for path \(i\in\mathcal D_{\mathrm{rand}}\) is
\begin{equation}
\psi_i[L]=\widehat V_1+\sum_{j=1}^{n}\Omega_j
\bigl[\widehat V_{j+1}-\widehat Q_j(I_j,A_j)\bigr].
\label{eq:7}
\end{equation}
Here \(\widehat Q_j\) predicts \(L\) by cross-fitting, \(\widehat V_j\) averages these predictions under the gate, and \(\Omega_j\) is the cumulative ratio of gate to logging probabilities. We set \(\widehat V_{n+1}=L\), with \(n=1\) for a direct action and \(n=2\) for a probe (Appendix~\ref{app:vb-policy}).

\textbf{Gate optimization.} For gain and cost, we combine the paired and mean SDR estimates relative to \textsc{Preserve}, weighted by checkpoint count. Only paired outcomes identify regressions and train the regression predictor. We fit \(\pi_{\mathrm{SFT}}\) to cross-fitted return predictions. With \(\pi^{(j)}=\pi(\cdot\mid I_j)\), the expected KL penalty over visited stages is
\begin{equation}
\mathcal R_{\mathrm{KL}}(\theta)=\mathbb E_\theta\left[\sum_{j=1}^{n}D_{\mathrm{KL}}(\pi_\theta^{(j)}\Vert\pi_{\mathrm{SFT}}^{(j)})\right].
\label{eq:gate-kl}
\end{equation}
We maximize \(J=\mathbb E[\Delta R]\) subject to limits \(\delta\) on \(H=\mathbb E[L_H]\) and \(B\) on excess token use \(C_{\mathrm{ex}}\) relative to \(P\). The empirical objective is
\begin{equation}
\widehat{\mathcal L}=\widehat J-\eta\widehat{\mathcal R}_{\mathrm{KL}}-\alpha_H(\widehat H^+-\delta)-\alpha_B(\widehat C_{\mathrm{ex}}^+-B).
\label{eq:9}
\end{equation}
Rescues never offset regressions in \(H\). Here \(\eta\ge0\) weights the KL penalty. Superscript \(+\) marks upper estimates. We update only the gate by gradient ascent and use projected steps for the nonnegative multipliers. Algorithm~\ref{alg:verge-gate} in Appendix~\ref{app:gate} summarizes the training procedure.

\section{Experiments}\label{sec:4}

\subsection{Experimental Setup}\label{sec:4.1}

\textbf{Benchmarks.} ALFWorld tests household state tracking \citep{shridhar2021alfworld}. WebShop tests product selection \citep{yao2022webshop}. ScienceWorld (SciWorld) tests experimental reasoning \citep{wang2022scienceworld}. Search-Augmented QA spans seven datasets. We train its gate on NQ and HotpotQA. The other five datasets in Table~\ref{tab:qa-breakdown} test transfer without retraining.

\textbf{Baselines.} We compare with LLMs and memory methods. SkillRL and SkillForge are closest because they combine skills with policy learning \citep{xia2026skillrl,ge2026skillforge}. All baselines in Table~\ref{tab:main-results} use the same held-out instances and scoring across five seeds.

\textbf{Design.} VERGE-Mem freezes Qwen2.5-7B-Instruct and trains the shared gate. Each checkpoint admits at most one memory and one probe. We initialize the gate through supervised fitting and optimize it with AdamW. Five ablations share the same protocol and seeds (Table~\ref{tab:ablation}; Appendix~\ref{app:vc-seeds}).

\textbf{Metrics.} We report task success and WebShop partial credit. QA uses mean accuracy across seven datasets. Cost is mean input and output tokens per task, including verification calls. Ablation costs use full VERGE-Mem on matched instances as the reference. Appendices~\ref{app:verge-setup}--\ref{app:ve} give the protocol and further analyses.

\begin{table}[!htbp]
\centering
\fontsize{9pt}{10.7pt}\selectfont
\setlength{\aboverulesep}{2pt}\setlength{\belowrulesep}{2pt}
\setlength{\tabcolsep}{2pt}
\renewcommand{\arraystretch}{1.0}
\begin{tabularx}{\linewidth}{l*{5}{>{\centering\arraybackslash}X}}
\toprule
\textbf{Method} & \textbf{ALF} & \textbf{Web-S} & \textbf{Web-R} & \textbf{QA} & \textbf{Sci} \\
\midrule
\rowcolor[gray]{.94}\multicolumn{6}{l}{\textit{Closed-source LLMs}} \\
\addlinespace[2.5pt]
GPT-4o-mini & 45.2 & 55.4 & 60.8 & 30.8 & 42.4 \\
GPT-4o & 43.4 & 56.7 & 62.1 & 27.1 & 45.5 \\
GPT-4-turbo & 43.1 & 52.9 & 58.6 & 31.3 & 32.7 \\
Gemini-2.5-pro & 60.7 & 61.8 & 66.9 & 35.9 & 11.9 \\
Claude-Sonnet-4.5 & 59.3 & 56.1 & 62.0 & 34.5 & 54.2 \\
\addlinespace[2.5pt]
\rowcolor[gray]{.94}\multicolumn{6}{l}{\textit{Frozen actor}} \\
\addlinespace[2.5pt]
Qwen2.5-7B-Instruct & 11.6 & 9.1 & 28.1 & 14.6 & 5.2 \\
\addlinespace[2.5pt]
\rowcolor[gray]{.94}\multicolumn{6}{l}{\textit{Open-source LLMs}} \\
\addlinespace[2.5pt]
Qwen3-235B-A22B & 27.3 & 26.2 & 34.6 & 29.4 & 21.9 \\
DeepSeek-R1-0528 & 41.9 & 45.3 & 50.3 & 38.2 & 6.3 \\
\addlinespace[2.5pt]
\rowcolor[gray]{.94}\multicolumn{6}{l}{\textit{Prompt-based memory}} \\
\addlinespace[2.5pt]
Mem0 & 36.7 & 3.4 & 25.6 & 17.6 & 14.6 \\
MemP & 44.6 & 8.2 & 26.3 & 19.2 & 21.6 \\
Expel & 40.7 & 11.4 & 33.2 & 21.4 & 16.9 \\
\addlinespace[2.5pt]
\rowcolor[gray]{.94}\multicolumn{6}{l}{\textit{Memory-augmented RL}} \\
\addlinespace[2.5pt]
MemRL & 22.4 & 9.5 & 30.5 & 18.3 & 21.1 \\
EvolveR & 41.6 & 12.6 & 38.7 & 29.8 & 25.3 \\
SimpleMem+GRPO & 60.4 & 44.3 & 48.9 & 33.2 & 41.6 \\
SkillRL & 88.5 & 71.3 & 84.1 & 46.9 & 79.2 \\
SkillForge & 90.4 & 73.9 & 85.6 & 47.6 & 81.1 \\
\midrule
\rowcolor[gray]{.94}\textbf{\textsc{VERGE-Mem}} & \textbf{93.3} & \textbf{79.2} & \textbf{88.9} & \textbf{52.5} & \textbf{86.3} \\
\bottomrule
\end{tabularx}
\caption{\textbf{Cross-benchmark results for all 17 methods.} ALF, Web-S, QA, and Sci denote success or accuracy (\%) on ALFWorld, WebShop, Search-Augmented QA, and SciWorld; Web-R is the official WebShop partial-credit score. Entries are means over five seeds.}
\label{tab:main-results}
\end{table}

\begin{table}[!htbp]
\centering
\fontsize{9pt}{10.7pt}\selectfont
\setlength{\aboverulesep}{2pt}\setlength{\belowrulesep}{2pt}
\setlength{\tabcolsep}{2pt}
\renewcommand{\arraystretch}{1.0}
\newlength{\qaLabelWidth}
\newcommand{\qaLabel}[2][c]{\settowidth{\qaLabelWidth}{#2}\makebox[\qaLabelWidth][#1]{\textbf{#2}}}
\begin{tabular*}{\textwidth}{@{\extracolsep{\fill}}lccccccc@{}}
\toprule
\multirow{2}{*}[-3.21pt]{\textbf{Method}} & \multicolumn{3}{c}{\textbf{Single-Hop QA}} & \multicolumn{4}{c}{\textbf{Multi-Hop QA}}\\
\cmidrule(lr){2-4}\cmidrule(lr){5-8}
 & \qaLabel{NQ\smash{\(^{\dagger}\)}} & \qaLabel{TriviaQA\smash{\(^{\star}\)}} & \qaLabel{PopQA\smash{\(^{\star}\)}} & \qaLabel{HotpotQA\smash{\(^{\dagger}\)}} & \qaLabel{2Wiki\smash{\(^{\star}\)}} & \qaLabel{MuSiQue\smash{\(^{\star}\)}} & \qaLabel[r]{Bamboogle\smash{\(^{\star}\)}}\\
\midrule
Qwen2.5-7B-Instruct & 11.3 & 34.6 & 1.20 & 15.8 & 21.6 & 4.30 & 13.3\\
RAG$^{\ast}$ & 27.4 & 58.2 & 17.8 & 25.8 & 23.2 & 9.40 & 16.8\\
Search-o1$^{\ast}$ & 19.4 & 40.6 & 11.4 & 17.0 & 27.0 & 8.60 & 30.4\\
EvolveR & 30.1 & 43.8 & 30.8 & 26.4 & 29.1 & 10.8 & 37.6\\
SkillRL & 45.3 & 62.6 & 45.2 & 43.2 & 39.8 & 19.9 & 72.6\\
SkillForge & 46.5 & 63.1 & 48.1 & 42.4 & 39.0 & 19.6 & 74.6\\
\midrule
\textsc{VERGE-Mem} & 51.6 & 67.4 & 47.3 & 49.8 & 45.2 & 26.9 & 79.4\\
\bottomrule
\end{tabular*}
\caption{\textbf{Cross-dataset transfer of the learned intervention gate.} We report accuracy (\%) on seven search-augmented QA benchmarks. The gate is trained on NQ and HotpotQA~(\(\dagger\)) and evaluated without further training on the remaining five datasets~(\(\star\)). \(\ast\) denotes results reported by \citet{sun2025zerosearch}.}
\label{tab:qa-breakdown}
\end{table}

\subsection{Main Results}\label{sec:4.2}

VERGE-Mem leads all five metrics in Table~\ref{tab:main-results}. SkillForge and SkillRL share native actions and read-only diagnostics under matched limits (Appendix~\ref{app:vc-baselines}). Relative to SkillForge, gains are 2.9 points on ALFWorld and 5.3 on WebShop. Search QA gains 4.9 points and SciWorld gains 5.2, averaging 4.6 points. With native probes alone, VERGE-Mem reaches 75.80\% Macro and leads both baselines (Table~\ref{tab:vc-probe-access}).

In Table~\ref{tab:vc-seeds}, verified reminders alone reach 44.12\% Macro, accounting for 50.2\% of the gain from 10.13\% to 77.83\%. Selective gating raises Macro to 64.53\%, and probing adds 13.30 points. With the same base prompt, action space, memory, tools and 50-interaction limit, actor-controlled probing and revision yield 47.75\%.

Table~\ref{tab:qa-breakdown} shows that VERGE-Mem averages 53.2\% versus SkillForge's 48.9\% on the five QA datasets held out from gate training. It leads on four datasets and gains at least 4.8 points on each held-out multi-hop task. MuSiQue and 2Wiki show the largest gains, supporting transfer when answers require combined evidence.

\begin{table}[!htbp]
\centering
\fontsize{9pt}{10.7pt}\selectfont
\setlength{\aboverulesep}{2pt}\setlength{\belowrulesep}{2pt}
\setlength{\tabcolsep}{2pt}
\renewcommand{\arraystretch}{1.0}
\newlength{\dropwidth}
\newcommand{\ablationloss}[1]{\kern .12em\raisebox{-.4ex}{\tiny\(\downarrow\)#1}}
\settowidth{\dropwidth}{\ablationloss{00.0}}
\newcommand{\ablationdrop}[2]{#1\makebox[\dropwidth][l]{\ablationloss{#2}}}
\begin{tabularx}{\linewidth}{l*{8}{>{\centering\arraybackslash}X}}
\toprule
\multirow{2}{*}[-2.36pt]{\textbf{Configuration}}
 & \multicolumn{2}{c}{\textbf{ALFWorld}}
 & \multicolumn{2}{c}{\textbf{WebShop}}
 & \multicolumn{2}{c}{\textbf{Search-Augmented QA}} & \multicolumn{2}{c}{\textbf{SciWorld}} \\
\cmidrule(lr){2-3}\cmidrule(lr){4-5}\cmidrule(lr){6-7}\cmidrule(lr){8-9}
 & \textbf{Succ. (\%)} & \textbf{Cost (\texttimes{})}
 & \textbf{Succ. (\%)} & \textbf{Cost (\texttimes{})}
 & \textbf{Succ. (\%)} & \textbf{Cost (\texttimes{})} & \textbf{Succ. (\%)} & \textbf{Cost (\texttimes{})} \\
\midrule
\rowcolor[gray]{.94}
\textsc{VERGE-Mem} & \textbf{93.3}\hspace{\dropwidth} & 1.00 & \textbf{79.2}\hspace{\dropwidth} & 1.00 & \textbf{52.5}\hspace{\dropwidth} & 1.00 & \textbf{86.3}\hspace{\dropwidth} & 1.00 \\
w/o Probe & \ablationdrop{82.1}{11.2} & 1.37 & \ablationdrop{63.9}{15.3} & 1.64 & \ablationdrop{39.2}{13.3} & 1.42 & \ablationdrop{72.9}{13.4} & 1.48 \\
w/o Action Conditioning & \ablationdrop{88.7}{4.6} & 1.10 & \ablationdrop{70.9}{8.3} & 1.32 & \ablationdrop{45.2}{7.3} & 1.25 & \ablationdrop{79.6}{6.7} & 1.22 \\
w/o Learned Post-Probe Decision & \ablationdrop{90.3}{3.0} & 0.96 & \ablationdrop{76.4}{2.8} & 1.54 & \ablationdrop{46.7}{5.8} & 1.29 & \ablationdrop{82.4}{3.9} & 1.26 \\
w/o Learned Reminder Selection & \ablationdrop{85.1}{8.2} & 1.28 & \ablationdrop{65.3}{13.9} & 1.51 & \ablationdrop{35.8}{16.7} & 1.14 & \ablationdrop{73.4}{12.9} & 1.31 \\
w/o Single-Arm SDR & \ablationdrop{91.8}{1.5} & 1.18 & \ablationdrop{69.4}{9.8} & 1.31 & \ablationdrop{49.2}{3.3} & 1.38 & \ablationdrop{81.4}{4.9} & 1.29 \\
\bottomrule
\end{tabularx}
\caption{\textbf{Contributions of evidence acquisition, intervention decisions, and single-arm feedback.} Downward arrows denote absolute performance decreases in percentage points relative to full VERGE-Mem. Token costs are normalized to full VERGE-Mem on matched evaluation instances within each benchmark.}
\label{tab:ablation}
\end{table}

\subsection{When Does Memory Warrant Intervention?}\label{sec:4.3}

\subsubsection{The Limits of Memory Similarity}\label{sec:4.3.1}

\begin{figure}[!htbp]
\centering
\includegraphics[width=\linewidth]{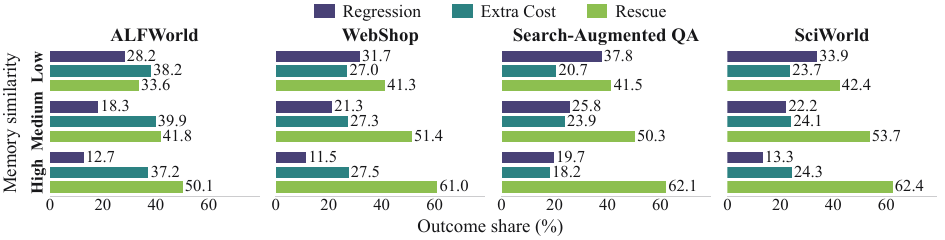}
\caption{\textbf{Benefits and costs of reminders across memory similarity levels.} Higher similarity raises rescues and lowers regressions, but 26.8--28.8\% of reminders incur cost without improving outcomes.}
\label{fig:memory-similarity}
\end{figure}

A close memory match may still describe a failure the proposed action already avoids. Figure~\ref{fig:memory-similarity} groups paired \textsc{Remind} and \textsc{Preserve} outcomes by similarity. Low spans \mbox{[0.25, 0.50)}. Medium spans \mbox{[0.50, 0.75)}. High spans \mbox{[0.75, 1.00]}.

Even at high similarity, 14.3\% of reminders overturn success and 26.8\% add cost without improvement. The same memory can help one proposal but disrupt another. Similarity alone cannot resolve this difference. This motivates checking the proposal before offering guidance.

\subsubsection{Dissecting Evidence-Guided Intervention}\label{sec:4.3.2}

Table~\ref{tab:ablation} ablates gate choices. Table~\ref{tab:d2-paired} compares selectors at matched reminder or query counts.

\begin{table}[!htbp]
\centering
\fontsize{9pt}{10.7pt}\selectfont
\setlength{\aboverulesep}{2pt}\setlength{\belowrulesep}{2pt}
\setlength{\tabcolsep}{2pt}
\renewcommand{\arraystretch}{1.0}
\begin{tabular*}{\linewidth}{@{\extracolsep{\fill}}lccc@{}}
\toprule
Selector & \(G\) & \(H\) & \(100\Delta R\)\\
\midrule
\rowcolor[gray]{.94}\multicolumn{4}{l}{\textit{Reminder selection}}\\
\addlinespace[2.5pt]
Similarity & 11.73 & 2.91 & 8.83\\
Contextual & 12.85 & 2.27 & 10.61\\
\textbf{Action-conditioned} & 13.83 & 1.60 & 12.27\\
\addlinespace[2.5pt]
\rowcolor[gray]{.94}\multicolumn{4}{l}{\textit{Query selection}}\\
\addlinespace[2.5pt]
Direct policy & 10.57 & 3.42 & 7.04\\
Contextual probe & 13.53 & 3.62 & 9.35\\
\textbf{Memory-guided probe} & 17.27 & 2.09 & 14.73\\
\addlinespace[2.5pt]
\rowcolor[gray]{.94}\multicolumn{4}{l}{\textit{Probe timing}}\\
\addlinespace[2.5pt]
Gate-skipped & 3.79 & 3.68 & \(-0.29\)\\
\textbf{Gate-selected} & 13.28 & 2.32 & 10.64\\
\bottomrule
\end{tabular*}
\caption{\textbf{Controlled intervention comparisons.} Reminder counts are matched. Both probe selectors choose one query from the same set. In the query-selection block, \(G-H\) gives the success gain over \textsc{Preserve} in percentage points. Probe timing uses the direct policy as reference. Rescue \(G\) and regression \(H\) use all eligible pairs per block (\%). \(100\Delta R\) includes token and interaction costs.}
\label{tab:d2-paired}
\end{table}

\textbf{The proposed action.} Removing action conditioning costs 4.6--8.3 points. At equal reminder counts, using the proposal raises rescues from 12.85\% to 13.83\% and cuts regressions from 2.27\% to 1.60\%. The gain comes from choosing which proposals receive guidance.

\textbf{What memory tells the gate to check.} Disabling probes costs 11.2 points on ALFWorld and 15.3 on WebShop. SciWorld loses 13.4 points; token use rises by 37\%--64\%. In Table~\ref{tab:d2-paired}, memory-based selection adds 5.27 points over contextual selection at one query per checkpoint. The gate still decides whether to query.

\textbf{What the gate does with the reply.} A fixed decision after a probe costs 2.8--5.8 points. Masking the reply costs 2.26 points; shuffling costs 5.86 (Appendix~\ref{app:vd-controls}). The reply changes the continuation. On Search QA, removing reminder selection lowers accuracy from 52.5\% to 35.8\%.

\begin{table}[!htbp]
\centering
\fontsize{9pt}{10.7pt}\selectfont
\setlength{\aboverulesep}{2pt}\setlength{\belowrulesep}{2pt}
\setlength{\tabcolsep}{2pt}
\renewcommand{\arraystretch}{1.0}
\begin{tabular*}{\linewidth}{@{\extracolsep{\fill}}lccc@{}}
\toprule
Estimator & Macro & OOD & \(H\)\\
\midrule
Paired replay & 72.95 & 49.9 & 1.60\\
Direct regression & 75.39 & 51.6 & 1.56\\
Inverse propensity weighting & 76.20 & 52.1 & 1.63\\
\midrule
\textbf{Sequential doubly robust} & \textbf{77.83} & \textbf{53.2} & \textbf{1.30}\\
\bottomrule
\end{tabular*}
\caption{\textbf{Learning from partial feedback.} The three single-path estimators use the same logged trajectories and training budget; paired replay uses paired outcomes alone. Macro averages the four suites; OOD averages the five held-out QA datasets. \(H\) is the regression share over all paired trials. All entries are percentages.}
\label{tab:vd-feedback}
\end{table}

\textbf{Learning from partial feedback.} Removing sequential doubly robust (SDR) feedback lowers WebShop success from 79.2\% to 69.4\%. Table~\ref{tab:vd-feedback} shows that, on the same logs, SDR reaches 77.83\% Macro and exceeds inverse propensity weighting by 1.63 points. Paired regression risk falls from 1.63\% to 1.30\%. Paired examples identify regressions while randomized paths add outcome evidence. Together, they improve Macro by 4.88 points over paired replay alone. Held-out QA gains 3.3 points.

\subsubsection{The Counterfactual Value of Intervention}\label{sec:4.3.3}

\begin{figure}[!htbp]
\centering
\includegraphics[width=.65\linewidth]{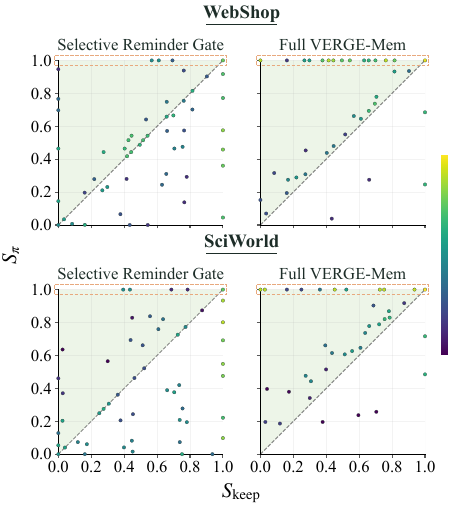}
\caption{\textbf{Paired scores on WebShop and SciWorld.} Each point compares the original proposal (\(S_{\mathrm{keep}}\)) with the policy outcome (\(S_\pi\)). Points above the diagonal show score increases. Dashed boxes mark full credit under the policy. Color indicates local density in the displayed sample (Appendix~\ref{app:vd-decisions}).}
\label{fig:intervention-outcomes}
\end{figure}

Intervention success alone does not reveal whether the original proposal would have succeeded. Figure~\ref{fig:intervention-outcomes} pairs both outcomes for selective reminders and full VERGE-Mem. A rescue requires turning failure into success.

The frozen actor succeeds on \(5.2\%\) of SciWorld runs from the initial state (Table~\ref{tab:main-results}). Table~\ref{tab:d2-paired} evaluates eligible checkpoints instead. Regression means the reference policy succeeds from that checkpoint and the intervention fails. Both rates use all pairs, including ties (Appendix~\ref{app:vd-decisions}).

\begin{figure}[!htbp]
\centering
\includegraphics[width=\linewidth]{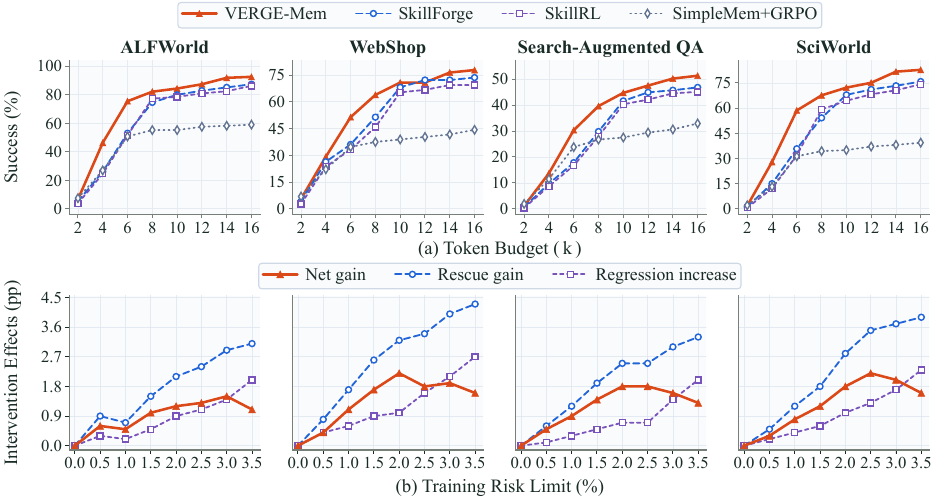}
\caption{\textbf{Budget efficiency and risk sensitivity of action-conditioned intervention.} (a) Success curves over token-budget settings. (b) Changes in rescue and regression rates relative to training with \(\delta=0\); their difference is the net success gain. Table~\ref{tab:vd-limits} reports the selected risk limits.}
\label{fig:risk-budget}
\end{figure}

At matched query counts, the \(5.27\)-point success gain combines \(3.74\) points from rescues and \(1.53\) from fewer regressions. The gate can keep the proposal when evidence rules out the failure.

\subsection{How Budget and Risk Shape Intervention Gains}\label{sec:4.4}

Queries cost tokens; revisions can cause regressions. Figure~\ref{fig:risk-budget} and Table~\ref{tab:vd-limits} show the resulting budget and risk tradeoffs.

\begin{table}[!htbp]
\centering
\fontsize{9pt}{10.7pt}\selectfont
\setlength{\aboverulesep}{2pt}\setlength{\belowrulesep}{2pt}
\setlength{\tabcolsep}{2pt}
\renewcommand{\arraystretch}{1.0}
\begin{tabular*}{\columnwidth}{@{\extracolsep{\fill}}lccccc@{}}
\toprule
Benchmark & \(\delta\) & \(H\) & \(H_{95}^{+}\) & \(C_{\rm ex}\) & Saving \\
\midrule
ALFWorld & 3.0 & 1.49 & 2.84 & 7.38 & 41.4 \\
WebShop & 2.0 & 1.16 & 1.76 & 4.40 & 38.9 \\
Search QA & 2.0 & 1.30 & 1.50 & 2.97 & 40.9 \\
SciWorld & 2.5 & 1.41 & 2.37 & 6.99 & 41.0 \\
\bottomrule
\end{tabular*}
\caption{\textbf{Held-out risk and compute.} All entries are percentages. \(\delta\) is the training risk limit; \(H\) and \(H_{95}^{+}\) are observed regression risk and its one-sided 95\% task-bootstrap upper bound. \(C_{\rm ex}\) is excess tokens relative to Preserve. Saving averages the matched-performance token-budget savings against SkillForge, SkillRL, and SimpleMem+GRPO within each suite.}
\label{tab:vd-limits}
\end{table}

\textbf{Budget at matched performance.} We linearly interpolate the curves in Figure~\ref{fig:risk-budget}(a) to estimate where VERGE-Mem reaches the peak score of each of the three strongest memory-augmented RL baselines. Savings average 40.5\% across twelve targets (Appendix~\ref{app:vd-budget}). On ALFWorld, VERGE-Mem reaches SkillRL's 86.2\% target at about 11.27k tokens versus 16k. Appendix~\ref{app:vc-cost} defines token accounting.

\textbf{Risk and rescue.} Net gain peaks at an intermediate risk limit. On WebShop it falls from 2.2 points at \(\delta=2.0\%\) to 1.6 at 3.5\% as regressions rise. All held-out risk bounds in Table~\ref{tab:vd-limits} satisfy their limits. Excess tokens stay within 2.97\%--7.38\% against a 10\% budget. The constraint keeps rescues from masking harm.

On Qwen2.5-7B, \(G=41.85\%\) and \(H=1.30\%\); \(9.68\%\) of \textsc{Preserve} successes regress (Table~\ref{tab:vd-conditional-risk}). Among \textsc{Preserve} successes with an intervention, the regression rate \(S\!\to\!F\) is \(17.90\%\) for 7B versus \(14.4\%\) for 14B (Table~\ref{tab:d4-backbones}).

\textbf{Repeated intervention.} Training constrains risk at logged checkpoints. We evaluate cumulative intervention effects on complete held-out episodes. Lifting the one-intervention cap raises Macro by 22.89 percentage points and overall harm by 0.09 points. A four-intervention cap yields 75.25\% Macro and 1.29\% harm. The full policy reaches 77.83\% and 1.30\%. Retraining on deployment checkpoints yields 77.65\% and 1.32\% (Table~\ref{tab:vd-sequential}).

\section{Conclusion}\label{sec:5}

VERGE-Mem learns when to intervene by evaluating the action a language agent already plans to take. Accounting for that action reduces regressions at equal reminder counts. Using past failures to select queries improves success at equal query counts. Across four benchmarks, VERGE-Mem outperforms the strongest baseline by 4.6 percentage points on average. Estimated token budget savings average 40.5\% across twelve comparisons at matched performance. A past failure can tell an agent what to check even when the right decision is to keep the original action.

\section*{Code Availability}
We plan to release the code upon acceptance.

\section*{Limitations}

VERGE-Mem evaluates replayable failures with one read-only probe per decision. Future work can extend verification beyond replay and support longer diagnostics. It can also estimate risk from sparser paired feedback and value partial progress alongside terminal success.

\FloatBarrier
{\normalsize
\bibliographystyle{vergemem_natbib}
\bibliography{references}
}

\clearpage
\raggedbottom
\makeatletter
\if@fleqn\@fleqnfalse\fi
\makeatother
\setlength{\emergencystretch}{1em}

\appendix
\captionsetup[table]{position=bottom,skip=3pt}
\setlength{\textfloatsep}{12pt plus 2pt minus 2pt}
\setlength{\intextsep}{10pt plus 2pt minus 2pt}
\setlength{\floatsep}{10pt plus 2pt minus 2pt}
\newcommand{\AppendixTableStyle}{%
\centering
\fontsize{9pt}{10.7pt}\selectfont
\setlength{\aboverulesep}{2pt}\setlength{\belowrulesep}{2pt}
\setlength{\tabcolsep}{2pt}
\renewcommand{\arraystretch}{1.0}
}
\numberwithin{equation}{section}
\renewcommand{\theHequation}{verge\thesection.\arabic{equation}}
\newcommand{\VAheading}{\section{Memory Construction and Experimental Protocol}\label{app:verge-setup}}
\VAheading
This section details VERGE-Verify and the task isolation used throughout evaluation.

\subsection{Data partitioning and task isolation}
\label{app:va-split}
All trajectories and replay branches of a task share one split. For each dataset in Table~\ref{tab:va-split}, we reserve tasks for memory construction. Of the remaining development tasks, 20\% qualify probes and 60\% train the gate. The final 20\% select a policy checkpoint.

\begin{table}[!htbp]
\AppendixTableStyle
\begin{tabular*}{\columnwidth}{@{\extracolsep{\fill}}lcccc@{}}
\toprule
Dataset & Bank & Qual. & Fit & Val.\\
\midrule
ALFWorld & 1,400 & 400 & 1,200 & 400\\
WebShop & 3,200 & 700 & 2,100 & 700\\
SciWorld & 700 & 280 & 840 & 280\\
\midrule
NQ & 4,000 & 500 & 1,500 & 500\\
HotpotQA & 4,000 & 500 & 1,500 & 500\\
\midrule
\textbf{Total} & 13,300 & 2,380 & 7,140 & 2,380\\
\bottomrule
\end{tabular*}
\caption{Allocation of development tasks.}
\label{tab:va-split}
\end{table}

We hold out all test tasks listed in Table~\ref{tab:va-test} throughout development. The gate trained on NQ and HotpotQA transfers to five other QA datasets without retraining. We evaluate the full policy and its ablations on identical tasks using the same five gate training seeds. Each selected checkpoint runs once per task. We report the mean and sample standard deviation across seeds.

\begin{table}[!htbp]
\AppendixTableStyle
\begin{tabular*}{\columnwidth}{@{\extracolsep{\fill}}llc@{}}
\toprule
Dataset & Task type & Test\\
\midrule
\rowcolor[gray]{.94}\multicolumn{3}{l}{\textit{Interactive tasks}}\\
\addlinespace[2.5pt]
ALFWorld & Household & 134\\
WebShop & Shopping & 500\\
SciWorld & Science & 270\\
\addlinespace[2.5pt]
\rowcolor[gray]{.94}\multicolumn{3}{l}{\textit{In-domain QA}}\\
\addlinespace[2.5pt]
NQ & Single-hop & 500\\
HotpotQA & Multi-hop & 800\\
\addlinespace[2.5pt]
\rowcolor[gray]{.94}\multicolumn{3}{l}{\textit{Transfer QA}}\\
\addlinespace[2.5pt]
TriviaQA & Single-hop & 500\\
PopQA & Single-hop & 500\\
2WikiMultiHopQA & Multi-hop & 800\\
MuSiQue & Multi-hop & 800\\
Bamboogle & Multi-hop & 125\\
\midrule
\textbf{Total} & & \textbf{4,929}\\
\bottomrule
\end{tabular*}
\caption{Distinct test tasks by evaluation setting.}
\label{tab:va-test}
\end{table}
\subsection{Failure memory extraction}
\label{app:va-construction}
We design the extraction prompts and environment interfaces for each suite. In the main experiments, VERGE-Mem uses Qwen2.5-7B-Instruct for online action generation. The frozen extractor in Figure~\ref{fig:va-extractor} proposes a single-action repair, using successful runs on the same task when available. Record generation and verification are automated.

\begin{figure}[!htb]
\centering
\begingroup
\definecolor{VAink}{HTML}{21232B}
\definecolor{VAamber}{HTML}{FAE8B9}
\definecolor{VAgreen}{HTML}{CEEFCC}
\definecolor{VAlong}{HTML}{383E47}
\definecolor{VAaccent}{HTML}{463B65}
\newcommand{\VAlead}[1]{\par{\setlength{\parskip}{8pt}\noindent}\textbf{#1}\enspace}
\newcommand{\VAinput}[5]{%
 \begin{tikzpicture}[baseline=(box.north)]
 \node[fill=#1,rounded corners=5pt,inner xsep=5pt,inner ysep=5pt,outer sep=0pt] (box) at (0,0)
 {\begin{minipage}[t][90pt][t]{\dimexpr.5\linewidth-13pt\relax}
 \raggedright\fontsize{9.5}{12}\selectfont\textbf{#3}\par\setlength{\parskip}{2pt}
 #4\par\vfill
 \textbf{[#5]}
 \end{minipage}};
 \node[circle,fill=VAlong,text=white,inner sep=0pt,minimum size=11.3pt,font=\sffamily\bfseries\fontsize{8.2}{9.5}\selectfont] at ([xshift=-10pt,yshift=0pt]box.north east) {#2};
 \end{tikzpicture}}
\begin{tikzpicture}
\node[anchor=north west,inner sep=0pt,outer sep=0pt] (record) at (0,0) {%
  \begin{minipage}{\dimexpr\linewidth-15pt\relax}
  \raggedright\color{VAink}\fontfamily{phv}\fontsize{9.5}{12}\selectfont
  \setlength{\parindent}{0pt}\setlength{\parskip}{0pt}
  Your task is to explain why an attempt failed and propose one action that could avert the failure within the remaining budget.\par
  \medskip
  \noindent\VAinput{VAamber}{A}{Failed attempt}{Look for an invalid or repeated action, or a step with no visible progress.}{failed}\hfill%
  \VAinput{VAgreen}{B}{Successful runs}{Compare the failed action with any successful alternatives on the same task.}{successes}\par
  \medskip
  Select one step from \texttt{eligible\_step\_indices}. Describe the observed symptom and explain how the recorded action could have produced it.
  \VAlead{Counterfactual repair.}Choose a different action of the same type. Copy its command verbatim from the admissible actions at the selected step.
  \VAlead{Conditions for reuse.}Use public facts or match regular expressions against the instruction, observation, or history at that step. Replace incidental object names with their roles in the task.\par
  \smallskip
  List at least one condition that holds at this step. Specify exceptions that are absent here but would rule out the repair elsewhere.
  \VAlead{Output format.}Return a JSON object with one record in the \texttt{candidates} array.\par
  \smallskip
  \begingroup
  \setlength{\tabcolsep}{0pt}\renewcommand{\arraystretch}{1.08}
  \fontsize{8.6}{13}\selectfont
  \begin{tabular*}{\linewidth}{@{\extracolsep{\fill}}>{\color{VAaccent}\ttfamily\fontsize{8.1}{10}\selectfont}ll@{}}
  step\_index & Selected step in the trace\\
  failure\_signature & Observable symptom\\
  mechanism & Testable explanation\\
  correction & Action type and command\\
  positive\_conditions & Required conditions\\
  exclusion\_conditions & Exceptions to the repair\\
  scope & Contexts for reuse\\
  \end{tabular*}\par
  \endgroup
  \end{minipage}};
\coordinate (frameNW) at ([xshift=-7pt,yshift=12pt]record.north west);
\draw[draw=VAink,rounded corners=7pt,line width=.6pt,dash pattern=on 1.6pt off 1.65pt]
  (frameNW) rectangle ([xshift=7pt,yshift=-7pt]record.south east);
\node[anchor=west,draw=VAink,fill=white,rounded corners=3pt,line width=.45pt,
  inner xsep=5pt,inner ysep=2.7pt,text=VAink] at ([xshift=9pt]frameNW)
  {\fontfamily{phv}\fontsize{9.6}{10.5}\selectfont\bfseries Repair extractor};
\end{tikzpicture}%
\endgroup

\caption{Repair extraction prompt. Condensed template for text actions. A shows the failed trajectory and B shows optional same-task successes.}
\label{fig:va-extractor}
\end{figure}
\subsection{Counterfactual repair verification}
\label{app:va-admission}
We represent a verified memory for failure mechanism \(f\) by the tuple
\begin{equation}\label{eq:memory-record}
  m = \bigl(F_f,\,g_f,\,r_m,\,\mathcal D_m\bigr).
\end{equation}
The system builds \(F_f\) from the required and exclusion conditions on observable evidence and \(g_f\) from the failed action's pattern. The record pairs verified repair \(r_m\) with templates \(\mathcal D_m\) that qualify independently under Section~\ref{app:va-probes}. For example, replay may show that choosing the requested capacity repairs a purchase. A probe may still fail to identify the selected capacity. Then \(\mathcal D_m=\varnothing\), but the memory can still support a reminder.

We replay each repair in \(K=8\) pairs, matching the checkpoint, budget and seed within each pair and varying seeds across pairs. A pair supports \(f\) if the original action reproduces the recorded symptom and the repair prevents it. \(\operatorname{\textsc{Supported}}(m)\) holds when at least five of the eight replay pairs support \(f\). Admission to \(\mathcal M_v\) requires both \(\operatorname{\textsc{Supported}}(m)\) and a mean net-return gain of at least \(\tau_{\mathrm{src}}\), set to \(0.70\) by default. When both runs succeed, only token and interaction costs change the return.

\Needspace*{7\baselineskip}
Let \(\mathcal I_{\rm src}(m)\) contain the source task identifiers for record \(m\). Merged records use their union. For held-out task identifiers \(\mathcal I_{\rm test}\), we require
\begin{equation}\label{eq:source-disjointness}
 \Bigl|\mathcal I_{\rm test}\cap\bigcup_{m\in\mathcal M_v}\mathcal I_{\rm src}(m)\Bigr|=0.
\end{equation}
\subsection{Diagnostic probe qualification}
\label{app:va-probes}

For each task in the qualification split,
we determine whether the failure condition
\(F_f\) holds independently of the probe reply.
Qualification labels come from predicates on replayed states in ALFWorld, reference product constraints in WebShop, experimental state predicates in SciWorld, and annotated evidence relations in Search QA.
For each candidate template \(\bar d\), decoder
\(D_{\bar d}\) labels the reply positive or negative.
It may also return inconclusive \(\bot\).
The gate encodes positive, negative and inconclusive replies as \(+1\), \(-1\) and \(0\), respectively (Appendix~\ref{app:vb-config}).
A template enters \(\mathcal D_m\) only if it preserves
the task-relevant state and terminal status.
It must attain balanced accuracy of at least
\(\tau_{\mathrm{BA}}\) and have support from
at least \(G_{\min}\) distinct task groups in
each class. Repeated queries within a group
count once toward class support.

Let \(N_{y,r}\) count replies from truth class
\(y\in\{0,1\}\) decoded as \(r\).
The class total \(N_{y,\cdot}\) includes inconclusive replies.
The value \(G_y\) counts supporting task groups. The qualification
criteria are
\begin{equation}\label{eq:2}
\frac12\sum_{y=0}^1
\frac{N_{y,y}}{N_{y,\cdot}}
\ge\tau_{\mathrm{BA}},
\quad
\min_y G_y\ge G_{\min}.
\end{equation}

\begin{table}[!htbp]
\AppendixTableStyle
\begin{tabular*}{\columnwidth}{@{\extracolsep{\fill}}lcccc@{}}
\toprule
Suite & Proposed & Qualified & BA (\%) & \(\kappa\) (\%)\\
\midrule
ALFWorld & 8 & 4 & 86.0 & 94.0\\
WebShop & 14 & 9 & 88.2 & 95.6\\
SciWorld & 7 & 4 & 83.8 & 91.9\\
Search QA & 12 & 7 & 81.9 & 91.4\\
\bottomrule
\end{tabular*}
\caption{Probe qualification and reliability.}
\label{tab:va-probes}
\end{table}

We reserve 13,300 tasks for memory construction (Table~\ref{tab:va-split}). The default cutoff retains 59.6\% of distinct repairs supported by replay (Table~\ref{tab:vb-thresholds}). The bank summary lists 1,490 verified records, one per distinct repair. ALFWorld contributes 179 records, WebShop 477, Search QA 715 and SciWorld 119. For proposals with a retrieved record, trigger match rates are 59.26\%, 64.23\%, 42.13\% and 52.34\%, in that order.

Of 41 distinct probe templates, 24 qualify (Table~\ref{tab:va-probes}). Balanced accuracy weights classes equally and counts inconclusive replies as errors. Coverage \(\kappa\) is the share of conclusive replies. We average both over qualified templates per suite. Figure~\ref{fig:vd-decisions}(e) gives test accuracy on conclusive replies.

\paragraph{Probe access.}
Agents share read-only tools within each suite. Appendix~\ref{app:vc-implementation} tests native actions alone. A trigger match flags a risk in the proposal. The record specifies what to check, and the gate decides whether the evidence warrants revision.

\emph{ALFWorld.} The agent uses \texttt{examine} or \texttt{look} to inspect an accessible object or its surroundings. It uses \texttt{inventory} to inspect held items.

\emph{WebShop.} A catalogue query reads public attributes of an identified listing or variant. For example, the agent can check a listing's category before opening its page (Figure~\ref{fig:va-webshop}). The query leaves the selected options unchanged.

\emph{SciWorld.} A check returns the observable state of an identified object or a reading from an instrument in the current setup.

\emph{Search QA.} The gate evaluates each eligible proposal across retrieval rounds until answer submission or budget exhaustion. All searches use the same retriever and corpus and return three passages per query.

\paragraph{Probe costs.}
A probe costs one interaction plus the tokens used to request and process evidence, even on \textsc{Keep}. The gate reserves one further interaction for the action itself. In WebShop, a catalogue lookup and a subsequent click therefore cost two interactions.

\paragraph{Information returned by a probe.}
In WebShop, the actor proposes \texttt{search} or \texttt{click}. The controller can separately request a read-only preview. For a proposed search, the catalogue ranks candidates using the request and public listing fields. The reply gives an identifier and title. It also reports price and options with feature excerpts. The catalogue projection excludes reward attributes and the price sampled for scoring. In Figure~\ref{fig:va-webshop}, the words \emph{lounge pants} reveal the mismatch before the agent opens the item page.

In SciWorld, a legal \texttt{look at} command must identify a single accessible object. The adapter resolves that object through the simulator and reads its description without advancing time. For example, the conductivity check reports the bulb's appearance. The policy must infer the material's conductivity from that observation.

In ALFWorld, the adapter replays action history in a separate instance. It checks the reproduced checkpoint and returns inspection text. In Search QA, a follow-up query returns passages. The evaluator scores the submitted answer separately.

\space 
\subsection{Memory-guided catalogue search}
\label{app:va-record}
Figure~\ref{fig:va-webshop} illustrates the verified memory structure in Eq.~\eqref{eq:memory-record}. The proposed search activates the action trigger \(g_f\). The failure predicate \(F_f\) tests whether the top result belongs to the wrong category. While the category is unknown, the gate selects a template from \(\mathcal D_m\) to query the product type.

\begin{figure}[!htb]
\centering
\begingroup
\definecolor{VAink}{HTML}{21232B}
\definecolor{VAamber}{HTML}{FAE8B9}
\definecolor{VAgreen}{HTML}{CEEFCC}
\definecolor{VAblue}{HTML}{E4EFF9}
\definecolor{VAaccent}{HTML}{463B65}
\definecolor{VAlong}{HTML}{383E47}
\newcommand{\VAphase}[5]{%
  \node[phase,fill=#3] (p#1) at (#2) {\hyphenpenalty=10000\relax%
    \textbf{#4}\par{\setlength{\parskip}{1.5pt}\noindent}#5};
  \coordinate (y#1) at ([xshift=-10pt,yshift=-10.2pt]p#1.north west);}
\begin{tikzpicture}[
  phase/.style={anchor=north west,rounded corners=4pt,
    outer sep=0pt,inner xsep=4pt,inner ysep=3.2pt,
    text width=\dimexpr\linewidth-39pt\relax,align=left,
    text=VAink,font=\fontfamily{phv}\fontsize{9.5}{11.1}\selectfont}]
  \VAphase{1}{0,0}{white}{Task and proposed action}{%
    The user wants a red floral dress in size 1X for less than \$60. The actor proposes a search for matching dresses.}
  \VAphase{2}{[yshift=-4pt]p1.south west}{VAamber}{Retrieved failure memory}{%
    Listings in different categories can share a size and price range. Before opening the first result, check whether it belongs to the requested category.}
  \VAphase{3}{[yshift=-5pt]p2.south west}{VAblue}{Read-only catalogue probe}{%
    The gate requests the product type and attributes of the leading result from the public catalogue.\par\smallskip
    \textbf{Reply}\enspace Turquoise lounge pants, 1X, \$32.}
  \VAphase{4}{[yshift=-4pt]p3.south west}{white}{Diagnosis}{%
    Size 1X matches, and \$32 is within budget. Both the garment type and color conflict with the request. The pattern is unknown.}
  \VAphase{5}{[yshift=-4pt]p4.south west}{VAgreen}{Evidence-conditioned revision}{%
    The gate requests a revision. The actor generates one action at a time to open the sundress page, select red floral and size 1X, and buy the dress. The executor submits each action to WebShop.\par\smallskip
    \textbf{Success}\enspace 6 tool steps in total.}
  \draw[VAaccent!30,line width=.8pt] (y1)--(y5);
  \foreach \i in {1,2,3,4,5}{
    \node[circle,fill=VAlong,text=white,inner sep=0pt,minimum size=13pt,
    font=\sffamily\bfseries\fontsize{8.2}{9.5}\selectfont] at (y\i) {\i};}
  \draw[draw=VAink,rounded corners=7pt,line width=.6pt,
    dash pattern=on 1.6pt off 1.65pt]
    ([xshift=-23pt,yshift=10pt]p1.north west) rectangle
    ([xshift=7pt,yshift=-7pt]p5.south east);
  \node[anchor=west,draw=VAink,fill=white,rounded corners=3pt,line width=.45pt,
    inner xsep=5pt,inner ysep=2.7pt,text=VAink] at ([xshift=-14pt,yshift=10pt]p1.north west)
    {\fontfamily{phv}\fontsize{9.6}{10.5}\selectfont\bfseries WebShop\enspace\textcolor{VAaccent}{35647}};
\end{tikzpicture}%
\endgroup

\caption{Evidence-guided revision in WebShop task 35647. Stage 2 summarizes the retrieved memory. Stage 3 shows the catalogue reply.}
\label{fig:va-webshop}
\end{figure}

The category mismatch alone establishes \(F_f\). A different variant could resolve a color mismatch, but every variant here would still be a pair of pants. The repair \(r_m\) therefore changes the listing.
\space 
\subsection{Evaluation protocol}
\label{app:va-eval}
\providecommand{\VAref}[2]{\ifcsname r@#1\endcsname\ref{#1}\else#2\fi}
 All ablations share the frozen actor and tasks under matched limits and token accounting. Native-only Probe restricts the available tools. Macro weights benchmarks equally (Table~\ref{tab:va-scoring}). Overall \(H\) weights task--seed pairs equally. WebShop's auxiliary score is mean reward on a \mbox{0--100} scale with partial credit. Search QA averages accuracy across seven datasets. The transfer average excludes NQ and HotpotQA.

\begin{table}[!htbp]
\AppendixTableStyle
\begin{tabular*}{\columnwidth}{@{\extracolsep{\fill}}lllc@{}}
\toprule
Suite & Evidence & Criterion & Metric\\
\midrule
ALFWorld & Object state & Goal reached & SR\\
WebShop & Item attributes & Full reward & SR\\
SciWorld & Observed effects & Goal reached & SR\\
Search QA & Retrieved text & Correct answer & Macro acc.\\
\bottomrule
\end{tabular*}
\caption{Representative evidence and scoring criteria by suite. SR denotes success rate.}
\label{tab:va-scoring}
\end{table}

Relative to \textsc{Preserve}, rescue \(G\) is the share of all paired trials with outcome \(0\!\to\!1\). Harm \(H\) is the share with \(1\!\to\!0\). We report \(S\!\to\!F\) among intervened trials that succeed under \textsc{Preserve}.

\paragraph{Interaction limits and token costs.}
Across all four suites, main evaluation and counterfactual replay episodes end at task completion or after 50 interactions. Each environment action and each probe counts once. Cumulative tokens are uncapped. The cross-agent comparison in Appendix~\ref{sec:d4-generalization} uses separate limits. Equation~\eqref{eq:1} counts all input and output tokens, including repeated context and verification calls. Figure~\ref{fig:framework}(b) reports this total per branch, with 138,573 tokens for \textsc{Remind}. Figure~\ref{fig:risk-budget}(a) separately tests per-task budgets of 2k--16k tokens. We tally model requests and tool calls separately. Table~\VAref{tab:ablation}{3} reports mean token use per task relative to the full policy on the same benchmark. Let \(b_m(s)\) be the first budget at which method \(m\) attains score \(s\). The relative budget saving at score \(s\) is
\begin{equation}\label{eq:budget-saving}
  \mathrm{Savings}(s) =
  \left(1-\frac{b_{\mathrm{full}}(s)}{b_{\mathrm{base}}(s)}\right)\times 100\%.
\end{equation}

\newcommand{\VCref}[2]{\ifcsname r@#1\endcsname\ref{#1}\else#2\fi}
\newcommand{\VCpaper}[2]{\href{#1}{\textcolor{black}{#2}}}
\newcommand{\VBheading}{\section{Counterfactual Gate Training and Sensitivity}\label{app:gate}}
\VBheading
This section specifies the shared gate in VERGE-Decide and its training in VERGE-Learn.

\begingroup
\makeatletter
\if@fleqn\@fleqnfalse\fi
\makeatother
\newcommand{\VBgroup}[2]{\rowcolor[gray]{.94}\multicolumn{#1}{@{}l}{\hspace{2pt}\itshape #2}\\}
\subsection{Counterfactual supervision}
\label{app:vb-supervision}
We pair intervention \(z\) with \textsc{Preserve} \(P\) at the same checkpoint. For binary terminal outcomes, \(L_G=Y_z(1-Y_P)\) and \(L_H=Y_P(1-Y_z)\), so \(L_G-L_H=Y_z-Y_P\). Subtracting the change in rollout costs gives Eq.~\eqref{eq:1}. Both \mbox{\textsc{Keep}} and \mbox{\textsc{Revise}} share the reply \(o\) and the query cost. To score probe \(d\) in task fold \(F\), we use the observed return \(R(d,o,s_{-F}(x_t^{(1)},d,o))\) when available. The selector \(s_{-F}\) learns from other folds and sees \(o\). The initial gate predicts this return before observing \(o\).

\subsection{Gate architecture and optimization}
\label{app:vb-config}
\paragraph{Feature encoding.}
For each candidate, the implementation constructs 95 features.
They encode the decision stage and candidate type.
They also cover task context and the proposed action. Other features describe the retrieved record and remaining budgets.
We apply \(\log(1+x)\) to lengths and costs as well as budget counts.
The proposal and query each use 16 signed hashing bins normalized by word count.
Query text includes the template name and bound text.
Memory features include retrieval similarity and proposal--repair overlap.
They also encode exposure and applicability.
Each probe carries a cost limit. Reliability and coverage enter as separate features.
Reply features enter only after the probe.
Fixed contrasts reduce the input to 84 dimensions.
Positive judgments map to \(+1\) and negative judgments to \(-1\).
Unresolved judgments map to \(0\).

\paragraph{Shared scorer.}
A single MLP serves both stages. An affine layer maps the 84 inputs to
128 hidden units with a \(\tanh\) activation. A second affine layer
produces a net return estimate and regression logit.
It also produces a policy logit \(\ell_\theta(x,u)\) for each candidate \(u\). We apply softmax to the
policy logits across feasible candidates. Each stage scores its candidates
in one batch without an LLM call. The number of candidate scores per
checkpoint is \(\mathcal{O}(1+|\mathcal{D}_t|)\).

\paragraph{Optimization.}
We freeze the actor and ranker. We cross-fit by task across five folds
and keep all branches of a checkpoint together. At stage \(j\), cross-fitted return predictions yield the target \(p_j^*=\operatorname{softmax}(q_j/T_{\mathrm{SFT}})\) over feasible actions with \(T_{\mathrm{SFT}}=0.10\). The policy term in \(\mathcal L_{\mathrm{SFT}}\) is the cross-entropy \(-\sum_u p_j^*(u)\log\pi_\theta(u\mid I_j)\). Paired outcomes supervise the regression head through weighted binary cross-entropy. We evaluate
the gate on validation tasks after each epoch.

\begin{table}[H]
\AppendixTableStyle
\begin{tabular*}{\columnwidth}{@{\extracolsep{\fill}}lc@{}}
\toprule
Hyperparameter & Value\\
\midrule
Base model & Qwen2.5-7B-Instruct\\
Optimizer & AdamW\\
Learning rate & \(3\times10^{-4}\)\\
Batch size & 32\\
Epochs & 5\\
Weight decay & 0.01\\
Warmup & 10\% of steps\\
\addlinespace[2.5pt]
KL coefficient \(\eta\) & \(5\times10^{-3}\)\\
Utility loss & \(\mathrm{MSE}+\lambda_A\mathcal{L}_{\mathrm{adv}}\)\\
Advantage weight \(\lambda_A\) & 1.0\\
Harm loss & Weighted BCE\\
Default \(w_+\) & 4.0\\
\addlinespace[2.5pt]
Gradient clipping & 1.0\\
Checkpoint selection & Validation set\\
\bottomrule
\end{tabular*}
\caption{Training configuration for \mbox{\textsc{VERGE-Mem}}. The base model remains frozen during both stages.}
\label{tab:vb-config}
\end{table}
\subsection{Value of evidence-conditioned revision}
\label{app:vb-revision}
In Eq.~\eqref{eq:vb-rate}, \(\Delta Q(o)=\bar R(d,o,\mathrm{Revise})-\bar R(d,o,\mathrm{Keep})\). Both gates use the same replacement procedure. Subtracting their values in Eq.~\eqref{eq:3} cancels the common return from keeping and leaves \(\mathbb E_o[(p(o)-\bar p)\Delta Q(o)]\), where \(\bar p=\mathbb E_o[p(o)]\). Let \(V_0\) be the best feasible direct action value. Then
\begin{equation}\label{eq:vb-voi}
\operatorname{VOI}_\theta
 =Q_{\mathrm{ind}}^D-V_0+\operatorname{Cov}_o(p,\Delta Q).
\end{equation}
The probe has positive VOI exactly when the covariance exceeds \(V_0-Q_{\mathrm{ind}}^D\).

\paragraph{VOI and gate optimization.}
At \(x=x_t^{(1)}\), let \(u^\star\) attain \(V_0\). Fix the continuation policy and shift probability \(0\leq\epsilon\leq\pi_\theta(u^\star\mid x)\) from \(u^\star\) to probe \(d\). The \textsc{Preserve} reference cancels, so the change in expected net gain at \(x\) is
\begin{equation}\label{eq:vb-voi-shift}
\Delta J_x=\epsilon\bigl[Q_\theta^D(x,d)-V_0\bigr]=\epsilon\,\operatorname{VOI}_\theta(x,d).
\end{equation}
Training balances this gain against regression risk, excess token use and the KL penalty in Eq.~\eqref{eq:9}. The gate selects actions using the learned policy logits (Algorithm~\ref{alg:verge-gate}). Appendix~\ref{app:vd-controls} evaluates its VOI predictions.
\space 
\newcommand{\vop}[1]{\operatorname{\textsc{#1}}}
Here \(u_d\) is the first-stage choice to issue probe \(d\). After its reply, \(\mathcal A_2(x_t^{(2)})\) contains the feasible continuations from \(\{\textsc{Keep},\textsc{Revise}\}\). In Algorithm~\ref{alg:verge-gate}, \(\vop{ReadOnly}\) also requires that a query preserve task state and terminal status.
\begin{algorithm}[!htb]
\normalsize
\caption{VERGE-Mem training and inference}
\label{alg:verge-gate}
\begin{algorithmic}[1]
\Require Training tasks, frozen \(\pi_0\), limits \(\delta,B\)
\Ensure Verified bank \(\mathcal M_v\) and shared gate \(\pi_{\theta^\star}\)
\Statex \textbf{Offline verification and initialization}
\State \(\mathcal M_v\gets\{m:\widehat\Delta_{\rm src}(m)\ge\tau_{\rm src}\land\vop{Supported}(m)\}\)
\For{\(m\in\mathcal M_v\)}
 \State \(\mathcal D_m\gets\{\bar d\in\mathcal D_m^{\rm cand}:\operatorname{BA}(\bar d)\ge\tau_{\rm BA}\)
 \Statex \(\hspace{4em}\land\min_y G_y(\bar d)\ge G_{\min}\)
 \Statex \(\hspace{4em}\land\vop{ReadOnly}(\bar d)\}\) \Comment{Eq.~\eqref{eq:2}}
\EndFor
\State \((\mathcal D_{\rm pair},\mathcal D_{\rm rand})\gets\vop{Collect}(\pi_0,\mathcal M_v)\) \Comment{Log \(\mu_j\)}
\State \(k_{id}^{\rm oof}\gets s_{-F(i)}(x_i^{(1)},d,o_{id})\) \Comment{Held-out fold}
\State \((q_1,q_2)\gets\vop{FitTargets}(\mathcal D_{\rm pair},\mathcal D_{\rm rand},\{k_{id}^{\rm oof}\})\)
\State \(\theta_{\rm SFT}\gets\arg\min_\theta\mathcal L_{\rm SFT}(\theta;q_1,q_2)\)
\State \(\theta\gets\theta_{\rm SFT},\quad (\alpha_H,\alpha_B)\gets(0,0)\)
\Statex \textbf{Risk-constrained policy updates}
\For{each policy update}
 \State \(\theta\gets\theta+\gamma_\theta\nabla_\theta\widehat{\mathcal L}(\theta,\alpha_H,\alpha_B)\) \Comment{Eq.~\eqref{eq:9}}
 \State \(\alpha_H\gets[\alpha_H+\gamma_H(\widehat H^+-\delta)]_+\)
 \State \(\alpha_B\gets[\alpha_B+\gamma_C(\widehat C_{\rm ex}^+-B)]_+\) \Comment{Eq.~\eqref{eq:vb-dual}}
\EndFor
\State \(\theta^\star\gets\vop{SelectCheckpoint}(\{\theta_j\},\mathcal D_{\rm val})\)
\Statex \textbf{Intervention at checkpoint \(h_t\)}
\State \(a_t^0\sim\pi_0(\cdot\mid c_t)\) \Comment{Before retrieval}
\State \((x_t^{(1)},m_t,e_t,\rho_t)\gets\vop{Prepare}(c_t,a_t^0,\mathcal M_v,b_t)\)
\State \(\mathcal D_t^{\rm legal}\gets\vop{BindLegalProbes}(m_t,c_t,b_t)\)
\State \(\mathcal D_t\gets\{d\in\mathcal D_t^{\rm legal}:e_t=1\land\rho_t=\bot\land b_t^{\rm int}\ge2\}\)
\State \(\mathcal A_t^{(1)}\gets\mathcal A_0(x_t^{(1)})\cup\{u_d:d\in\mathcal D_t\}\)
\State \(u_1\gets\vop{Select}(\pi_{\theta^\star}(\cdot\mid x_t^{(1)}),\mathcal A_t^{(1)})\)
\If{\(u_1=u_d\) for some \(d\in\mathcal D_t\)}
 \State \((o,b_t^+)\gets\vop{Probe}(d,b_t)\) \Comment{Debit query cost}
 \State \(x_t^{(2)}\gets\vop{PostProbe}(x_t^{(1)},d,o,b_t^+)\)
 \State \(u_2\gets\vop{Select}(\pi_{\theta^\star}(\cdot\mid x_t^{(2)}),\mathcal A_2(x_t^{(2)}))\)
 \State \(a_t\gets\vop{Resolve}(u_2,a_t^0,o)\) \Comment{Keep or revise}
\Else
 \State \(a_t\gets\vop{Resolve}(u_1,c_t,a_t^0,m_t)\)
\EndIf
\State \textbf{Execute} \(a_t\)
\end{algorithmic}
\end{algorithm}
\subsection{Risk-constrained policy learning}
\label{app:vb-policy}
In Eq.~\eqref{eq:6}, the gate probabilities for the two continuations condition on the same recorded reply.
Probe \(d\) with reply \(o\) contributes
\begin{equation}\label{eq:probe-branch}
 \pi_\theta(u_d\vert x_t^{(1)})\sum_k
 \pi_\theta(k\vert x_t^{(2)}(o))L(d,o,k).
\end{equation}
For Eq.~\eqref{eq:7}, the logging policy assigns probability \(\mu_j(A_j\mid I_j)>0\) to the observed choice at history \(I_j\). We cross-fit \(\widehat Q_j\) by task and set \(\widehat V_j=\sum_u\pi_\theta(u\mid I_j)\widehat Q_j(I_j,u)\). The cumulative policy ratio is \(\Omega_j=\prod_{s=1}^j\pi_\theta(A_s\mid I_s)/\mu_s(A_s\mid I_s)\). We subtract the \textsc{Preserve} estimate on the same path. For gain and cost, each source receives its share of batch checkpoints as weight.

\paragraph{Support and pairing.}
Both estimators target the same checkpoint distribution. In Eq.~\eqref{eq:probe-branch}, we execute each admissible query under matched conditions and reuse its sampled reply for both continuations. Averaging over checkpoints integrates over replies, so the branch weight contains each gate probability once.

For Eq.~\eqref{eq:7}, each choice assigned positive probability by the target policy must have positive logging probability at the corresponding history. The predictor \(\widehat Q_j(I_j,u)\) estimates the downstream value of \(L\) after choice \(u\) using outcomes from other tasks. A single path contributes to the return and cost estimates. Observing a failure on that path alone cannot establish a regression, which requires knowing that \textsc{Preserve} would have succeeded.

\paragraph{Sampling and weight stability.}
We sample uniformly from the feasible actions in Algorithm~\ref{alg:verge-gate}, giving each direct action and each legal probe probability \(1/|\mathcal A_t^{(1)}|\). After a probe, \textsc{Keep} and \textsc{Revise} each have probability \(1/2\) when both are feasible. Otherwise we select \textsc{Keep} with probability 1. We log each conditional probability and use the weights in Eq.~\eqref{eq:7} without clipping.

\begin{table}[!htbp]
\AppendixTableStyle
\begin{tabular*}{\columnwidth}{@{\extracolsep{\fill}}lcccc@{}}
\toprule
Benchmark & \(N\) & P95 & Max & ESS (\%)\\
\midrule
ALFWorld & 600 & 2.54 & 5.49 & 57.93\\
WebShop & 1,050 & 2.77 & 7.61 & 52.54\\
Search QA & 1,500 & 2.77 & 6.83 & 54.00\\
SciWorld & 420 & 2.60 & 5.04 & 57.87\\
\bottomrule
\end{tabular*}
\caption{\textbf{Unclipped importance weights.} \(N\) counts logged paths. P95, Max and ESS (\% of \(N\)) are averages across runs.}
\label{tab:vb-sdr-weights}
\end{table}

For weights \(w_i\), the effective sample size \(\mathrm{ESS}=(\sum_i w_i)^2/\sum_i w_i^2\) ranges from 52.54\% to 57.93\% of \(N\) across benchmarks (Table~\ref{tab:vb-sdr-weights}).

\paragraph{Local intervention and sequential deployment.}
Let \(\pi_P\) select \textsc{Preserve} at every checkpoint. During collection, \(\pi_P\) generates the prefix and resumes after the designated decision in both paired and randomized rollouts. The index \(j\) in Eq.~\eqref{eq:7} runs over the stages of that decision. The terminal quantity \(L\) includes the consequences of the current decision through the end of the episode.

Let \(s_t=(h_t,a_t^0,b_t)\) record the history and frozen proposal with remaining budgets. Decision \(u\) is direct or specifies a probe and a reply-based continuation rule. Let \(Q^{\pi_P}(s_t,u)\) be the expected remaining net return after \(u\) and subsequent use of \(\pi_P\). This return includes probe replies and the cost of \(u\). With \(V^{\pi_P}(s_t)=Q^{\pi_P}(s_t,P)\), the local advantage is
\begin{equation}\label{eq:vb-local-advantage}
 A^{\pi_P}(s_t,u)=Q^{\pi_P}(s_t,u)-V^{\pi_P}(s_t).
\end{equation}

Let \(\Pi_\theta\) denote the policy that uses the gate's deployment rule at each eligible checkpoint and preserves the proposal elsewhere. Let \(J_{\rm ep}\) denote expected episode net return. For the same initial task distribution and budgets, define \(\Delta J_{\rm ep}=J_{\rm ep}(\Pi_\theta)-J_{\rm ep}(\pi_P)\). The finite-horizon performance difference identity \citep{kakade2002approximately} gives
\begin{equation}\label{eq:vb-episode-gain}
\Delta J_{\rm ep}=\mathbb E_{\tau\sim\Pi_\theta}\left[\sum_{t=0}^{N_\tau-1} A^{\pi_P}(s_t,u_t)\right].
\end{equation}
Here \(N_\tau\) counts decisions through termination. Let \(r_t\) charge the token and interaction costs incurred between consecutive checkpoints and credit task success at termination, as in Eq.~\eqref{eq:1}. Conditional on \(s_t,u_t\), the advantage is the expectation of \(r_t+V^{\pi_P}(s_{t+1})-V^{\pi_P}(s_t)\). Summing cancels intermediate values. The terminal value is zero and both policies share the initial state distribution.

\paragraph{How earlier interventions shift later decisions.}
A revision changes which observations the gate may encounter later. Even \textsc{Keep} can change the feasible choices. With three interactions left, \textsc{Preserve} leaves two after the action. A probe followed by \textsc{Keep} executes the same action but leaves only one interaction. This rules out a probe at the next checkpoint.

The training objective \(J\) in Section~\ref{sec:3.3} averages local gains over logged checkpoints. The weights \(\Omega_j\) in Eq.~\eqref{eq:7} correct for the logging probabilities of choices within that checkpoint. The incoming histories retain their sampling distribution. Equation~\eqref{eq:vb-episode-gain} weights each history by its visitation frequency under \(\Pi_\theta\). Consequently, a large local gain contributes little to episode performance if earlier interventions make that history rare. Equation~\eqref{eq:vb-episode-gain} gives a positive episode-level gain exactly when the expected sum of advantages under deployment is positive. The training constraints apply to logged checkpoints. We measure both task performance and harm on complete held-out episodes (Tables~\ref{tab:vd-limits} and~\ref{tab:vd-sequential}).

\paragraph{Training bounds.}
For \(H\), use \(v_i=\sum_z p_{\theta i}(z)L_{H,i}(z)\) on paired checkpoints. For \(C_{\rm ex}\), use \(v_i=\widehat{\Delta C}_{\rm tok,i}/\bar C_P\) on all checkpoints. We fix \(\bar C_P\) at the estimated training mean of \textsc{Preserve} tokens. For either metric \(V\), let \(\bar v\) be the mean over \(N\) observations. Let \(s_g=\sum_{i\in g}(v_i-\bar v)\) for each of \(N_{\rm task}\) tasks in the batch. With \(a=(1.645/N)\sqrt{N_{\rm task}/(N_{\rm task}-1)}\), the one-sided 95\% normal bound and its gradient are
\begin{equation}\label{eq:vb-upper}
\begin{gathered}
 \widehat V^+=\bar v+a\lVert s\rVert_2,\\
 \nabla_\theta\widehat V^+
 =\nabla_\theta\bar v+
 \frac{a}{\lVert s\rVert_2}\sum_g s_g\nabla_\theta s_g .
\end{gathered}
\end{equation}
For \(N_{\rm task}=1\) or \(s=0\), we use the mean and its gradient. With no pairs we skip the harm term and its dual update. We differentiate through both stages and \(\Omega_j\), fixing \(\mu_j,\widehat Q_j\) and the multipliers.

In Eq.~\eqref{eq:gate-kl}, both policies share the same reply distribution conditional on the query. Let \(D_j\) be the stage-\(j\) divergence and \(p_d=\pi_\theta(u_d\mid x)\), with \(x=x_t^{(1)}\) and \(x_o=x_t^{(2)}(o)\). The divergence at this checkpoint is
\begin{equation}\label{eq:vb-kl}
D_{\mathrm{gate}}(x)=D_1(x)+\sum_d p_d\,\mathbb E_{o\mid d}[D_2(x_o)].
\end{equation}
The dual updates for Eq.~\eqref{eq:9} are
\begin{equation}\label{eq:vb-dual}
\begin{aligned}
\alpha_H &\gets [\alpha_H+\gamma_H(\widehat H^+-\delta)]_+,\\
\alpha_B &\gets [\alpha_B+\gamma_C(\widehat C_{\rm ex}^+-B)]_+ .
\end{aligned}
\end{equation}
Here \([x]_+=\max(0,x)\).

The harm constraint counts regressions separately from rescues. A rescue can improve the objective without reducing the measured harm rate.

\Needspace{5\baselineskip}
\subsection{Intervention settings and policy selection}
\label{app:vb-default}
\begingroup
\newcommand{\BfiveGroup}[1]{\rowcolor[gray]{.94}\multicolumn{3}{@{}l}{\hspace{2pt}\itshape #1}\\}
\begin{table}[!htbp]
\AppendixTableStyle
\begin{tabular*}{\columnwidth}{@{\extracolsep{\fill}}lcc@{}}
\toprule
Hyperparameter & Symbol & Value\\
\midrule
\BfiveGroup{Repair verification and probe qualification}
\addlinespace[2.5pt]
Replay pairs per repair & \(K\) & \(8\)\\
Minimum repair gain & \(\tau_{\rm src}\) & \(0.70\)\\
Minimum balanced accuracy & \(\tau_{\rm BA}\) & \(0.80\)\\
Task groups per class & \(G_{\min}\) & \(20\)\\
\addlinespace[2.5pt]
\BfiveGroup{Utility and constrained optimization}
\addlinespace[2.5pt]
Token cost weight & \(\lambda_C\) & \(5\times10^{-6}\)\\
Interaction cost weight & \(\lambda_T\) & \(5\times10^{-3}\)\\
Risk multiplier step size & \(\gamma_H\) & \(0.50\)\\
Cost multiplier step size & \(\gamma_C\) & \(0.02\)\\
\bottomrule
\end{tabular*}
\caption{Intervention settings.}
\label{tab:vb-default}
\end{table}
In Algorithm~\ref{alg:verge-gate}, \(\vop{Select}\) takes the highest-logit feasible direct action unless a feasible probe wins the comparison. Let \(s_p\) be the pairwise softmax probability of the highest-logit feasible probe against this direct action and \(s_r\) that of \textsc{Revise} against \textsc{Keep}. The gate probes if \(s_p\geq 1-\tau_p\) and, after probing, revises if feasible and \(s_r\geq 1-\tau_r\). The defaults \(\tau_p=\tau_r=0.5\) recover greedy selection. Table~\ref{tab:d4-settings} gives agent-specific settings. For each saved policy checkpoint and seed, we draw 1,000 bootstrap samples of validation tasks within each dataset. Each draw retains all decision points per task and recomputes \(H\) and the ratio of excess to \textsc{Preserve} tokens for the greedy gate. Each bound is the larger of its point estimate and bootstrap 95th percentile. We select the policy checkpoint with the highest mean net gain among those satisfying both limits. If none qualifies, we select no policy. Search QA selection uses NQ and HotpotQA. Table~\ref{tab:vb-operating} reports point estimates and coverage among eligible decisions.

Specifically, a saved policy is eligible when \(\widehat H^+\leq\delta\) and \(\widehat C_{\rm ex}^+\leq B\) on validation tasks. These selection bounds use task resampling. Equation~\eqref{eq:vb-upper} supplies gradients during training.

\begin{table}[!htbp]
\AppendixTableStyle
\begin{tabular*}{\columnwidth}{@{\extracolsep{\fill}}lccccc@{}}
\toprule
& \multicolumn{2}{c}{Limits} & \multicolumn{3}{c}{Validation}\\
\cmidrule(lr){2-3}\cmidrule(l){4-6}
Benchmark & \(\delta\) & \(B\) & Cov. & \(H\) & \(C_{\rm ex}\)\\
\midrule
ALFWorld & 3.0 & 10.0 & 57.8 & 1.55 & 7.2\\
WebShop & 2.0 & 10.0 & 51.4 & 1.14 & 4.8\\
SciWorld & 2.5 & 10.0 & 41.8 & 1.43 & 6.5\\
Search QA & 2.0 & 10.0 & 44.1 & 0.78 & 2.8\\
\bottomrule
\end{tabular*}
\caption{Policy limits and validation metrics. All values are percentages. Excess token use is relative to \textsc{Preserve}.}
\label{tab:vb-operating}
\end{table}
\endgroup
\subsection{Hyperparameter sensitivity}
\label{app:vb-sensitivity}
Macro weights the four suites equally. Table~\ref{tab:vb-utility} varies one weight in Eq.~\eqref{eq:1} at a time and reports changes in calls and tokens per task relative to \textsc{Preserve}.

\begin{table}[!htbp]
\AppendixTableStyle
\begin{tabular*}{\columnwidth}{@{\extracolsep{\fill}}ccccccc@{}}
\toprule
\multicolumn{2}{@{}c}{Weights} & \multicolumn{3}{c}{Metrics (\%)} & \multicolumn{2}{c@{}}{Cost change (\%)}\\
\cmidrule(r){1-2}\cmidrule(lr){3-5}\cmidrule(l){6-7}
\(\lambda_C\) & \(\lambda_T\) & Macro & Cov. & \(H\) & Calls & Tokens\\
\midrule
0.5\(\times\) & 1\(\times\) & 77.94 & 51.4 & 1.45 & +2.03 & +9.05\\
2\(\times\) & 1\(\times\) & 77.59 & 47.6 & 1.22 & +2.08 & +2.42\\
\textbf{1\texttimes} & \textbf{1\texttimes} & \textbf{77.83} & \textbf{49.2} & \textbf{1.30} & \textbf{+1.94} & \textbf{+5.44}\\
1\(\times\) & 0.5\(\times\) & 77.96 & 50.8 & 1.46 & +4.18 & +5.40\\
1\(\times\) & 2\(\times\) & 77.39 & 48.3 & 1.09 & +0.75 & +4.75\\
\bottomrule
\end{tabular*}
\caption{Sensitivity to utility weights. Multipliers refer to Table~\ref{tab:vb-default}. The bold row shows the default weights.}
\label{tab:vb-utility}
\end{table}

\medskip
\noindent\textbf{Admission and qualification.}
Table~\ref{tab:vb-thresholds} varies the minimum repair gain at \(\tau_{\rm BA}=0.80\), then holds the memory bank fixed at \(\tau_{\rm src}=0.70\) and varies the probe qualification threshold. Retention is the fraction of distinct repairs with supporting evidence that pass the gain cutoff.

\begin{table}[!htbp]
\AppendixTableStyle
\begin{tabular*}{\columnwidth}{@{\extracolsep{\fill}}cccccc@{}}
\toprule
\multicolumn{2}{@{}c}{Thresholds} & \multicolumn{4}{c@{}}{Metrics (\%)}\\
\cmidrule(r){1-2}\cmidrule(l){3-6}
\(\tau_{\rm src}\) & \(\tau_{\rm BA}\) & Retention & Macro & Cov. & \(H\)\\
\midrule
0.20 & 0.80 & 92.1 & 77.57 & 49.9 & 1.32\\
0.40 & 0.80 & 78.8 & 77.94 & 49.7 & 1.31\\
0.60 & 0.80 & 70.1 & 78.06 & 49.2 & 1.30\\
\textbf{0.70} & \textbf{0.80} & \textbf{59.6} & \textbf{77.83} & \textbf{49.2} & \textbf{1.30}\\
0.80 & 0.80 & 41.2 & 75.49 & 43.8 & 1.18\\
\midrule
0.70 & 0.70 & 59.6 & 77.94 & 50.2 & 1.39\\
0.70 & 0.75 & 59.6 & 78.07 & 49.4 & 1.35\\
0.70 & 0.85 & 59.6 & 75.59 & 42.7 & 1.17\\
\bottomrule
\end{tabular*}
\caption{Threshold sensitivity. The bold row shows the default for both sweeps.}
\label{tab:vb-thresholds}
\end{table}
\begin{table}[!htbp]
\AppendixTableStyle
\begin{tabular*}{\linewidth}{@{\extracolsep{\fill}}lcccc@{}}
\toprule
Method & Update target & Learning signal & Optimization & Frozen actor\\
\midrule
\VCpaper{https://neurips.cc/virtual/2026/poster/154245}{MemRL} & Episode values & Task reward & \(Q\)-value updates & Yes\\
\VCpaper{https://proceedings.mlr.press/v306/wu26bf.html}{EvolveR} & Actor & Shaped return & SFT \(\to\) GRPO & No\\
\VCpaper{https://neurips.cc/virtual/2026/poster/151649}{SimpleMem+GRPO} & Actor & Group-relative advantage & GRPO & No\\
\VCpaper{https://neurips.cc/virtual/2026/poster/156011}{SkillRL} & Actor & Task reward & SFT \(\to\) GRPO & No\\
\VCpaper{https://neurips.cc/virtual/2026/poster/151649}{SkillForge} & Actor & Task reward & Filtered SFT \(\to\) GRPO & No\\
\textsc{VERGE-Mem} & Gating policy & Counterfactual gain & SFT \(\to\) Lagrangian RL & Yes\\
\bottomrule
\end{tabular*}
\caption{Learning signals and optimization procedures for memory-based RL agents in Table~\VCref{tab:main-results}{1}. In \textsc{VERGE-Mem}, SFT and RL both update the intervention gate.}
\label{tab:vc-optimization}

\end{table}%
\noindent The defaults balance task performance against memory size and regression risk. Raising \(\tau_{\rm src}\) from 0.60 to 0.70 reduces retention by 10.5 percentage points while Macro falls by only 0.23 points. A further increase to 0.80 costs 2.34 Macro points. Raising \(\tau_{\rm BA}\) from 0.75 to 0.80 lowers harm by 0.05 points for a 0.24-point drop in Macro. At 0.85, harm falls by another 0.13 points. Coverage drops by 6.5 points and Macro by 2.24 points.
\space 
\endgroup

\section{Experimental Controls and Statistical Analysis}\label{app:vc}
\subsection{Baseline configurations and optimization}\label{app:vc-baselines}
We evaluate the methods in Table~\ref{tab:main-results}, including Mem0~\citep{chhikara2025mem0}, on the tasks in Table~\ref{tab:va-test} with seeds 42--46. Within each suite, we apply the same interaction limits and count tokens uniformly across methods. Appendix~\ref{app:va-probes} describes the standard tools and Section~\ref{app:vc-implementation} specifies the native interface restriction. Actual query counts depend on the policy. WebShop reports full-reward success and mean reward.
\begin{table}[!htbp]
\AppendixTableStyle
\newcommand{\VCvalue}[2]{\mbox{#1\raisebox{-.20ex}{\fontsize{8pt}{9.5pt}\selectfont\(\,\pm #2\)}}}
\begin{tabular*}{\linewidth}{@{\extracolsep{\fill}}lccccc@{}}
\toprule
\raisebox{-6.5pt}[0pt][0pt]{Configuration} & ALFWorld & WebShop & Search QA & SciWorld & \raisebox{-6.5pt}[0pt][0pt]{Macro}\\
\cmidrule(lr){2-2}\cmidrule(lr){3-3}\cmidrule(lr){4-4}\cmidrule(lr){5-5}
& SR & SR & Acc. & SR & \\
\midrule
Frozen Actor & \VCvalue{11.6}{3.19} & \VCvalue{9.1}{1.04} & \VCvalue{14.6}{0.55} & \VCvalue{5.2}{0.74} & \VCvalue{10.13}{1.11}\\
ReAct + Few-shot & \VCvalue{39.7}{1.44} & \VCvalue{10.7}{1.12} & \VCvalue{20.0}{0.59} & \VCvalue{15.3}{1.09} & \VCvalue{21.41}{0.40}\\
Memory-free Probing & \VCvalue{19.4}{1.58} & \VCvalue{20.3}{1.69} & \VCvalue{22.8}{0.73} & \VCvalue{13.4}{2.38} & \VCvalue{18.98}{0.67}\\
Learned Gate w/o Memory & \VCvalue{59.6}{3.09} & \VCvalue{43.3}{2.25} & \VCvalue{33.2}{0.98} & \VCvalue{41.6}{1.98} & \VCvalue{44.40}{0.81}\\
Unverified Memory & \VCvalue{47.6}{2.76} & \VCvalue{37.8}{1.43} & \VCvalue{27.8}{0.87} & \VCvalue{39.9}{1.99} & \VCvalue{38.28}{1.29}\\
Verified Memory & \VCvalue{54.0}{1.55} & \VCvalue{45.0}{1.53} & \VCvalue{33.6}{0.90} & \VCvalue{43.9}{2.68} & \VCvalue{44.12}{1.15}\\
Memory + Tools w/o Gate & \VCvalue{55.7}{2.34} & \VCvalue{49.8}{1.69} & \VCvalue{38.9}{0.87} & \VCvalue{46.7}{2.63} & \VCvalue{47.75}{1.17}\\
\midrule
w/o Probe & \VCvalue{82.1}{1.58} & \VCvalue{63.9}{2.69} & \VCvalue{39.2}{0.71} & \VCvalue{72.9}{1.35} & \VCvalue{64.53}{0.81}\\
w/o Action Conditioning & \VCvalue{88.7}{2.07} & \VCvalue{70.9}{1.24} & \VCvalue{45.2}{0.34} & \VCvalue{79.6}{1.83} & \VCvalue{71.10}{0.54}\\
w/o Learned Post-Probe Decision & \VCvalue{90.3}{1.18} & \VCvalue{76.4}{1.43} & \VCvalue{46.7}{0.70} & \VCvalue{82.4}{1.65} & \VCvalue{73.95}{0.81}\\
w/o Learned Reminder Selection & \VCvalue{85.1}{2.24} & \VCvalue{65.3}{2.05} & \VCvalue{35.8}{0.46} & \VCvalue{73.4}{1.21} & \VCvalue{64.90}{0.84}\\
w/o Single-Arm SDR & \VCvalue{91.8}{2.11} & \VCvalue{69.4}{0.88} & \VCvalue{49.2}{0.32} & \VCvalue{81.4}{1.84} & \VCvalue{72.95}{0.74}\\
\midrule
\textbf{\textsc{VERGE-Mem}} & \VCvalue{\textbf{93.3}}{1.40} & \VCvalue{\textbf{79.2}}{1.90} & \VCvalue{\textbf{52.5}}{0.59} & \VCvalue{\textbf{86.3}}{1.46} & \VCvalue{\textbf{77.83}}{0.63}\\
\bottomrule
\end{tabular*}
\caption{Frozen-actor controls and ablations. The frozen actor in Table~\ref{tab:main-results} shares the base prompt, action space and interaction limit with Memory + Tools w/o Gate and \textsc{VERGE-Mem}. The latter two share verified memory and tools. We count all input and output tokens without a token cap (Appendix~\ref{app:va-eval}). Entries show mean \(\pm\) sample standard deviation across five seeds (\%). SR denotes success rate and Acc.\ accuracy. Macro weights suites equally.}
\label{tab:vc-seeds}

\end{table}

We select checkpoints for the full policy and its ablations on validation tasks and pair test outcomes by task and seed. SkillRL and SkillForge update both the actor and the skill library (Table~\ref{tab:vc-optimization}). In \textsc{VERGE-Mem}, we freeze the actor and ranker and train the gate on paired replays and randomized trajectories (Appendix~\ref{app:gate}).

\paragraph{Who requests evidence.}
The shared tool inventory defines the available operations at the environment level. The actor's action menu and the controller's diagnostic requests are separate. In Table~\ref{tab:main-results}, SkillForge and SkillRL have the same diagnostic access as \textsc{VERGE-Mem}. Each can preview WebShop listings. They can inspect SciWorld objects without advancing time and examine ALFWorld objects in a separate instance. Each policy decides when to request evidence. For example, the WebShop actor proposes a search or click. A controller can request a catalogue preview before that action (Appendix~\ref{app:va-probes}). In Table~\ref{tab:vc-seeds}, Memory-free Probing lets the actor choose a query from the task history. The memory-free gate learns when to query and how to use the reply. The full gate also uses a retrieved record to identify the relevant check. The \emph{w/o Probe} control retains the gate and reminders but disables diagnostic requests.

\subsection{Controlled intervention protocol}\label{app:vc-implementation}
We fix the history, proposed action and budget across reminder selectors and vary which proposal features they see. For query selection (Table~\ref{tab:d2-paired}), we keep checkpoints with at least two legal probes from the same record. Each selector picks one. Both see the task state and proposal, and only the memory-guided selector sees the record when ranking. Both use the same revision gate. Reply controls mask or shuffle evidence within query type. \textsc{Keep} and \textsc{Revise} share the post-probe state and cost (Appendix~\ref{app:vd-controls}).

\paragraph{Effect of query selection at fixed access.}
The contextual and memory-guided selectors in Table~\ref{tab:d2-paired} each pay for one query. Relative to \textsc{Preserve}, the direct policy gains \(7.15\) percentage points in success. Contextual and memory-guided probing gain \(9.91\) and \(15.18\) points, respectively, corresponding to gains of \(2.76\) and \(8.03\) points over the direct policy. The difference of \(5.27\) points measures the benefit of ranking the same queries with the record at these checkpoints. The full-episode comparison with \emph{w/o Probe} also includes the value of acquiring evidence and deciding when to use it.

Of the \(5.27\) points, \(3.74\) come from additional rescues and \(1.53\) from fewer regressions. The advantage persists after charging for tokens and interactions through termination. The memory-guided selector scores \(14.73\) on the \(100\Delta R\) scale. The contextual selector scores \(9.35\). Appendix~\ref{app:vd-controls} separately tests how much the revision decision depends on the content of the reply.

\begin{table}[!htbp]
\AppendixTableStyle
\begin{tabular*}{\columnwidth}{@{\extracolsep{\fill}}lccccc@{}}
\toprule
\raisebox{-5.7pt}[0pt][0pt]{Configuration} & ALF & WebShop & QA & Sci & \raisebox{-5.7pt}[0pt][0pt]{Macro}\\
\cmidrule(lr){2-2}\cmidrule(lr){3-3}\cmidrule(lr){4-4}\cmidrule(lr){5-5}
& SR & SR & Acc. & SR & \\
\midrule
w/o Probe & 82.1 & 63.9 & 39.2 & 72.9 & 64.53\\
Native-only Probe & 92.1 & 75.0 & 52.5 & 83.6 & 75.80\\
\textbf{\textsc{VERGE-Mem}} & \textbf{93.3} & \textbf{79.2} & \textbf{52.5} & \textbf{86.3} & \textbf{77.83}\\
\bottomrule
\end{tabular*}
\caption{\textbf{Effect of probe access.} The gate can gather evidence through native actions alone or also use read-only diagnostics in the full system. Values are mean scores (\%) across five seeds.}
\label{tab:vc-probe-access}
\end{table}
\paragraph{Native-only Probe.}
To isolate the effect of diagnostic access from architectural differences among the agents in Table~\ref{tab:main-results}, we compare full \textsc{VERGE-Mem} with Native-only Probe with identical interaction limits and token accounting (Table~\ref{tab:vc-probe-access}).
Most of the gain from probing persists when the agent uses only native actions.
Native-only Probe keeps the memory bank and gate. In this ablation, the gate gathers evidence only through native actions. In WebShop, these are search and click. Inspections advance time in SciWorld and run in the live episode in ALFWorld. Each action counts against the interaction budget and subsequent decisions use the resulting state. Search QA keeps the same retriever and returns three passages per query.

Native-only Probe reaches \(75.80\%\) Macro in Table~\ref{tab:vc-probe-access}. This is \(11.27\) points above \emph{w/o Probe} and \(2.03\) below the full system. On WebShop, success rises from \(63.9\%\) to \(75.0\%\) using only search and click. Catalogue access reaches \(79.2\%\).
On WebShop, Native-only Probe exceeds SkillForge by 1.1 points and SkillRL by 3.7 points. On SciWorld, the margins are 2.5 and 4.4 points (Table~\ref{tab:main-results}).

Relative to \emph{w/o Probe}, native actions preserve \(84.7\%\) of the full Macro gain. WebShop shows the largest gap between interfaces at \(4.2\) points. Even there, the agent gains \(11.1\) of the \(15.3\) points over \emph{w/o Probe} without access to catalogue previews.

On Search QA, the full policy already uses the native search interface for follow-up queries (Appendix~\ref{app:va-probes}). Restricting the policy to native actions leaves the retriever, corpus and number of passages per query unchanged. Mean accuracy across the seven datasets rounds to \(52.5\%\) in both settings, compared with \(39.2\%\) when probes are disabled (Table~\ref{tab:vc-probe-access}).

\subsection{Sources of improvement with a frozen actor}\label{app:vc-seeds}
A single correction can turn a failed episode into a success, helping explain the large gain over the frozen base model. The actor may know how to satisfy a prerequisite yet overlook when it applies. Verified memory flags the prerequisite, and the gate decides whether to remind the actor or check the current state. In Figure~\ref{fig:alfworld-intervention}(b), a temperature check redirects the actor from the microwave to the fridge. The gate preserves the actor's next proposal because the cooling action already handles the fridge door. Table~\ref{tab:vd-sequential} shows that a one-intervention cap preserves 66.2\% of the full Macro gain. In Table~\ref{tab:vc-seeds}, actor-controlled use of verified memory and tools raises Macro from 10.13\% to 47.75\%. With the same base prompt, action space, memory, tools and interaction limit, Macro reaches 77.83\% when the gate controls probing and revision.

\paragraph{System and component gains.}
Direct reminders bypass the gate and omit probes. Unverified advice yields 38.28\% Macro. In Table~\ref{tab:vc-seeds}, verified reminders alone raise Macro from 10.13\% to 44.12\%. Letting the gate choose when to intervene raises Macro to 64.53\%. Enabling probes brings it to 77.83\%, a further gain of 13.30 points.

In this sequence, verified reminders account for 50.2\% of the overall gain, selective gating for 30.1\% and probing for 19.6\%. Together, these stages provide a reasonable explanation for the 67.70-point increase in Macro with the actor held fixed.

A separate comparison isolates the decision after a probe. With memory and probing in place, a fixed rule for keeping or revising the proposal achieves 73.95\% Macro. Learning this decision adds 3.88 points.

\paragraph{Memory sources and transfer.}
Appendix~\ref{app:va-split} groups each task with its replays. Equation~\eqref{eq:source-disjointness} excludes test task IDs from all memory sources, including those of merged records. Table~\ref{tab:va-split} lists NQ and HotpotQA as the only sources for the QA bank and gate training. Without retraining, \textsc{VERGE-Mem} outperforms the standalone actor on all five transfer datasets in Table~\ref{tab:qa-breakdown}, raising mean accuracy from 15.0\% to 53.2\%.

\paragraph{Execution at each decision.}
At each step, the frozen actor proposes an action from the current observation and interaction history (Appendix~\ref{app:ve-prompts}). A frozen ranker retrieves at most one record. The gate scores the feasible interventions. \textsc{Reconsider}, \textsc{Remind} and \textsc{Revise} require a second actor call, while \textsc{Preserve} and \textsc{Keep} execute the original proposal. The executor submits the selected action to the environment. The next decision uses the resulting observation (Algorithm~\ref{alg:verge-gate}).

\paragraph{Prompting and memory-free controls.}
Few-shot ReAct~\citep{yao2023react} adds demonstrations without retrieval or a gate, raising Macro from 10.13\% to 21.41\%. When the actor chooses a probe from task history, Macro reaches 18.98\%. A memory-free gate reaches 44.40\%. It decides when to intervene and whether to probe or revise. The full system leads this gate by 33.43 points across the four suites. This gap includes both reminders and memory-guided probing.

\paragraph{Actor versus gate decisions.}
In \emph{Memory + Tools w/o Gate}, the actor controls probing and revision. Disabling probes in \textsc{VERGE-Mem} narrows its Macro lead from 30.08 to 16.78 points (Table~\ref{tab:vc-seeds}). In Figure~\ref{fig:sciworld-conductivity}, the gate prompts the actor to leave the circuit intact and wait. It then accepts the actor's proposed inspection, which reveals a lit bulb.

In SciWorld, all configurations use the same task-specific ordering of valid actions and decision checkpoints. Success rises from 5.2\% to 43.9\% with verified reminders, 72.9\% with selective intervention and 86.3\% with probing.

\space 
\begingroup
\providecommand{\VCref}[2]{\ifcsname r@#1\endcsname\ref{#1}\else#2\fi}
\subsection{Paired performance gains}\label{app:vc-paired}
For each comparison in Table~\ref{tab:vc-suite-gains}, we pair outcomes by task and seed. Within each dataset, we resample tasks with replacement. Each draw keeps all seeds and policies together by task.

The Macro gain over the strongest baseline is statistically significant at the 5\% level. Removing probes yields the largest drop on each interactive suite. On Search QA, removing learned reminder selection has the largest effect.

\begin{table}[!htbp]
\AppendixTableStyle
\begin{tabular*}{\linewidth}{@{\extracolsep{\fill}}lcc@{}}
\toprule
Comparison & Gain & 95\% CI\\
\midrule
Main results & \(+4.58\) & \([3.56,\,5.62]\)\\
Action conditioning & \(+6.73\) & \([5.72,\,7.74]\)\\
Reminder selection & \(+12.93\) & \([11.88,\,14.00]\)\\
Probing & \(+13.30\) & \([12.21,\,14.42]\)\\
Post-probe decision & \(+3.88\) & \([2.95,\,4.83]\)\\
\bottomrule
\end{tabular*}
\caption{Macro gains over the strongest baseline in Table~\ref{tab:main-results} and four ablations in Table~\ref{tab:vc-seeds}, with 95\% paired bootstrap confidence intervals. All values are in percentage points.}
\label{tab:vc-suite-gains}

\end{table}

For policy \(p\), let \(Y^p_{dis}\) denote success on task \(i\) of dataset \(d\) under seed \(s\). The paired gain is
\begin{equation}\label{eq:paired-gain}
\begin{aligned}
g_{di}^{(m)}
 &=\frac{1}{|\mathcal S|}\sum_{s\in\mathcal S}
 \bigl(Y^{\mathrm{full}}_{dis}-Y^{m}_{dis}\bigr),\\
\widehat{\Delta}_{m}
 &=\sum_d\frac{w_d}{n_d}\sum_{i=1}^{n_d}g_{di}^{(m)}.
\end{aligned}
\end{equation}
Here \(m\) denotes the comparison policy and \(n_d\) the test size. The weights \(w_d\) assign equal mass to each suite and split the Search QA mass equally across its datasets.

Quantiles \(Q_q^*\) of the recomputed Macro gains give the pointwise interval
\begin{equation}\label{eq:paired-ci}
 \mathrm{CI}_{1-\alpha}(\widehat{\Delta}_m)
 =\bigl[Q^*_{\alpha/2},\, Q^*_{1-\alpha/2}\bigr].
\end{equation}
\endgroup
\space 
\newcommand{\VCcosttable}{%
\AppendixTableStyle
\begin{tabular*}{\linewidth}{@{\extracolsep{\fill}}lccc@{}}
\toprule
Stage & Wall h & GPU h & Share \%\\
\midrule
\rowcolor[gray]{.94}\multicolumn{4}{@{}l}{\hspace{2pt}\textit{Memory construction}}\\
\addlinespace[2.5pt]
Repair extraction & 3.8 & 3.8 & 3.6\\
Paired verification & 14.1 & 28.1 & 26.2\\
Probe qualification & 0.8 & 0.0 & 0.0\\
\midrule
\rowcolor[gray]{.94}\multicolumn{4}{@{}l}{\hspace{2pt}\textit{Gate training and selection}}\\
\addlinespace[2.5pt]
Feedback collection & 5.5 & 11.0 & 10.2\\
Supervised fitting & 0.6 & 0.6 & 0.6\\
Policy optimization & 0.9 & 0.9 & 0.8\\
Checkpoint selection & 31.5 & 62.9 & 58.6\\
\midrule
\textbf{Total} & \textbf{57.2} & \textbf{107.4} & \textbf{100.0}\\
\bottomrule
\end{tabular*}
\caption{Offline computation by stage. Shares refer to total GPU hours.}
\label{tab:vc-offline}
}

\subsection{Computational cost and efficiency}\label{app:vc-cost}
We implement the intervention gate in PyTorch and conduct experiments on NVIDIA H20 GPUs. Table~\ref{tab:vc-offline} reports the offline cost of building the memory bank and training the gate across five seeds. We count the shared bank and training feedback once. For each candidate repair we replay eight pairs from the same checkpoint, yielding 16 continuations. A repair incurs this cost even if it fails the admission test. Feedback collection covers the additional paired and randomized trajectories used to train the gate.
\begin{table}[!htbp]
\VCcosttable
\end{table}

Wall time counts concurrent execution once. GPU hours sum the time allocated to each device. Checkpoint selection accounts for 58.6\% of GPU hours. Evaluating 2,380 validation tasks after each of five epochs across five seeds yields 59,500 task evaluations. For each seed, we retain the checkpoint with the highest mean net gain among those satisfying the limits in Appendix~\ref{app:vb-default}.

Validation and paired verification account for 84.8\% of GPU hours. Fitting and policy optimization update only the gate and together use 1.4\%.

\paragraph{Inference cost.}
For task \(i\), let \(N_i\) be the number of model requests and \(L_{ij}\) the input and output tokens in request \(j\). Mean token use per task factors into requests per task and tokens per request.
\begin{equation}\label{eq:mean-token-cost}
 \overline{T}
 = \frac{\sum_{i=1}^{n} N_i}{n}
 \cdot \frac{\sum_{i=1}^{n}\sum_{j=1}^{N_i} L_{ij}}
            {\sum_{i=1}^{n} N_i}.
\end{equation}
We count repeated inputs and all probes, including those that confirm the proposed action. Search QA weights its seven datasets equally.

\paragraph{Matched comparisons.}
Table~\VCref{tab:ablation}{3} pairs the full policy with each ablation by task and seed. For ablation \(j\), it reports the token ratio \(\chi_j=\overline T_{-j}/\overline T_{\mathrm{full}}\). Let \(S\) denote success rate on interactive tasks or macro accuracy on Search QA, in percent. The score gain in points and relative token saving are
\begin{equation}\label{eq:matched-comparison}
  S_{\mathrm{full}}-S_{-j}
 \quad\text{and}\quad
  100\bigl(1-1/\chi_j\bigr)\%.
\end{equation}
Appendix~\VCref{app:vd-controls}{D.2} compares probe selectors at one query per eligible checkpoint.
\space 

\begingroup
\newcommand{\VDref}[2]{\ifcsname r@#1\endcsname\ref{#1}\else#2\fi}
\newcommand{\Vgroup}[2]{\rowcolor[gray]{.94}\multicolumn{#1}{@{}l}{\hspace{2pt}\itshape #2}\\}
\newcommand{\Vstyle}{\centering\small\setlength{\tabcolsep}{0pt}%
}

\newcommand{\Vcols}[2]{\par#1\par#2\par}
\newcommand{\Vtab}[1]{\begin{table}[!htbp]\Vstyle#1\end{table}}
\newcommand{\Vfig}[1]{\begin{figure}[!htbp]\Vstyle#1\end{figure}}
\newcommand{\full}{\textsc{VERGE-Mem}}
\newcommand{\Ddash}{\textemdash}
\newcommand{\keepact}{\textsc{Preserve}}
\Vfig{%
\includegraphics[width=\linewidth]{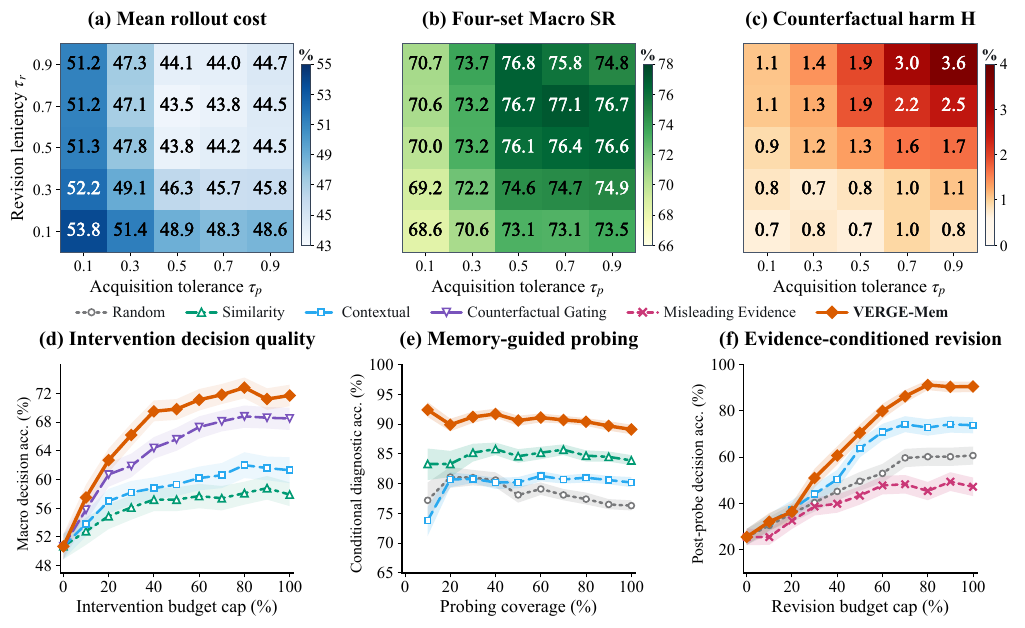}
\caption{Intervention decisions across four task suites. Panels (a)--(c) vary acquisition tolerance and revision leniency. Cost is the mean share of the 16k token budget used per task. Panels (d)--(f) vary the intervention cap, observed probe coverage and revision cap, respectively. Shading in (d)--(f) shows the reported 95\% confidence intervals.}
\label{fig:vd-decisions}}
\section{Extended Experiments and Analysis}\label{app:vd}
\subsection{From retrieval to revision}\label{app:vd-decisions}
\paragraph{Episodes and decision checkpoints.}
The frozen actor in Table~\ref{tab:main-results} starts each task from its initial state. The test sets include 500 WebShop requests and 270 SciWorld tasks. The \(5.2\%\) SciWorld success rate averages over all \(1{,}350\) task--seed runs. In the query-selection block of Table~\ref{tab:d2-paired}, each task and seed contributes its first eligible checkpoint if one exists (Appendix~\ref{app:vd-controls}). Both selectors face the same proposal and at least two legal probes. The reference outcome is the terminal success of \keepact{} from that checkpoint.

\paragraph{Paired outcomes and denominators.}
Within a dataset and comparison block, let \(n_{ab}\) count pairs with binary terminal outcomes \(a\) under the reference policy and \(b\) under the evaluated policy. The denominator \(N=n_{00}+n_{01}+n_{10}+n_{11}\) includes joint failures and joint successes. Rescues and regressions have rates \(G=n_{01}/N\) and \(H=n_{10}/N\). Since only a reference success can regress,
\begin{equation}\label{eq:regression-bound}
 H \leq \frac{n_{10}+n_{11}}{N}.
\end{equation}
With the frozen actor as the reference over all SciWorld runs, the upper bound would be \(5.2\%\) at the reported precision. For Table~\ref{tab:d2-paired}, the bound is the success rate of the corresponding reference policy on the eligible pairs in each block. The conditional failure rate \(S\!\to\!F\) in Appendix~\ref{app:va-eval} uses only intervened pairs where \keepact{} succeeds. The relative reduction in this conditional rate measures improved retention among these successes, while the decrease in \(H\) gives the percentage-point contribution of fewer regressions to overall success.

For two selectors on the same pairs, the change in success is the difference in \(G-H\). With the suite weights in Appendix~\ref{app:vc-paired}, the query-selection results in Table~\ref{tab:d2-paired} give \(15.18\) points over \keepact{} for memory-guided probing and \(9.91\) for contextual probing. The \(5.27\)-point difference is an average across four suites. The same averaging applies to the \(1.53\) points from fewer regressions. A SciWorld-specific contribution would require the corresponding SciWorld rates.

\paragraph{From local training to multi-step deployment.}
We test the gate trained on individual checkpoints (Appendix~\ref{app:vb-policy}) with caps of one to four interventions per episode. The full policy can intervene at every eligible checkpoint. We also evaluate it after retraining on deployment checkpoints.

\begin{table}[!htbp]
\AppendixTableStyle
\begin{tabular*}{\columnwidth}{@{\extracolsep{\fill}}lccc@{}}
\toprule
Configuration & Macro & \(H\) & Avg. Int.\\
\midrule
Single Intervention & 54.94 & 1.21 & 0.89\\
Max 2 Interventions & 63.19 & 1.26 & 1.48\\
Max 3 Interventions & 70.68 & 1.29 & 1.90\\
Max 4 Interventions & 75.25 & 1.29 & 2.21\\
Multi-step Intervention & 77.83 & 1.30 & 2.48\\
Multi-step + Resampling & 77.65 & 1.32 & 2.39\\
\bottomrule
\end{tabular*}
\caption{Per-episode intervention caps. Multi-step allows intervention at every eligible checkpoint. Macro and overall harm \(H\) are percentages. Avg. Int. is the mean intervention count across all episodes, including those with zero interventions.}
\label{tab:vd-sequential}
\end{table}

With at most one intervention, Macro rises from 10.13\% to 54.94\% (Tables~\ref{tab:vc-seeds} and~\ref{tab:vd-sequential}). The gate intervenes in about 89\% of episodes, leaving all later steps to the frozen actor. Of pairs with different outcomes, 96.0\% are rescues (Table~\ref{tab:vd-conditional-risk}).

The episode summaries give intervention rates of 90.45\% in ALFWorld, 91.72\% in WebShop, 88.32\% in Search QA and 93.41\% in SciWorld. After intervention, the frozen actor takes a further 6.25, 3.33, 1.72 and 8.77 steps on average, respectively. Task success rates for these episodes are 65.51\%, 59.92\%, 34.93\% and 58.92\%. The high intervention rate across episodes helps explain the large gain, as one correction can redirect several of the frozen actor's subsequent actions.

Across all SciWorld episodes, success reaches 56.30\%. Of 760 successes, 708 were failures under \keepact{}. Together with ALFWorld at 63.88\% and WebShop at 58.16\%, these results add 38.10 Macro points. Search QA scores 37.76\% pooled and adds 6.71 points with equal dataset weights.

Removing the one-intervention cap adds 22.89 Macro points and 0.09 harm points. As the cap rises from one to four, successive Macro gains are 8.25, 7.49 and 4.57 points. Removing the four-intervention cap adds 2.58 points. Resampling lowers Macro by 0.18 points and raises harm by 0.02 points.

\paragraph{Reading the score plots.}
Figure~\VDref{fig:intervention-outcomes}{4} illustrates 180 score pairs. For each of WebShop and SciWorld, the figure shows 53 pairs for selective reminders and 37 for \full{}. These counts describe the plotted sample. We compute \(G\) and \(H\) from the full set of eligible binary outcome pairs for each comparison. For example, a higher WebShop score below full credit still counts as a joint failure if the original proposal also fell short.

\paragraph{Intervention decisions.}
For Figure~\ref{fig:vd-decisions}(a)--(c), we cap each task at 16k tokens and vary acquisition tolerance \(\tau_p\) and revision leniency \(\tau_r\) from 0.1 to 0.9 in steps of 0.2.%
\par
The effect of revision leniency depends on acquisition tolerance. At \(\tau_p{=}0.9\), raising \(\tau_r\) from 0.7 to 0.9 reduces Macro from 76.7\% to 74.8\% and increases harm from 2.5\% to 3.6\%. At \(\tau_p{=}0.5\), the same change raises Macro by just 0.1 percentage point.%

\par
\Vcols{%
A proposal may already avoid the failure described in memory. Panel (d) credits both a useful reminder and a correct decision to preserve the proposal. At a 50\% intervention cap, the counterfactual gate reaches 65.6\% accuracy without the proposal. Conditioning on the proposed action raises accuracy to 69.8\%, a gain of 4.2 percentage points.%
}{%
\begingroup At 50\% probe coverage, memory-guided probing correctly diagnoses 90.6\% of conclusive replies, compared with 84.6\% for similarity-guided probing. Panel (f) restricts evaluation to pairs in which only one continuation succeeds. At a 50\% revision cap, \full{} selects the successful continuation in 70.5\% of pairs, compared with 63.8\% for contextual revision.\par\endgroup%
}
\begingroup
\providecommand{\VDref}[2]{\ifcsname r@#1\endcsname\ref{#1}\else#2\fi}
\newcommand{\DP}{\textsc{Preserve}}
\newcommand{\Dkeep}{\textsc{Keep}}
\newcommand{\Drev}{\textsc{Revise}}
\newcommand{\Drem}{\textsc{Remind}}
\newcommand{\Dpairtext}{%
\paragraph{Paired outcomes.}
We compute the change in success as \(G-H\) over all pairs in each block. Net return also accounts for the tokens and interactions each branch uses through termination under Eq.~\eqref{eq:1}. We average paired differences within datasets and apply the suite weights in Appendix~\ref{app:vc-paired}.\par}

\subsection{Controlled intervention experiments}
\label{app:vd-controls}
In the WebShop example in Appendix~\ref{app:va-record}, a past failure suggests checking the product category. The catalogue reply reveals that the listing is for the wrong garment. We vary the information available to the agent at two points, when it selects a query and when it decides whether to revise its action.

For each held-out task and seed, we branch from the first eligible checkpoint on the \DP{} trajectory. Each comparison shares the same history and state. It also shares the proposal and remaining budget under one continuation policy.

\begin{figure}[!htbp]
\centering
\begingroup
\definecolor{Ink}{HTML}{111D38}
\definecolor{Grid}{HTML}{C8D1E7}
\definecolor{Axis}{HTML}{7589AC}
\definecolor{Band}{HTML}{EEF1FC}
\definecolor{ImpactBar}{HTML}{2563EB}
\definecolor{ImpactRed}{HTML}{E11D48}
\definecolor{ImpactText}{HTML}{BE123C}
\newcommand{\Fworst}{\bfseries}
\definecolor{GainBar}{HTML}{4859BD}
\definecolor{GainText}{HTML}{293D98}
\definecolor{ShiftDot}{HTML}{008374}
\definecolor{ShiftText}{HTML}{00685D}
\definecolor{LossBar}{HTML}{E95B50}
\definecolor{LossText}{HTML}{B83833}
\newcommand{\Fsmall}{\fontsize{7.24bp}{7.6bp}\selectfont}
\newcommand{\Fvalue}{\fontsize{7.12bp}{7.4bp}\selectfont}
\newcommand{\Fsub}{\fontsize{7.75bp}{8bp}\selectfont}
\newcommand{\Flabel}{\fontsize{8.15bp}{8.6bp}\selectfont}
\resizebox{\linewidth}{!}{%
\begin{tikzpicture}[x=1bp,y=1bp,inner sep=0pt,outer sep=0pt,text=Ink,font=\Flabel]
\path[use as bounding box] (0,0) rectangle (367.95,123.86);
\foreach \x/\name in {124.6/{(a) Quality impact},218.5/{(b) Revision rate},317/{(c) Revision outcomes}}
\node[font=\fontsize{8.85bp}{9bp}\selectfont\bfseries] at (\x,118.27) {\name};
\node[font=\Fsub] at (124.6,108.25) {\(\Delta\) Success rate (pts)};
\node[font=\Fsub] at (218.5,108.25) {Before matching (\%)};
\fill[GainBar] (270.3,105.75) rectangle (277.3,110.85);
\node[anchor=west,font=\Fsmall] at (279.8,108.25) {Rescue};
\fill[LossBar] (305.4,105.75) rectangle (312.4,110.85);
\node[anchor=west,font=\Fsmall] at (314.9,108.25) {Regression (\%)};
\fill[Band] (0,85.745) rectangle (367.95,100.46);
\draw[Grid,line width=.55bp] (0,85.745) -- (367.95,85.745);

\draw[Axis!60,line width=.60bp] (0,56.315) -- (367.95,56.315);
\foreach \x/\v in {84/-10,100.4/-8,116.8/-6,133.2/-4,149.6/-2,166/0,182/42,200/43,218/44,236/45,254/46,272.4/0,302.4/15,332.4/30,362.4/45}{
 \draw[Grid,line width=.45bp,dash pattern=on .7bp off 1.15bp] (\x,12.17) -- (\x,100.46);
 \node[font=\Fsmall] at (\x,5.3) {\(\v\)};
}
\foreach \x/\e in {84/166,182/254,272.4/362.4}
 \draw[Axis,line width=.55bp] (\x,12.17)--(\e,12.17);
\draw[Ink!78,line width=.65bp,dash pattern=on 2.2bp off 1.25bp] (166,12.17)--(166,100.46);
\newcommand{\Fref}[1]{%
 \def\Fcenter{#1}%
 \draw[ShiftDot!83,line width=.62bp,dash pattern=on 2bp off 1.25bp] ({182+18*(#1-42)},12.17)--({182+18*(#1-42)},100.46);}
\newcommand{\Fname}[3]{%
 \def\Fstyle{#2}\def\Fflag{\Fworst}%
 \ifx\Fstyle\Fflag
 \node[anchor=east,font=\Flabel\mdseries,text=ImpactText] at (75.7,#1) {#3};
 \else
 \node[anchor=east,font=\Flabel#2] at (75.7,#1) {#3};
 \fi
}
\newcommand{\Frow}[6]{%
 \Fname{#1}{#6}{#2}%
 \ifdim#3pt<0pt
   \def\Fstyle{#6}\def\Fflag{\Fworst}
   \ifx\Fstyle\Fflag
     \begin{scope}
     \clip ({166+8.2*(#3)},#1-3.973) rectangle (166,#1+3.973);
     \fill[ImpactRed] (82,#1-4) rectangle (166,#1+4);
     \foreach \z in {76,83.488,...,166}{
       \draw[white,line width=.515bp] (\z,#1-4)--++(8,8);}
     \end{scope}
     \node[anchor=east,font=\Fvalue\bfseries,text=ImpactText,fill=white,inner sep=.22bp] at ({164.5+8.2*(#3)},#1) {\(\mathbf{#3}\)};
   \else
     \fill[ImpactBar] ({166+8.2*(#3)},#1-3.973) rectangle (166,#1+3.973);
     \node[anchor=east,font=\Fvalue,fill=white,inner sep=.25bp] at ({164.5+8.2*(#3)},#1) {\(#3\)};
   \fi
 \else
   \node[anchor=east,font=\Fvalue#6] at (164.5,#1) {#3};
 \fi
 \draw[ShiftDot!54,line width=1.1bp] ({182+18*(\Fcenter-42)},#1)--({182+18*(#4-42)},#1);
 \def\Fwt{}\ifdim#1pt>86pt\def\Fwt{\bfseries}\fi
 \begin{scope}[shift={({182+18*(#4-42)},#1)}]
 \ifdim#1pt>86pt
  \filldraw[fill=ShiftDot,draw=white,line width=.35bp] (0,3.05)--(3.05,0)--(0,-3.05)--(-3.05,0)--cycle;
 \else
  \filldraw[fill=ShiftDot,draw=white,line width=.45bp] (0,0) circle (2.15bp);
 \fi
 \ifdim#4pt<\Fcenter pt
  \node[anchor=east,font=\fontsize{7.5bp}{8bp}\selectfont\Fwt,text=ShiftText] at (-3.6,0) {#4};
 \else
  \node[anchor=west,font=\fontsize{7.5bp}{8bp}\selectfont\Fwt,text=ShiftText] at (3.8,0) {#4};
 \fi
 \end{scope}
 \Fpair{#1}#5%
}
\newcommand{\Fpair}[3]{%
 \def\Fpad{273.65}
 \fill[GainBar] (272.4,#1+.736) rectangle (272.4+2*#2,#1+5.298);
 \fill[LossBar] (272.4,#1-.736) rectangle (272.4+2*#3,#1-5.298);
 \node[anchor=west,font=\Fvalue\Fwt,text=GainText] at (\Fpad+2*#2,#1+3.017) {#2};
 \node[anchor=west,font=\Fvalue\Fwt,text=LossText] at (\Fpad+2*#3,#1-3.017) {#3};
}
\Fref{44.3}
\Frow{93.1025}{Full VERGE-Mem}{0.00}{44.3}{{39.0}{4.7}}{\bfseries}
\Frow{78.3875}{Evidence masking}{-2.26}{42.5}{{35.8}{6.6}}{}
\Frow{63.6725}{Reply permutation}{-5.86}{43.6}{{29.1}{8.0}}{}
\Frow{48.9575}{Contextual probe}{-5.27}{44.4}{{30.5}{8.2}}{}
\Frow{34.2425}{Feedback omission}{-7.16}{43.0}{{27.9}{9.8}}{}
\Frow{19.5275}{Random reassignment}{-7.59}{45.5}{{26.6}{9.5}}{\Fworst}
\end{tikzpicture}}%
\endgroup
\par
\caption{Effect of probe replies on revision. Each block compares original, masked and shuffled replies in that order, with memory-guided queries above and contextual queries below. Panel (a) reports the change in success relative to Full VERGE-Mem in percentage points, (b) the revision rate before matching and (c) the shares of rescues and regressions among revisions after matching.}
\label{fig:d2-replies}
\end{figure}
\paragraph{Selective reminders.}
The first block of Table~\ref{tab:d2-paired} compares selectors at equal reminder rates. We replay \DP{} and \Drem{} with the same record and reminder text. For each dataset and seed, the action-conditioned gate sets the reminder count \(k\). Each selector assigns reminders to its top \(k\) proposals.

The similarity baseline ranks proposals by retrieval score. Both learned gates use the logit margin of \Drem{} over \DP{}. The contextual gate omits the proposed action and its derived features. Including them raises the rescue rate by 0.98 percentage points and lowers harm by 0.67 points.

\paragraph{Document retrieval.}
In the main Search QA evaluation, BM25 with \(k_1=1.2\) and \(b=0.75\) returns the three highest-scoring passages from a fixed 2018 Wikipedia index without a score cutoff. The HotpotQA example in Figure~\ref{fig:hotpotqa-verification} illustrates retrieval from ten candidate passages.

\paragraph{Memory-guided probing.}
We compare selectors where the proposal triggers a stored failure
mechanism. Applicability remains unresolved and at least two
distinct probes are admissible. The retrieved record supplies
qualified templates, which we bind to the current task to form
a common candidate set \(\mathcal{D}_t\). The frozen memory ranker scores the task context against each verified record's failure description and repair using cosine similarity between term-frequency vectors. It returns only the top match if its score is at least \(0.25\). The gate represents each probe by its template and bound query.
Cost limit and reliability enter alongside coverage.

The direct policy acts without probing. The contextual selector
ranks the candidates given the task state and proposed action.
The memory-guided selector additionally uses information from
the retrieved failure record to rank the same candidates.
Each selector issues its highest-ranked query. Both pass the
resulting reply to the same revision gate. We record whether
the two rankings yield different queries.

Relative to the direct policy, contextual probing adds 2.76 success points.
Memory-guided probing adds 8.03 points.
Contextual probing increases regressions by 0.20 points over the direct policy.
Relative to contextual probing, memory-guided selection adds 3.74 rescue points and removes 1.53 regression points. The net success gain is 5.27 points. The mean net return gain
is 0.0538 after accounting for token and interaction costs.

\Dpairtext

For \(q\) probes yielding \(c\) conclusive replies and \(a\) correct diagnoses, Figure~\ref{fig:vd-decisions}(e) reports conditional accuracy \(a/c\). Diagnostic yield in Figure~\ref{fig:vd-scale} uses all queries as the denominator, \(a/q\).

\paragraph{Predicting the value of a probe.}
Before each probe, we compute VOI from the gate's predicted net returns using Eq.~\eqref{eq:4}. Paired replays at the same checkpoint estimate the probe's net gain over the best feasible direct action, including token and interaction costs. Table~\ref{tab:vd-voi} shows that predicted VOI correlates positively with this gain on all four benchmarks, with Spearman correlations ranging from \(0.424\) to \(0.553\).

\begin{table}[!htbp]
\AppendixTableStyle
\begin{tabular*}{\columnwidth}{@{\extracolsep{\fill}}lccc@{}}
\toprule
Benchmark & \(N\) & Spearman & Pearson\\
\midrule
ALFWorld & 306 & 0.553 & 0.598\\
WebShop & 1,494 & 0.510 & 0.517\\
Search QA & 4,100 & 0.440 & 0.454\\
SciWorld & 500 & 0.424 & 0.453\\
\bottomrule
\end{tabular*}
\caption{Correlation between predicted VOI and counterfactual net gains estimated from replay. \(N\) counts paired predictions and replay estimates.}
\label{tab:vd-voi}
\end{table}

\begingroup\widowpenalty=10000
\paragraph{Evidence-conditioned revision.}
Figure~\ref{fig:d2-replies} covers checkpoints where each query policy admits both \mbox{\Dkeep{}} and \mbox{\Drev{}}. We replay the two actions from the same post-probe state. Across the three reply conditions, the query and its cost stay fixed. The candidate replacement also stays fixed.\par\endgroup

\paragraph{Reply controls.}
Masking withholds the reply and its derived features from the gate. Shuffling gives the gate a reply from another task in the same dataset for the same type of query. The executor retains the original environment state in both cases.

\paragraph{Matching revision counts.}
We match each control to the original revision count for each query policy and dataset. We also match by seed and query type. The gate revises proposals with the largest logit margins of \Drev{} over \Dkeep{}. We break ties independently of outcomes and average over repeated permutations.

As in Appendix~\ref{app:vb-revision}, matching separates the choice of which actions to revise from the frequency of revision. A revision rescues a task if only \Drev{} succeeds and causes a regression if only \Dkeep{} succeeds. We include ties in the denominator of Figure~\ref{fig:d2-replies}(c).

\Needspace{8\baselineskip}
\paragraph{Effect of the reply.}
Let \(Y_i^v\) denote task success under condition \(v\) at checkpoint \(i\). For the \(n\) checkpoints in a stratum, the paired difference from Full VERGE-Mem is
\begin{equation}\label{eq:revision-difference}
 \widehat{\Delta}_v =
 \frac{1}{n}\sum_{i=1}^{n}\bigl(Y_i^v-Y_i^{\rm full}\bigr).
\end{equation}
Before matching, the gate revises 44.3\% of proposals with memory-guided queries and 44.4\% with contextual queries. Among revisions with the original replies, memory guidance raises the rescue rate from 30.5\% to 39.0\% and lowers the regression rate from 8.2\% to 4.7\%.

Relative to each policy's original replies, masking lowers success by 2.26 percentage points for memory-guided probes and 1.89 points for contextual probes. Shuffling increases these losses to 5.86 and 2.32 points, respectively. The advantage of memory guidance thus depends on linking the observation to the proposal that prompted the query.

\endgroup
\begin{figure}[!htbp]\Vstyle
\includegraphics[width=0.94\linewidth]{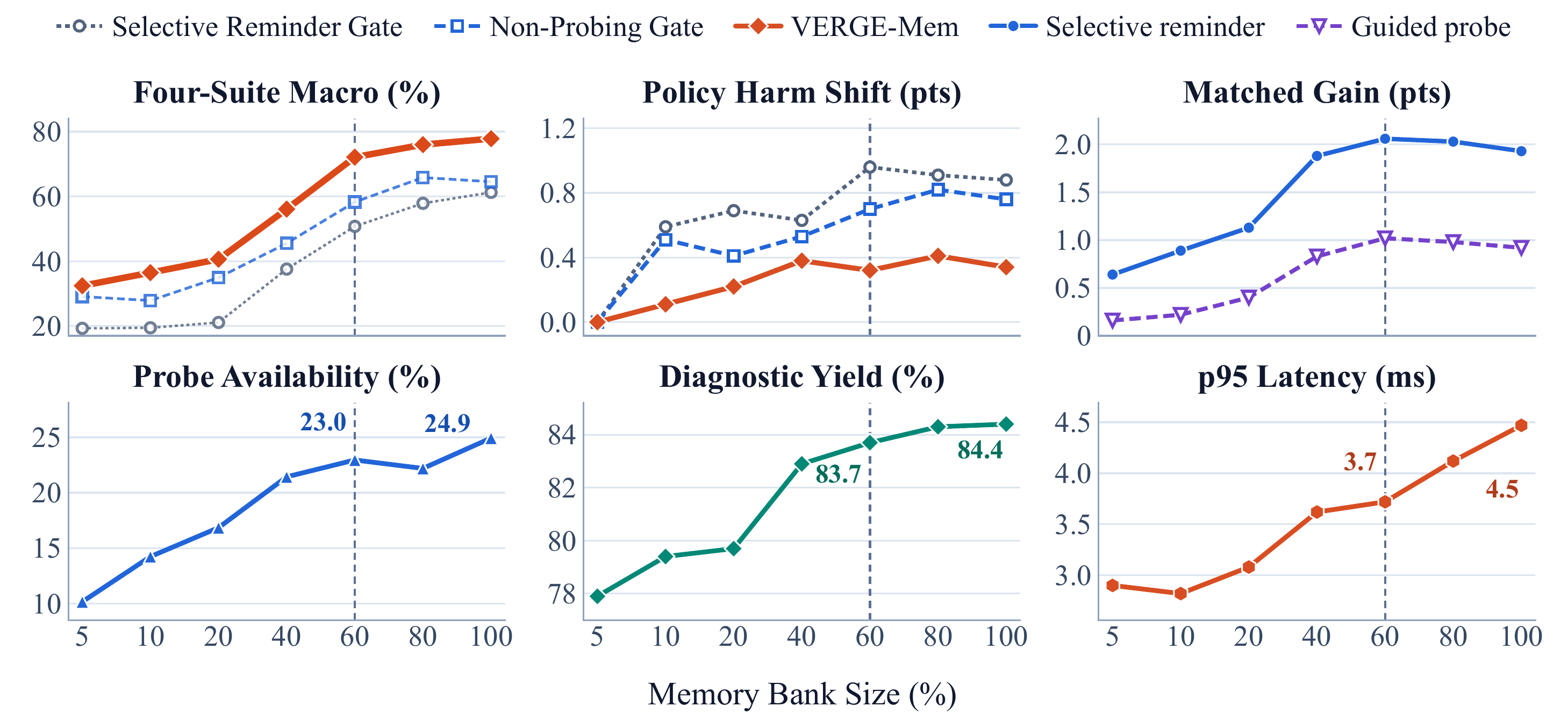}\par
\caption{Scaling the verified memory bank. The top row reports four-suite Macro, the change in harm relative to each policy's 5\% bank, and matched gains in task success. The bottom row reports probe availability, diagnostic yield and the 95th percentile of latency from retrieval to the first gate decision. Dashed lines mark the 60\% bank.}
\label{fig:vd-scale}\end{figure}
\subsection{Memory scaling and partial feedback}\label{app:vd-scaling}
Figure~\ref{fig:vd-scale} examines how the size of the verified memory bank affects intervention. The gate considers only the top-ranked record at each checkpoint. Expanding the bank can change the failure condition that the agent checks and the queries it can issue.

For each seed, we shuffle records within each source dataset to form seven nested subsets from 5\% to 100\% of the bank. All policies share these subsets. We fix the actor and ranker. Gate parameters and decision thresholds stay fixed along with task budgets.

\paragraph{Task performance and harm.}
Most of the improvement in four-suite Macro occurs within the first 60\% of the bank. Over this range, the advantage of \full{} over the non-probing gate grows from 3.33 to 13.84 percentage points. With the full bank, the gap remains at 13.30 points.

\full{} gains the most in Macro with the smallest increase in harm. From the smallest bank to the largest, harm rises by 0.34 points for \full{}. This is less than half the increase for either gate without probing.

\paragraph{Memory-guided probing.}
The share of checkpoints with at least one legal probe more than doubles across bank sizes. At checkpoints with multiple probes, diagnostic yield rises from 77.9\% to 84.4\%. Yield counts correct diagnoses over all memory-guided queries, including those with inconclusive replies.

\begingroup
\makeatletter\let\DArawinput\@@input\makeatother
\newcommand{\DAname}{\textsc{VERGE-Mem}}
\newcommand{\DAcap}{}

\paragraph{Matched interventions.}
For each task and seed, we sample one checkpoint uniformly from the \keepact{} trajectory before retrieval. We reuse it across bank sizes and match reminder counts between the two selectors. Where at least two probes are available, both query selectors issue one query and share the revision gate.

Table~\ref{tab:d2-paired} measures the gain from query selection at eligible checkpoints. Figure~\ref{fig:vd-scale} averages paired differences in task success over all sampled checkpoints and seeds, with zero gain for ineligible cases and equal weight for each suite.

Both gains peak at 60\% of the bank. Memory guidance adds 1.02 success points over contextual probing. Action-conditioned reminders add 2.06 points over similarity ranking. With the full bank, probes are available at more checkpoints but both gains narrow slightly. The 95th percentile of retrieval-to-decision latency rises by 0.75\,ms over the same interval.

\begin{table}[!htbp]
\AppendixTableStyle
\begin{tabular*}{\columnwidth}{@{\extracolsep{\fill}}lccc@{}}
\toprule
Feedback & Direct & IPW & SDR\\
\midrule
25\% & 74.10 & 74.39 & \textbf{75.39}\\
50\% & 74.78 & 75.55 & \textbf{76.74}\\
75\% & 75.22 & 76.04 & \textbf{77.48}\\
100\% & 75.39 & 76.20 & \textbf{77.83}\\
\bottomrule
\end{tabular*}
\caption{\textbf{Four-suite Macro (\%)} by fraction of randomized feedback used for training. Direct denotes direct regression.}
\label{tab:vd-sdr-fractions}
\end{table}
\paragraph{Partial feedback.}
Table~\ref{tab:vd-feedback} compares paired replay alone with three ways of incorporating single-arm feedback. At each additional checkpoint, we sample one branch. This saves one rollout per omitted alternative. Paired replays supply the harm labels.

The three estimators share logs and action probabilities. They also share the training split and model capacity under the same optimization budget. We split folds by task. Direct regression predicts returns from features. Inverse propensity weighting (IPW) uses the ratio of target to logged action probabilities. For probes, it multiplies the ratios for query selection and revision. Sequential doubly robust estimation (SDR) weights prediction errors by the cumulative ratio in Eq.~\eqref{eq:7}.

SDR improves on paired replay by 4.88 Macro points. On identical feedback, SDR outperforms IPW by 1.63 points in Macro and 1.1 points in OOD accuracy while reducing harm by 0.33 percentage points.

\paragraph{Feedback size.}
SDR leads at all four fractions of the 3,570 logged paths (Tables~\ref{tab:vb-sdr-weights} and~\ref{tab:vd-sdr-fractions}). With half the log, SDR reaches 76.74\% Macro. It exceeds IPW by 0.54 points and direct regression using the full log by 1.35 points.

\par\medskip\noindent\begin{minipage}{\textwidth}
\centering
\begin{minipage}{\textwidth}\captionsetup{type=figure}
\centering
\includegraphics[width=0.94\linewidth]{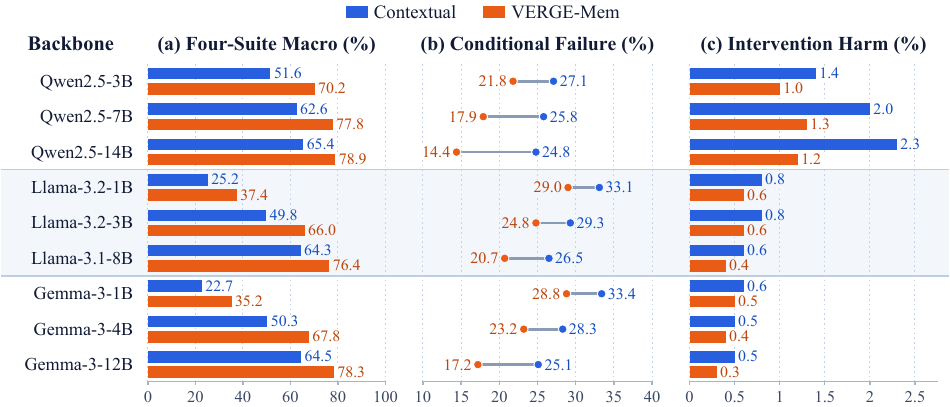}
\caption{Cross-backbone results. Each row compares the two gates on the same backbone in terms of four-suite Macro (a), conditional failure \(S\!\to\!F\) (b) and overall harm \(H\) (c).}
\label{fig:d4-backbones}
\end{minipage}
\par\medskip
\begin{minipage}{\textwidth}\captionsetup{type=table}
\AppendixTableStyle\DAcap
\begin{tabular*}{\linewidth}{@{\extracolsep{\fill}}lccccccccc@{}}
\toprule
& Base Model &\multicolumn{4}{c}{Context-conditioned gating}&\multicolumn{4}{c@{}}{\DAname}\\
\cmidrule(lr){2-2}\cmidrule(lr){3-6}\cmidrule(l){7-10}
Backbone & Macro & Macro & Cov. & \(S\!\to\!F\) & \(H\) & Macro & Cov. & \(S\!\to\!F\) & \(H\)\\
\midrule
Qwen2.5-3B & 6.5 & 51.6 & 50.8 & 27.1 & 1.4 & 70.2 & 50.0 & 21.8 & 1.0\\
Qwen2.5-7B & 10.1 & 62.6 & 50.2 & 25.8 & 2.0 & 77.8 & 49.2 & 17.9 & 1.3\\
Qwen2.5-14B & 12.1 & 65.4 & 49.8 & 24.8 & 2.3 & 78.9 & 48.7 & 14.4 & 1.2\\
\midrule
Llama-3.2-1B & 3.5 & 25.2 & 52.7 & 33.1 & 0.8 & 37.4 & 51.7 & 29.0 & 0.6\\
Llama-3.2-3B & 6.5 & 49.8 & 50.2 & 29.3 & 0.8 & 66.0 & 49.5 & 24.8 & 0.6\\
Llama-3.1-8B & 11.5 & 64.3 & 44.8 & 26.5 & 0.6 & 76.4 & 44.1 & 20.7 & 0.4\\
\midrule
Gemma-3-1B & 2.6 & 22.7 & 51.8 & 33.4 & 0.6 & 35.2 & 51.0 & 28.8 & 0.5\\
Gemma-3-4B & 6.5 & 50.3 & 48.5 & 28.3 & 0.5 & 67.8 & 48.1 & 23.2 & 0.4\\
Gemma-3-12B & 12.3 & 64.5 & 44.6 & 25.1 & 0.5 & 78.3 & 44.2 & 17.2 & 0.3\\
\bottomrule
\end{tabular*}
\caption{Results by backbone (\%). Cov.\ is the intervention rate at eligible decisions. \(S\!\to\!F\) measures failures among intervened trials that succeed under \textsc{Preserve}. \(H\) measures regressions over all pairs.}
\label{tab:d4-backbones}
\end{minipage}
\end{minipage}\par\medskip
\space 
\begin{table}[!htbp]
\centering
\begin{minipage}{\textwidth}\captionsetup{type=table}
\AppendixTableStyle\DAcap
\begin{tabular*}{\linewidth}{@{\extracolsep{\fill}}lcccccc@{}}
\toprule
Acting agent & ID & OOD & Macro & \(H\) & Calls & Tok\\
\midrule
ReAct & \(+4.4\) & \(+3.4\) & \(+3.6\) & \(1.42\) & \(+0.26\) & \(+2.9\%\)\\
Reflexion & \(+2.3\) & \(+1.9\) & \(+2.0\) & \(1.13\) & \(-0.11\) & \(-1.0\%\)\\
StateAct & \(+3.5\) & \(+2.7\) & \(+2.9\) & \(1.03\) & \(+0.13\) & \(+1.5\%\)\\
\addlinespace[2.5pt]
Search-R1 (3B) & \(+3.5\) & \(+2.9\) & \(+3.1\) & \(0.93\) & \(-0.14\) & \(-1.5\%\)\\
Search-R1 (7B) & \(+3.3\) & \(+4.2\) & \(+3.9\) & \(1.12\) & \(-0.12\) & \(-1.1\%\)\\
\bottomrule
\end{tabular*}
\caption{Search QA gains over each ungated agent. Accuracy changes are in points for NQ and HotpotQA (ID), the five transfer datasets (OOD) and all seven datasets (Macro). \(H\) denotes harm (\%). Calls and Tok give the change in calls per question and relative change in token use. Datasets carry equal weight.}
\label{tab:d4-transfer}
\end{minipage}
\par\medskip
\begin{minipage}{\textwidth}\captionsetup{type=table}
\AppendixTableStyle\DAcap
\begin{tabular*}{\linewidth}{@{\extracolsep{\fill}}lccccccc@{}}
\toprule
Checkpoint & \(\bar{\alpha}_H\) & \(\bar{\alpha}_B\) & \(\tau_p\) & \(\tau_r\) & Val.\ cov. & Val.\ \(H\) & \(w_+\)\\
\midrule
ReAct Qwen2.5-7B & \(0.041\) & \(0.039\) & \(0.848\) & \(0.592\) & \(51.5\) & \(0.96\) & \(8.2\)\\
Reflexion Qwen2.5-7B & \(0.016\) & \(0.054\) & \(0.734\) & \(0.656\) & \(33.3\) & \(1.02\) & \(9.4\)\\
StateAct Qwen2.5-7B & \(0.018\) & \(0.033\) & \(0.818\) & \(0.503\) & \(45.5\) & \(0.90\) & \(7.9\)\\
\addlinespace[2.5pt]
Search-R1 Qwen2.5-3B & \(0.034\) & \(0.055\) & \(0.705\) & \(0.480\) & \(40.1\) & \(0.92\) & \(9.0\)\\
Search-R1 Qwen2.5-7B & \(0.011\) & \(0.029\) & \(0.559\) & \(0.670\) & \(42.8\) & \(1.16\) & \(9.9\)\\
\bottomrule
\end{tabular*}
\caption{Agent-specific gates on Search QA. We average the harm and budget dual multipliers \(\bar{\alpha}_H\) and \(\bar{\alpha}_B\) over updates through the selected checkpoint, then across seeds. Validation coverage and harm are percentages.}
\label{tab:d4-settings}
\end{minipage}

\end{table}
\subsection{Cross-backbone evaluation and agent-specific adaptation}\label{sec:d4-generalization}
We vary the backbone under a common execution policy and compare \DAname{} with context-conditioned gating. Both the contextual gate and the \emph{w/o Action Conditioning} variant (Table~\ref{tab:vc-seeds}) mask proposal features, with probing enabled only for the latter. In this ablation, both gate stages mask the proposal and all derived features, including proposal--repair overlap and exposure \(e_t\). Probe candidates are generated and filtered using only the observable context, retrieved memory and remaining budget. Macro gives equal weight to ALFWorld and WebShop as well as Search QA and SciWorld.

Across nine backbones, \DAname{} achieves higher Macro than the contextual gate at slightly lower coverage (Figure~\ref{fig:d4-backbones}, Table~\ref{tab:d4-backbones}).

Conditional failure falls by 4.1 to 10.4 \mbox{percentage points} and overall harm by 0.1 to 1.1 points. Within each model family, conditional failure declines with model size under both gates.

\paragraph{Agent-specific adaptation.}
The five Search QA agents, including both Search-R1 models~\citep{jin2025searchr1}, share a common ranker and memory bank. We fit a separate gate for each frozen agent using its trajectories on NQ and HotpotQA, following the training protocol in Appendix~\ref{app:gate}.

Table~\ref{tab:d4-settings} reports the mean dual multipliers \(\bar{\alpha}_H\) for harm and \(\bar{\alpha}_B\) for excess token use and the thresholds \(\tau_p\) for probing and \(\tau_r\) for revision. We replace the \mbox{default} \(w_+=4.0\) in Table~\ref{tab:vb-config} with each agent's ratio of negative to positive harm labels in the paired training data.

\paragraph{Paired evaluation.}
For each seed, we evaluate each agent with and without its gate on the same 4,025 questions. We apply the gate unchanged to TriviaQA and PopQA. We also test 2WikiMultiHopQA and MuSiQue. Bamboogle completes the five transfer datasets. Each run allows four tool calls and 16k input and output tokens per question. These limits include probes and retries. Each search returns three passages. StateAct~\citep{rozanov2025stateact} tracks constraints and retrieved facts. Reflexion allows one retry after self-critique without access to the gold answer.

\paragraph{Search QA results.}
Gating improves both ID and OOD accuracy for all five agents (Table~\ref{tab:d4-transfer}). Search-R1 (7B) gains the most on the transfer datasets, with a 4.2-point increase in accuracy. Reflexion and both Search-R1 models use fewer calls and tokens. ReAct and \mbox{StateAct} use more of both.
\par

\endgroup
\subsection{Held-out risk and budget efficiency}\label{app:vd-budget}
Figure~\VDref{fig:risk-budget}{5}(b) tracks changes in harm relative to the policy trained with \(\delta=0\). Table~\ref{tab:vd-limits} reports absolute harm on held-out tasks for the checkpoints selected in Appendix~\VDref{app:vb-default}{B.5}.

We pair each policy with \keepact{} by task and seed. For the one-sided 95\% bound \(H_{95}^{+}\), we resample tasks within datasets, retaining both outcomes and all five seeds per task.

\paragraph{Intervention risk and cost.}
The upper bound on harm falls below \(\delta\) on all four benchmarks. The margin is smallest on SciWorld at 0.13 percentage points. We count every probe, including those that confirm the proposed action. Relative to \keepact{}, mean excess tokens \(C_{\rm ex}\) range from 2.97\% to 7.38\%. All remain below the 10\% limit.

\paragraph{Risk among baseline successes.}
Applying the single-intervention rates to 1,350 SciWorld pairs gives 708 rescues and 18 regressions. The full policy records 1,114 rescues and 19 regressions. The latter affect 27.14\% of the 70 baseline successes and 35.85\% of the 53 with an intervention (Table~\ref{tab:vd-conditional-risk}).

\begin{table}[!htbp]
\AppendixTableStyle
\setlength{\tabcolsep}{1.5pt}
\begin{tabular*}{\columnwidth}{@{\extracolsep{\fill}}l*{8}{c}@{}}
\toprule
& \multicolumn{2}{c}{\(H\)} & \multicolumn{2}{c}{\(H_{\rm succ}\)} & \multicolumn{2}{c}{\(S\!\to\!F\)} & \multicolumn{2}{c@{}}{\(G\)}\\
\cmidrule(lr){2-3}\cmidrule(lr){4-5}\cmidrule(lr){6-7}\cmidrule(l){8-9}
Benchmark & S & M & S & M & S & M & S & M\\
\midrule
ALFWorld & 1.34 & 1.49 & 11.54 & 12.82 & 19.15 & 21.28 & 53.58 & 83.13\\
WebShop & 1.08 & 1.16 & 11.84 & 12.72 & 18.24 & 19.59 & 50.12 & 71.24\\
Search QA & 1.21 & 1.30 & 8.32 & 8.94 & 15.84 & 17.01 & 24.41 & 34.10\\
SciWorld & 1.33 & 1.41 & 25.71 & 27.14 & 33.96 & 35.85 & 52.44 & 82.52\\
\midrule
\textbf{Overall} & \textbf{1.21} & \textbf{1.30} & \textbf{9.01} & \textbf{9.68} & \textbf{16.67} & \textbf{17.90} & \textbf{29.35} & \textbf{41.85}\\
\bottomrule
\end{tabular*}
\caption{\textbf{Regression and rescue rates} (\%) on Qwen2.5-7B. In this reference comparison, S denotes single intervention and M denotes multi-step intervention. \(H\) and \(G\) use all pairs. \(H_{\rm succ}\) uses \keepact{} successes and \(S\!\to\!F\) the intervened subset. Search QA and Overall pool task--seed pairs.}
\label{tab:vd-conditional-risk}
\end{table}

In Table~\ref{tab:d4-backbones}, Qwen2.5-14B and Gemma-3-12B achieve base Macro scores of \(12.1\%\) and \(12.3\%\), respectively, compared with \(10.1\%\) for Qwen2.5-7B. On Qwen2.5-14B, \full{} reduces \(S\!\to\!F\) from \(24.8\%\) to \(14.4\%\) relative to context-conditioned gating and \(H\) from \(2.3\%\) to \(1.2\%\). On Gemma-3-12B, the corresponding rates fall from \(25.1\%\) to \(17.2\%\) and from \(0.5\%\) to \(0.3\%\).

\paragraph{Main results and budget sweep.}
Table~\ref{tab:main-results} reports results under the main evaluation protocol. Figure~\ref{fig:risk-budget}(a) varies the total input and output token budget per task from 2k to 16k. Long trajectories can exhaust this budget before the final action. On ALFWorld, SkillRL reaches 82.4\% at 14k and peaks at 86.2\% at 16k. Table~\ref{tab:main-results} reports 88.5\% under the main protocol.

\paragraph{Budgets at matched performance.}
Each baseline's highest score within the 16k token budget in Figure~\VDref{fig:risk-budget}{5}(a) defines the target. We interpolate linearly between adjacent budgets to find where each policy first reaches the target, then compute savings as in Appendix~\VDref{app:va-eval}{A.6}.

Table~\ref{tab:vd-matched-budgets} reports the savings for each baseline. SkillForge is the strongest of the three baselines. Against it, the estimated budget saving averages 23.9\%. The corresponding averages are 31.4\% for SkillRL and 66.3\% for SimpleMem+GRPO. Giving each of the twelve comparisons equal weight yields 40.5\%.

On WebShop, SkillRL first attains its peak score of 69.4\% at 14k tokens and retains it at 16k. We therefore use 14k as its reference budget. The other eleven comparisons use 16k. These estimates describe the budget needed to reach a target score. Appendix~\ref{app:vc-cost} defines how we count the tokens actually consumed per task.

\begin{table}[!htbp]
\AppendixTableStyle
\begin{tabular*}{\columnwidth}{@{\extracolsep{\fill}}lcccc@{}}
\toprule
Benchmark & SkillForge & SkillRL & SimpleMem+GRPO & Mean\\
\midrule
ALFWorld & 25.0 & 29.6 & 69.5 & 41.4\\
WebShop & 18.8 & 31.5 & 66.5 & 38.9\\
Search QA & 28.1 & 35.7 & 59.0 & 40.9\\
SciWorld & 23.7 & 28.9 & 70.3 & 41.0\\
\midrule
\textbf{Mean} & \textbf{23.9} & \textbf{31.4} & \textbf{66.3} & \textbf{40.5}\\
\bottomrule
\end{tabular*}
\caption{\textbf{Estimated token-budget savings at matched performance} (\%). Each entry compares \textsc{VERGE-Mem} with the column baseline at its best score in Figure~\ref{fig:risk-budget}(a). We average the twelve percentage savings before rounding.}
\label{tab:vd-matched-budgets}
\end{table}

\Needspace{6\baselineskip}
\paragraph{Interpreting the budget savings.}
The 23.9\% average uses SkillForge's peak score on each benchmark as the target. The 40.5\% average also includes targets from SkillRL and SimpleMem+GRPO. For example, SkillForge reaches 73.6\% on WebShop at 16k tokens. \full{} scores 70.8\% at 12k and 76.4\% at 14k. Linear interpolation places the 73.6\% target at 13k, saving \(18.75\%\) of the budget. For SimpleMem+GRPO's 44.3\% target at 16k, the curve gives 5.36k and a 66.5\% saving. The reported 40.5\% is the unweighted mean of twelve matched-performance budget savings. Each is estimated by linear interpolation.
\space 
\endgroup

\clearpage

\begingroup
\setlength{\parindent}{0pt}\setlength{\parskip}{0pt}
\captionsetup{hypcap=false,position=bottom}
\definecolor{VAink}{HTML}{21232B}
\definecolor{VAamber}{HTML}{FAE8B9}
\definecolor{VAgreen}{HTML}{CEEFCC}
\definecolor{VAblue}{HTML}{E4EFF9}
\definecolor{VAaccent}{HTML}{463B65}
\definecolor{VAlong}{HTML}{383E47}
\definecolor{bad}{HTML}{962E37}
\definecolor{good}{HTML}{19654D}
\definecolor{turnbg}{HTML}{FBE5E5}
\colorlet{gainbg}{VAgreen}
\colorlet{querybg}{VAblue}
\colorlet{Egrey}{VAlong!6}
\colorlet{ruling}{VAaccent!28}
\tikzset{VEborder/.style={draw=VAink,rounded corners=7pt,
  line width=.6pt,dash pattern=on 1.6pt off 1.65pt},
  VEtitle/.style={anchor=west,draw=VAink,fill=white,rounded corners=3pt,line width=.45pt,
  inner xsep=5pt,inner ysep=2.7pt,text=VAink,font=\fontfamily{phv}\fontsize{9.6}{10.5}\selectfont\bfseries}}
\newcommand{\VEpanel}[2]{\begin{tikzpicture}
\node[anchor=north west,inner sep=0pt,outer sep=0pt] (record) at (0,0) {%
\begin{minipage}{\dimexpr\linewidth-15pt\relax}
\raggedright\color{VAink}\fontfamily{phv}\VEfont
\setlength{\parindent}{0pt}\setlength{\parskip}{0pt}
#2\par
\end{minipage}};
\coordinate (frameNW) at ([xshift=-7pt,yshift=14pt]record.north west);
\draw[VEborder] (frameNW) rectangle ([xshift=7pt,yshift=-7pt]record.south east);
\if\relax\detokenize{#1}\relax
  \node[VEtitle,draw opacity=0,fill opacity=0] at ([xshift=9pt]frameNW) {\phantom{\VEtag}};
\else
  \node[VEtitle] at ([xshift=9pt]frameNW) {#1};
\fi
\end{tikzpicture}}
\newcommand{\VEfont}{\fontsize{9.5}{12}\selectfont}
\newcommand{\VEtint}[3]{\par\noindent\begin{tikzpicture}
\node[fill=#1,rounded corners=4pt,inner xsep=4pt,inner ysep=\VEpad,outer sep=0pt] (panel) at (0,0)
{\begin{minipage}{\dimexpr\linewidth-8pt\relax}\raggedright
\setlength{\parindent}{0pt}\setlength{\parskip}{0pt}#2\par\end{minipage}};
\path ([yshift=#3]panel.north) ([yshift=-#3]panel.south);
\end{tikzpicture}\par}
\def\VEpad{8pt}
\newsavebox{\VEhold}
\newlength{\VEspace}
\newcommand{\VEmeasure}[1]{%
  \par\setlength{\VEspace}{\dimexpr\textheight-4pt\relax}%
  \ifdim\pagetotal>0pt
    \setlength{\VEspace}{\dimexpr\textheight-\pagetotal-12pt\relax}%
  \fi
  \noindent\makebox[\linewidth][c]{%
  \ifdim\dimexpr\ht\VEhold+\dp\VEhold\relax>\VEspace
    \resizebox*{!}{\VEspace}{\usebox{\VEhold}}%
  \else
    \usebox{\VEhold}%
  \fi}\par}
\newcommand{\VEnext}{\par\newpage}
\begingroup
\newcommand{\slot}[1]{{\color{VAaccent}\ttfamily\fontsize{9}{11}\selectfont\{#1\}}}
\newcommand{\cmd}[1]{{\color{VAaccent}\ttfamily\fontsize{9}{11}\selectfont #1}}
\newcommand{\Erow}[2]{\par\noindent\makebox[95pt][l]{\textbf{#1}}#2\par}
\newcommand{\Eline}[2]{\par\noindent\textbf{#1}\enspace#2\par}
\newcommand{\Etint}[2]{\VEtint{#1}{#2}{\VEpanelgap}}
\newcommand{\Einput}[1]{\Etint{Egrey}{#1}}
\newcommand{\Etrace}[2]{\par{\setlength{\parskip}{2pt}\noindent}\hangindent=74pt\hangafter=1\makebox[74pt][r]{#1\hspace{6pt}}#2\par}
\newcommand{\Eicon}[1]{\begin{tikzpicture}[baseline=-1.8pt,x=1pt,y=1pt,line width=.68pt,line join=round,line cap=round]
\path[use as bounding box] (0,0) rectangle (13,12);
\csname Eicon#1\endcsname\end{tikzpicture}}
\def\Eiconhouse{\draw (0,6)--(6.5,12)--(13,6) (2,7)--(2,0)--(11,0)--(11,7) (5,0)--(5,4)--(8,4)--(8,0);}
\def\Eiconcart{\draw (0,11)--(2.5,11)--(4.5,4)--(11.4,4)--(13,9)--(3.1,9) (5,1.3) circle (1) (10.8,1.3) circle (1);}
\def\Eiconsci{\draw (4,11)--(9,11) (5,11)--(5,7)--(1.5,1)--(11.5,1)--(8,7)--(8,11) (3.7,4.8)--(9.3,4.8);}
\def\Eiconqa{\draw (5,7.4) circle (4) (8,4.5)--(12,0.5);}
\newcommand{\VEstart}[5]{%
\def\VEtag{#1\hspace{6pt}\Eicon{#2}}%
\begin{lrbox}{\VEhold}\begin{minipage}{\linewidth}\centering
\VEpanel{#1\hspace{6pt}\Eicon{#2}}{#3}\par
\captionof{figure}{#4}\label{fig:ve-#5}
\end{minipage}\end{lrbox}\VEmeasure{#2-start}}
\newcommand{\VEspacing}[3]{%
\def\VEpad{#1pt}%
\renewcommand{\VEfont}{\fontsize{9.5}{#2}\selectfont}%
\def\VEpanelgap{#3pt}}
\section{Qualitative analysis and case studies}
\label{app:ve}
\subsection{Agent execution prompts}
\label{app:ve-prompts}
Frozen Qwen2.5-7B-Instruct proposes an action before retrieval. We sample at temperature \(0.2\), top-\(p=0.95\), with seeds 42--46, at most 64 new tokens per call and legal-action constraints where available. The gate acts greedily at both stages. It can preserve the proposal or request a second attempt without advice via \textsc{Reconsider} or with retrieved guidance via \textsc{Remind}. It can also probe once and use the reply to keep or revise the proposal.\par
\smallskip

\VEspacing{3}{10.4}{2.5}\renewcommand{\VEfont}{\fontsize{9.2}{10.4}\selectfont}
\VEstart{ALFWorld}{house}{
\Eline{System}{You are carrying out a household task in ALFWorld. Choose one legal command per turn.\par\smallskip
\hangindent=16pt\hangafter=1\makebox[16pt][l]{(1)}Identify each object by name and number. Track its location and state separately from other objects of the same type.\par\smallskip
\hangindent=16pt\hangafter=1\makebox[16pt][l]{(2)}Use the latest feedback to track what you hold, which objects have changed state and which steps remain.\par\smallskip
\hangindent=16pt\hangafter=1\makebox[16pt][l]{(3)}Return only the number or exact text of the selected command.}
\Einput{\Erow{Goal}{\slot{task instruction}}
\Erow{Observation}{\slot{current observation}}
\Erow{History}{\slot{recent actions and outcomes}}
\Erow{Legal actions}{\slot{available commands}}}
\Eline{Initial proposal}{Compare the goal with the observed object states. Select the next command using the action history and current observation.\par\smallskip
\textbf{Output}\enspace\slot{proposed command}}
\medskip
\Eline{Action-conditioned gate}{The gate evaluates whether the proposed action matches the failure trigger in the retrieved memory and whether the available evidence establishes the corresponding failure condition. The gate may preserve the proposal when it already addresses the identified risk.}
\Etint{VAamber}{\Eline{Selective reminder}{\textbf{Proposal}\enspace\slot{proposed command}\par
\textbf{Advice}\enspace\slot{retrieved advice}\par\smallskip
Would the proposed command skip a prerequisite identified in the advice? If so, select a command that satisfies it. Keep the proposal if the prerequisite is already met or the command itself fulfills it.\par\smallskip
\textbf{Output}\enspace\slot{one legal command}}}
\par

\Etint{VAblue}{\Eline{Memory-guided probe}{When the trigger matches and the failure condition remains unresolved, the gate may select a qualified read-only query from the retrieved record. The query must refer to a unique object and leave at least one interaction for the final command.\par\smallskip
\textbf{Condition}\enspace\slot{state to verify}\par
\textbf{Target}\enspace\slot{object name and number}\par
\textbf{Query}\enspace\texttt{examine} \slot{target object}\par
\textbf{Reply}\enspace\slot{environment feedback}\par\smallskip
\textbf{Evidence-conditioned decision}\par
The reply may confirm the failure condition, rule it out or leave it unresolved. The same gate scores the feasible continuations given the original proposal, the reply and the remaining budget.\par\smallskip
\textbf{Keep}\enspace Execute the original command.\par
\textbf{Revise}\enspace Execute the alternative command.}}
\Einput{\slot{initial observation}\par
\smallskip

\Etrace{Your task is to}{\slot{task instruction}}
\Etrace{\textgreater}{\ldots}
\Etrace{\textgreater}{\ldots}
\Etrace{Task status}{\ldots}}
}{\textbf{ALFWorld action template.} A reminder prompts the actor to reconsider a prerequisite. A probe checks the state of a specific object.}{alf}
\VEnext

\VEspacing{4}{11}{3}
\VEstart{WebShop}{cart}{
\Eline{System}{You are a shopping agent in WebShop. Purchase a product that meets the buyer's requirements and any stated price limit.\par\smallskip
\hangindent=16pt\hangafter=1\makebox[16pt][l]{(1)}When searching, use the product type and key attributes. Click a product identifier to inspect the listing.\par\smallskip
\hangindent=16pt\hangafter=1\makebox[16pt][l]{(2)}Consult the description or features as needed. Options named in the title may still require selection. \texttt{Buy Now} submits the selected options and ends the task.\par\smallskip
\hangindent=16pt\hangafter=1\makebox[16pt][l]{(3)}Return one valid action per turn. Use \texttt{search[query]} or \texttt{click[label]}. Copy the label from the current page.}
\Einput{\Erow{Instruction}{\slot{shopping request}}
\Erow{Observation}{\slot{current page and selected options}}
\Erow{History}{\slot{recent actions and outcomes}}
\Erow{Available actions}{\slot{search or click options}}}
\par

\Eline{Initial proposal}{Use the current page and action history to choose the next step. Before checkout, compare the selected options, product attributes and price with the request.\par\smallskip
\textbf{Output}\enspace\slot{proposed action}}
\medskip
\Eline{Action-conditioned gate}{The gate checks the proposed action against the failure trigger in the retrieved memory. It may preserve a click that already selects the requested option or inspects the relevant product attribute.}
\Etint{VAamber}{\Eline{Selective reminder}{\textbf{Proposal}\enspace\slot{proposed action}\par
\textbf{Advice}\enspace\slot{retrieved advice}\par\smallskip
Check the advice against the buyer's request and the selected options. Would the proposal introduce a mismatch or leave one unresolved at checkout? If so, choose a corrective action. Otherwise, retain the proposal.\par\smallskip
\textbf{Output}\enspace\slot{one available action}}}
\Etint{VAblue}{\Eline{Memory-guided probe}{If the proposal matches the trigger and the available evidence leaves the failure condition unresolved, the memory identifies the catalogue field to inspect. The gate may issue one qualified read-only query for a uniquely identified listing or variant, reserving at least one interaction for the final action.\par\smallskip
\textbf{Condition}\enspace\slot{requirement to verify}\par
\textbf{Target}\enspace\slot{listing or variant}\par
\textbf{Query}\enspace\slot{catalogue field to inspect}\par
\textbf{Reply}\enspace\slot{catalogue evidence}\par\smallskip
\textbf{Evidence-conditioned decision}\par
The reply may confirm a mismatch, rule it out or leave it unresolved. The same gate scores the feasible continuations given the proposal, the reply and the remaining budget.\par\smallskip
\textbf{Keep}\enspace Execute the original action.\par
\textbf{Revise}\enspace Execute the alternative action.}}
\Einput{\Etrace{Instruction}{\slot{shopping request}}
\Etrace{Action}{\ldots}
\Etrace{Observation}{\ldots}
\Etrace{Action}{\ldots}
\Etrace{Final score}{\ldots}}
}{\textbf{WebShop action template.} The gate can preserve a proposed selection, prompt a check against the current page or query a missing catalogue attribute.}{web}
\VEnext

\VEspacing{4}{11.3}{3}
\VEstart{SciWorld}{sci}{
\Eline{System}{You are conducting an experiment in ScienceWorld. Follow the experimental procedure one action at a time.\par\smallskip
\hangindent=16pt\hangafter=1\makebox[16pt][l]{(1)}Locate the relevant objects and instruments. When the task calls for \mbox{\texttt{focus on}}, follow the specified order of targets.\par\smallskip
\hangindent=16pt\hangafter=1\makebox[16pt][l]{(2)}Track the setup after each operation. Distinguish the action you performed from its observed effects. Base conclusions on the available readings and observations.\par\smallskip
\hangindent=16pt\hangafter=1\makebox[16pt][l]{(3)}Choose one action from the current menu. Return only its label.}
\Einput{\Erow{Objective}{\slot{experimental goal}}
\Erow{Observation}{\slot{current setting and object states}}
\Erow{History}{\slot{recent actions and observed effects}}
\Erow{Available actions}{\slot{valid experimental actions}}}
\Eline{Initial proposal}{Identify the current stage of the experiment. Use the latest observations and any recorded measurements to select the next action.\par\smallskip
\textbf{Output}\enspace\slot{selected action label}}
\medskip
\Eline{Action-conditioned gate}{The gate checks whether the proposed action matches the failure trigger in the retrieved memory. It may intervene before an action disrupts a required observation, or preserve a step that collects the missing evidence.}
\Etint{VAamber}{\Eline{Selective reminder}{\textbf{Proposal}\enspace\slot{selected action label}\par
\textbf{Advice}\enspace\slot{retrieved advice}\par\smallskip
Check the target and timing of the proposed action against the advice. If a prerequisite is missing, choose a step that satisfies it. Keep the proposal if it already performs that step or follows from the observed result.\par\smallskip
\textbf{Output}\enspace\slot{one action label}}}
\par

\Etint{VAblue}{\Eline{Memory-guided probe}{When the trigger matches and the failure condition remains unresolved, the retrieved record identifies which state to verify. The gate may select one qualified read-only query from that record if the target is unambiguous and the budget covers both the query and the next action.\par\smallskip
\textbf{Condition}\enspace\slot{state to verify}\par
\textbf{Target}\enspace\slot{object or instrument}\par
\textbf{Query}\enspace\slot{qualified state check}\par
\textbf{Reply}\enspace\slot{observed state}\par\smallskip
\textbf{Evidence-conditioned decision}\par
The reply may confirm the failure condition, rule it out or leave it unresolved. The same gate scores the feasible continuations given the proposal, the reply and the remaining budget.\par\smallskip
\textbf{Keep}\enspace Execute the original action.\par
\textbf{Revise}\enspace Execute the alternative action.}}
\Einput{\Etrace{Objective}{\slot{experimental goal}}
\Etrace{Action}{\ldots}
\Etrace{Observation}{\ldots}
\Etrace{Action}{\ldots}
\Etrace{Final score}{\ldots}}
}{\textbf{SciWorld action template.} The gate can preserve a planned check or flag a premature change to the setup.}{sci}
\VEnext

\VEspacing{4}{11.5}{4}
\VEstart{Search QA}{qa}{
\Eline{System}{Answer the question using retrieved passages. Begin with a tentative answer.\par\smallskip
\hangindent=16pt\hangafter=1\makebox[16pt][l]{(1)}Form a short search query using the entities named in the question and the relation you need to verify.\par\smallskip
\hangindent=16pt\hangafter=1\makebox[16pt][l]{(2)}For a chain of facts, identify the bridge entity and verify each link across passages. For comparisons, check the same property for both entities.\par\smallskip
\hangindent=16pt\hangafter=1\makebox[16pt][l]{(3)}Check that the evidence supports the requested relation in the correct direction. Return a short answer in the specified JSON format.}
\Einput{\Erow{Question}{\slot{user question}}
\Erow{Draft answer}{\slot{answer before the initial search}}
\Erow{Initial query}{\slot{entity and relation keywords}}
\Erow{Evidence}{\slot{passages from the initial search}}}
\par

\Eline{Initial proposal}{Check the draft against the retrieved passages. Select the answer best supported by the evidence.\par\smallskip
\textbf{Output}\enspace\texttt{\{\textquotedbl{}answer\textquotedbl{}: \textquotedbl{}\slot{short answer}\textquotedbl{}\}}}
\medskip
\Eline{Action-conditioned gate}{The gate checks the proposed answer against the failure trigger in the retrieved memory. It may preserve a supported answer even when the question resembles a past failure.}
\Etint{VAamber}{\Eline{Selective reminder}{\textbf{Proposal}\enspace\slot{proposed answer}\par
\textbf{Advice}\enspace\slot{retrieved advice}\par\smallskip
Use the advice to recheck the existing passages. Does the proposal answer the question or merely identify an intermediate entity? Retain it if supported. Correct it if the passages establish a different answer.\par\smallskip
\textbf{Output}\enspace\texttt{\{\textquotedbl{}answer\textquotedbl{}: \textquotedbl{}\slot{short answer}\textquotedbl{}\}}}}
\Etint{VAblue}{\Eline{Memory-guided probe}{When the trigger matches and the failure condition remains unresolved, the retrieved memory identifies the relation to verify. The gate may select one qualified query from that record if the target is unambiguous and the budget covers both retrieval and answer submission.\par\smallskip
\textbf{Condition}\enspace\slot{relation to verify}\par
\textbf{Target}\enspace\slot{entity from prior evidence}\par
\textbf{Query}\enspace\slot{entity and missing relation}\par
\textbf{Reply}\enspace\slot{additional passages}\par\smallskip
\textbf{Evidence-conditioned decision}\par
The new passages may complete the evidence chain, contradict the proposed answer or leave a link unresolved. The same gate scores the feasible continuations using the proposal, the combined evidence and the remaining budget.\par\smallskip
\textbf{Keep}\enspace Submit the proposed answer.\par
\textbf{Revise}\enspace Submit the revised answer.}}
\Einput{\Etrace{Question}{\slot{user question}}
\Etrace{Initial search}{\ldots}
\Etrace{Evidence}{\ldots}
\Etrace{Follow-up query}{\ldots\enspace (if selected)}
\Etrace{New evidence}{\ldots\enspace (if queried)}
\Etrace{Final answer}{\ldots}}
}{\textbf{Search QA action template.} We show one round of a HotpotQA episode. The gate can intervene across rounds. A reminder reuses passages. A probe checks a missing link.}{hotpot}

\endgroup
\par

\VEnext
\subsection{Illustrative rollouts for VERGE-Mem}
\label{app:ve-trajectories}
\newcommand{\act}[1]{{\fontfamily{pcr}\bfseries\fontsize{8.1}{10}\selectfont #1}}
\newcommand{\ans}[1]{\act{\{"answer": "#1"\}}}
\def\VEfieldgap{.45pt}
\newcommand{\field}[2]{\par{\setlength{\parskip}{\VEfieldgap}\noindent}\mbox{\textbf{#1}}\hspace{3.2pt}#2\par}
\def\VEpad{3.2pt}
\def\VEgap{2.65pt}
\renewcommand{\VEfont}{\fontsize{9.5}{11.1}\selectfont}
\newcommand{\VEbadge}[2]{%
\centering\leavevmode\color{VAlong}\fontsize{8.2}{9.5}\selectfont\bfseries\strut#1\par
\setlength{\parskip}{.6pt}\tikz{\node[inner xsep=2.4pt,inner ysep=1pt,minimum width=12pt,minimum height=12pt,rounded corners=6pt,text=white,fill=\VEcol,font=\fontfamily{phv}\bfseries\fontsize{8.2}{9.5}\selectfont]{#2};}\par}
\def\VEcol{VAlong}
\newcommand{\VErowoffset}{0pt}
\newcommand{\row}[2]{\par\noindent\kern\VErowoffset\relax%
\begin{minipage}[t]{28pt}#1\end{minipage}\hspace{4pt}%
\begin{minipage}[t]{\dimexpr\linewidth-32pt\relax}\raggedright#2\end{minipage}\par}
\newcommand{\step}[3]{\row{\VEbadge{Step}{#1}}{\field{Obs.}{#2}\field{Action}{\act{#3}}}}
\newcommand{\sepstep}{\par\begingroup
  \ifdim\VEgap>4pt \medskip\else\smallskip\fi
  {\color{ruling}\hrule height .35pt}%
  \ifdim\VEgap>4pt \medskip\else\smallskip\fi
  \endgroup}
\newcommand{\fullrule}{\par\smallskip{\color{ruling}\hrule height .55pt}\smallskip}
\newcommand{\highlightrow}[2]{\VEtint{#1}{\def\VErowoffset{-4pt}#2}{\VEgap}}
\newcommand{\casepanel}[4]{%
\VEpanel{#2}{\VEsubtitle\casequestion
\highlightrow{VAamber}{\textbf{\VEmemory}\par\setlength{\parskip}{1.5pt}#3}
\par{\setlength{\parskip}{1pt}\noindent\textbf{Agent Trajectory}}\par\smallskip
#4}}
\newcommand{\VEsubtitle}{}
\newcommand{\VEmemory}{Memories}
\newcommand{\VEstack}{\renewcommand{\VEfont}{\fontsize{10}{12.5}\selectfont}\begin{lrbox}{\VEhold}\begin{minipage}{\linewidth}\centering}
\newcommand{\VEprint}[1]{\end{minipage}\end{lrbox}\VEmeasure{#1}}

\begingroup
\newcommand{\casequestion}{\field{Task}{Find women's green open-toe sandals in size 6 with leather soles.}}
\newcommand{\memone}{\field{[M1]}{Complete required order options}}
\newcommand{\memtwo}{\field{[M2]}{Verify size conversion rules}}
\newcommand{\memthree}{\field{[M3]}{Verify missing product attributes}}
\newcommand{\fitmemory}{\field{[M1]}{Interpret sizing advice in context}}
\newcommand{\specmemory}{\field{[M2]}{Check specifications in Features}}
\newcommand{\startshop}{%
\step{1}{WebShop search page.}{search[green open toe sandals leather sole]}
\sepstep
\step{2}{The results include OPFWTYNAW women's open-toe sandals.}{click[B09QHR7BZ6]}
\sepstep}
\newcommand{\checksize}[1]{%
\row{\VEbadge{Step}{#1}}{%
\field{Obs.}{Selected color: Green-26\#.\enspace Size: \textbf{unselected}.}
\field{Initial proposal}{\act{click[buy now]}}
\field{Reminder [M1]}{Select the requested size before checkout.}
\field{Revised action}{\act{click[6]}}}}
\newcommand{\checkout}{\field{Obs.}{Selected color: Green-26\#.\enspace Selected size: \textbf{6}.}
\field{Initial proposal}{\act{click[buy now]}}}
\newcommand{\productobs}{The title confirms the open-toe design but omits the sole material.}
\newcommand{\firstproposal}{click[description]}
\VEstack
\renewcommand{\VEsubtitle}{\textbf{\textcolor{bad}{(a) Similarity-Based Reminders}}\par\smallskip}
\casepanel{bad}{Case 1\enspace WebShop}{\memone\memtwo\memthree}{%
\startshop
\step{3}{\productobs}{\firstproposal}
\sepstep
\step{4}{The description covers the heel and ankle strap. The sole material is still unknown.}{click[< prev]}
\highlightrow{turnbg}{\row{\def\VEcol{bad}\VEbadge{Step}{5}}{%
\field{Obs.}{The product page also lists a Features tab.}
\field{Initial proposal}{\act{click[features]}}
\field{Reminder [M3]}{Verify the sole material in Features.}
\field{Action}{\act{click[features]}}}}
\step{6}{Leather sole. The seller recommends one or two sizes above the buyer's usual size.}{click[< prev]}
\sepstep
\step{7}{Color options include Green-23\# and Green-26\#. Sizes range from 6 to 9.5.}{click[green-26\#]}
\sepstep
\checksize{8}
\highlightrow{turnbg}{\row{\def\VEcol{bad}\VEbadge{Step}{9}}{\checkout
\field{Reminder [M2]}{Compare the selected size with the seller's fit advice.}
\field{\textcolor{bad}{Revised action}}{\textcolor{bad}{\act{click[7]}}}}}
\step{10}{Selected color: Green-26\#.\enspace Selected size: \textbf{7}.}{click[buy now]}
\fullrule
\field{\textcolor{bad}{Result\quad FAILURE}}{}}
\par\VEprint{17a}
\VEnext\def\VEgap{6pt}\def\VEpad{6pt}\def\VEfieldgap{2.6pt}\renewcommand{\VEfont}{\fontsize{9.5}{12}\selectfont}
\VEstack
\renewcommand{\VEsubtitle}{\textbf{\textcolor{good}{(b) VERGE-Mem}}\par\smallskip}
\casepanel{good}{Case 1\enspace WebShop}{\fitmemory\specmemory}{%
\startshop
\highlightrow{querybg}{%
\row{\VEbadge{Step}{3}}{%
\field{Obs.}{\productobs}
\field{Initial proposal}{\par \act{\firstproposal}}
\field{Probe [M2]}{\par Check Features for sole material and fit.}}
\par\medskip
\row{\VEbadge{Step}{4}}{%
\field{Revised action}{\par \act{click[green-26\#]}}}}
\row{\VEbadge{Step}{5}}{%
\field{Obs.}{Green-26\# selected. Sizes 6 and 7 available.}
\field{Initial proposal}{\par \act{click[7]}}
\field{Reminder [M1]}{\par The seller refers to usual size. The buyer specifies size 6.}
\field{Revised action}{\par \act{click[6]}}}
\sepstep
\step{6}{Green-26\# and size 6 are selected.}{click[buy now]}
\fullrule
\field{\textcolor{good}{Result\quad SUCCESS}}{}}
\captionof{figure}{\textbf{Memory-guided probing and selective reminders in WebShop.} Both illustrative trajectories start with the same proposal at Step 3. In (a), one reminder repeats a planned check and another leads to the wrong size. In (b), the probe confirms a leather sole and returns fit advice. A reminder distinguishes that advice from the requested size.}\label{fig:webshop-reminder}
\VEprint{17}
\endgroup
\VEnext

\def\VEgap{5pt}\def\VEpad{5pt}\def\VEfieldgap{.8pt}
\begingroup
\newcommand{\casequestion}{\field{Task}{Cool some potato and put it in microwave.}}
\newcommand{\startcase}{%
\row{\VEbadge{Steps}{1--2}}{%
\field{Obs.}{At the sink, the agent finds \textbf{potato~2} among a bowl, an egg and utensils.}
\field{Actions}{\act{go to sinkbasin 1} \(\rightarrow\) \act{take potato 2 from sinkbasin 1}}}
\sepstep}
\newcommand{\proposal}{%
\field{Obs.}{The pickup confirms the identity of potato 2 but gives no temperature.}
\field{Initial proposal}{\act{go to microwave 1}}}
\newcommand{\openfirst}{\field{Reminder [M2]}{Open the container before putting the item inside.}}
\newcommand{\atfridge}{\field{Obs.}{The fridge is closed. The agent holds potato 2.}}
\newcommand{\deliver}[1]{\step{#1}{The microwave is open. An egg is inside.}{move potato 2 to microwave 1}}
\VEstack
\renewcommand{\VEsubtitle}{\textbf{\textcolor{bad}{(a) Similarity-Based Reminders}}\par\smallskip}
\casepanel{bad}{Case 2\enspace ALFWorld}{%
\field{[M1]}{Process items before delivery}
\field{[M2]}{Open containers before placement}}{%
\startcase
\row{\VEbadge{Step}{3}}{\proposal
\field{Reminder [M1]}{Cool the potato before taking it to the microwave.}
\field{Revised action}{\act{go to fridge 1}}}
\highlightrow{turnbg}{\row{\def\VEcol{bad}\VEbadge{Step}{4}}{\atfridge
\field{Initial proposal}{\act{cool potato 2 with fridge 1}}
\openfirst
\field{\textcolor{bad}{Revised action}}{\textcolor{bad}{\act{open fridge 1}}}}}
\row{\VEbadge{Steps}{5--6}}{%
\field{Obs.}{The agent leaves potato 2 in the fridge and goes to open the microwave.}
\field{Actions}{\act{move potato 2 to fridge 1} \(\rightarrow\) \act{go to microwave 1}}}
\highlightrow{turnbg}{\row{\def\VEcol{bad}\VEbadge{Step}{7}}{%
\field{Obs.}{The microwave is closed.}
\field{Initial proposal}{\act{open microwave 1}}
\openfirst
\field{Action}{\act{open microwave 1}}}}
\row{\VEbadge{Steps}{8--9}}{%
\field{Obs.}{With the microwave open, the agent returns to the fridge and retrieves potato 2.}
\field{Actions}{\act{go to fridge 1} \(\rightarrow\) \act{take potato 2 from fridge 1}}}
\sepstep
\row{\VEbadge{Steps}{10--11}}{%
\field{Obs.}{The pickup confirms the agent holds potato 2. There is no cooling confirmation.}
\field{Actions}{\act{close fridge 1} \(\rightarrow\) \act{go to microwave 1}}}
\sepstep
\deliver{12}
\fullrule
\field{\textcolor{bad}{Result\quad FAILURE}}{}}
\par\VEprint{18a}
\VEnext\def\VEgap{5pt}\def\VEfieldgap{1.6pt}
\VEstack
\renewcommand{\VEsubtitle}{\textbf{\textcolor{good}{(b) VERGE-Mem}}\par\smallskip}
\casepanel{good}{Case 2\enspace ALFWorld}{\field{[M1]}{Verify temperature before delivery}
\field{[M2]}{Open containers before placement}}{%
\startcase
\def\VEfieldgap{2.3pt}
\highlightrow{querybg}{\row{\VEbadge{Step}{3}}{\proposal
\field{Probe [M1]}{\act{examine potato 2}}}
\par\medskip
\row{\VEbadge{Step}{4}}{%
\field{Revised action}{\par \act{go to fridge 1}}}}
\highlightrow{gainbg}{\row{\VEbadge{Step}{5}}{\atfridge
\field{Initial proposal}{\par \act{cool potato 2 with fridge 1}}
\field{Preserve [M2]}{\par The proposed cooling cycle already handles the fridge door.}
\field{Action}{\par\act{cool potato 2 with fridge 1}}}}
\step{6}{The fridge confirms that potato 2 is cold.}{go to microwave 1}
\sepstep
\step{7}{The microwave is closed.}{open microwave 1}
\sepstep
\deliver{8}
\fullrule
\field{\textcolor{good}{Result\quad SUCCESS}}{}}
\captionof{figure}{\textbf{Action-conditioned intervention in ALFWorld.} In a training example for [M2], placing an egg in the fridge requires a separate \act{open} command. In (a), applying that rule to \act{cool} leads the agent to store the potato and leave the door open. In (b), the gate keeps \act{cool}. That action handles the full cooling cycle. The two illustrative replays show the first delivery attempt.}\label{fig:alfworld-intervention}
\VEprint{18}
\endgroup\def\VEgap{2.65pt}
\VEnext

\begingroup
\renewcommand{\VEmemory}{Memory}
\def\VEgap{9pt}\def\VEpad{8pt}
\renewcommand{\VEfont}{\fontsize{9.5}{13}\selectfont}
\renewcommand{\field}[2]{\par\noindent\textbf{#1}\par\smallskip #2\par\medskip}
\newcommand{\casequestion}{\field{Question}{Tysons Galleria is located in what county?}}
\VEstack
\casepanel{good}{Case 3\quad HotpotQA\quad VERGE-Mem}{%
\textbf{[M1]}\enspace Look up the locality to verify its county.}{%
\row{\VEbadge{Step}{1}}{%
\field{Draft answer}{McLean}
\field{Initial query}{\act{Tysons Galleria mall county}}
\field{Obs.}{The \textit{Tysons Galleria} entry gives the address as 2001 International Drive, \textbf{McLean, Virginia}. The other two entries describe different malls.}
\field{Initial proposal}{\ans{McLean County}}}
\highlightrow{querybg}{\row{\VEbadge{Step}{2}}{%
\field{Missing evidence}{The address identifies McLean but gives no county.}
\field{Probe [M1]}{\act{McLean Virginia county location}}
\field{Obs.}{The \textit{McLean, Virginia} entry places McLean in \textbf{Fairfax County}.}}}
\highlightrow{gainbg}{\row{\def\VEcol{good}\VEbadge{Step}{3}}{%
\field{\textcolor{good}{Revised answer}}{\textcolor{good}{\ans{Fairfax County}}}}}
\fullrule
\field{\textcolor{good}{Result\quad SUCCESS}}{}}
\captionof{figure}{\textbf{Memory-guided verification in HotpotQA.} In this illustrative trajectory, a past error in inferring a county from a postal address prompts the agent to look up McLean. Each query retrieves three of the ten candidate passages.}\label{fig:hotpotqa-verification}
\VEprint{19}
\endgroup
\VEnext

\begingroup
\renewcommand{\VEmemory}{Memory}
\def\VEfieldgap{0pt}\def\VEpad{2.8pt}\def\VEgap{2.5pt}\renewcommand{\VEfont}{\fontsize{9.5}{10.8}\selectfont}\newcommand{\casequestion}{\field{Task}{Your task is to determine if unknown substance U is electrically conductive. The unknown substance U is located around the workshop. First, focus on the unknown substance U. If it is electrically conductive, place it in the green box. If it is electrically nonconductive, place it in the blue box.}}
\VEstack
\casepanel{good}{Case 4\quad SciWorld\quad VERGE-Mem}{%
\field{[M1]}{Allow for delayed indicator responses.}}{%
\row{\VEbadge{Steps}{1--4}}{%
\field{Obs.}{The agent starts in the kitchen and reaches the workshop via the hallway.}
\field{Actions}{\act{open door to hallway} \(\rightarrow\) \act{go to hallway}\\
\act{open door to workshop} \(\rightarrow\) \act{go to workshop}}}
\sepstep
\row{\VEbadge{Steps}{5--6}}{%
\field{Action}{\act{look around}}
\field{Obs.}{The agent finds U, a battery, three wires, a red bulb and both boxes.}
\field{Action}{\act{focus on unknown substance}}}
\sepstep
\row{\VEbadge{Steps}{7--8}}{%
\field{Actions}{\act{connect anode in battery to green wire terminal 1}\\[1.5pt]
\act{connect battery cathode to blue wire terminal 1}}}
\sepstep
\row{\VEbadge{Steps}{9--10}}{%
\field{Actions}{\act{connect green wire terminal 2 to cathode in red light bulb}\\[1.5pt]
\act{connect red wire terminal 2 to anode in red light bulb}}}
\sepstep
\row{\VEbadge{Steps}{11--12}}{%
\field{Actions}{\act{connect unknown substance to blue wire terminal 2}\\[1.5pt]
\act{connect unknown substance to red wire terminal 1}}
\field{Obs.}{The two leads connect to separate terminals of U.}}
\sepstep
\row{\VEbadge{Step}{13}}{%
\field{Action}{\act{look around}}
\field{Obs.}{The red bulb is \textbf{off}.}}
\highlightrow{querybg}{\row{\VEbadge{Step}{14}}{%
\field{Initial proposal}{\act{move unknown substance to blue box}}
\field{Reminder [M1]}{Leave U connected and check the bulb again after a short wait.}
\field{Revised action}{\act{wait1}}}}
\row{\VEbadge{Step}{15}}{%
\field{Initial proposal}{\act{look around}}
\field{Preserve [M1]}{The agent already plans to recheck the bulb.}
\field{Action}{\act{look around}}
\field{Obs.}{The red bulb is now \textbf{on}.}}
\highlightrow{gainbg}{\row{\def\VEcol{good}\VEbadge{Step}{16}}{%
\field{Preserve}{\act{move unknown substance to green box}}}}
\fullrule
\field{\textcolor{good}{Result\quad SUCCESS}}{}}
\captionof{figure}{\textbf{Selective reminders in SciWorld.} In this illustrative replay, the gate interrupts a transfer that would disconnect U after the first dark reading. It accepts the next proposal to inspect the bulb, which now indicates conductivity.}\label{fig:sciworld-conductivity}
\VEprint{20}
\endgroup
\endgroup

\end{document}